\documentclass[11pt]{article}
\usepackage[sectionbib]{natbib}
\usepackage{array,rotating,secdot,authblk}
\usepackage{amsmath,amssymb,amsthm,bm}
\usepackage{multicol,multirow,threeparttable,booktabs}
\usepackage{float,graphicx,xcolor,enumerate,subfigure,pdflscape}
\usepackage{times,indentfirst,setspace}
\usepackage{algorithm,algorithmicx}
\usepackage[noend]{algpseudocode}
\usepackage{url}
\usepackage[colorlinks,linkcolor=blue,anchorcolor=blue,citecolor=blue]{hyperref}


\makeatletter
\renewcommand{\@thesubfigure}{\hskip\subfiglabelskip}
\makeatother

\renewcommand{\baselinestretch} {1.5}
\makeatletter 
\def\singlespace{\def\baselinestretch{1}\@normalsize}

\newlength\savewidth

\renewcommand{\theequation} {\arabic{section}.\arabic{equation}}
\@addtoreset{equation}{section}
\newtheorem{theorem}{Theorem}
\newtheorem{assumption}{Assumption}
\newtheorem{remark}{Remark}
\newtheorem{proposition}{Proposition}

\newcommand{\F}{\mathcal F}

\newcommand{\argmin}{\operatorname*{arg\,min}}

\newcommand{\ed}{\end{eqnarray}}
\newcommand{\bgn}{\begin{eqnarray*}}
\newcommand{\edn}{\end{eqnarray*}}

\makeatletter
\renewcommand{\@thesubfigure}{\hskip\subfiglabelskip}
\makeatother

\date{\today}

\title{On optimality of adversarial training for shallow ReLU networks in regression}

\author{Jingfu Peng}
\affil{Yau Mathematical Sciences Center, Tsinghua University}

\begin{document}
\begin{sloppypar}

\maketitle

\begin{abstract}

Adversarial training encompasses a variety of training paradigms widely used in modern machine learning to defend against malicious input perturbations and learn robust neural network estimators. Popular adversarial training procedures include adversarial empirical risk minimization (ERM), TRADES, and randomized smoothing. Despite the widespread application and empirical success of these methods in improving model robustness, comparisons among them are typically conducted empirically and rely on benchmark dataset analysis. From a theoretical perspective, whether these training methods can attain the statistical minimax-risk benchmarks under adversarial attacks remains to be investigated. 

In this paper, we study the optimality of several adversarial training procedures in nonparametric regression with a shallow ReLU neural network class. An important finding is that adversarial ERM is provably suboptimal for adversarial regression estimation in the large attack magnitude regime. With suitable network widths, TRADES with a fixed positive regularization parameter and randomized smoothing with bandwidth proportional to the attack magnitude attain the minimax rate up to logarithmic factors. The performance of these three adversarial training procedures under other performance measures, including the localized sup-norm and global sup-norm losses, has also been investigated. The minimax benchmarks for adversarial regression estimation and adversarial prediction have been compared. The numerical results support our theoretical findings. 

\end{abstract}

\bigskip
\baselineskip=18pt

\section{Introduction}\label{sec:intro}

The vulnerability of modern machine learning models to malicious input perturbations has been a major concern in safety-critical applications of machine learning \citep[see, e.g.,][]{Biggio2013Evasion, Szegedy2014Intriguing, Goodfellow2015Explaining}. It has been demonstrated that even seemingly imperceptible perturbations of the input can substantially deteriorate the predictive performance of a well-trained neural network. To address this issue, adversarial training has emerged as an important class of training procedures for improving model
robustness against adversarial input perturbations. Widely used procedures include augmenting the training sample with adversarially perturbed examples \citep[see, e.g.,][]{Szegedy2014Intriguing, Goodfellow2015Explaining, Kurakin2017Adversarial}, adversarial empirical risk minimization (ERM) \citep[see, e.g.,][]{Goodfellow2015Explaining, Huang2015Learning, Madry2018Towards}, tradeoff-inspired adversarial defense via surrogate-loss minimization (TRADES) \citep{Zhang2019TRADES}, and other adversarial surrogate loss methods \citep[see, e.g.,][]{Wong2018Provable, Raghunathan2018Certified}. Another popular defense strategy is randomized smoothing \citep[see, e.g.,][]{Cohen2019Certified, Lecuyer2019Certified, Yang2020Shapes}, which improves model robustness by randomizing the input at the prediction stage. These procedures have demonstrated considerable empirical success in improving adversarial robustness. 

Along with these methodological developments, considerable progress has been made in understanding the theoretical properties of adversarial learning. For example, \cite{Tsipras2019Robustness, Zhang2019TRADES, Javanmard2022Precise} investigated the trade-off between standard prediction accuracy and adversarial robustness. \cite{Bhagoji2019Lower, Pydi2020Adversarial} characterized the optimal adversarial risk in binary classification from an optimal transport perspective. Generalization bounds under adversarial attacks have also been
established for various model classes, including linear classifiers
and neural networks \citep[see, e.g.,][]{Khim2018Adversarial,
Tu2019Theoretical, Yin2019Rademacher, Awasthi2020Adversarial, Xing2021Adversarially, Liu2023NonAsymptotic, 
Xiao2026Adversarial}. For randomized smoothing, theoretical guarantees on certified
robustness have been established in both classification and
regression settings \citep[see, e.g.,][]{Cohen2019Certified, Chiang2020Detection,
Rekavandi2024Alpha}. The statistical properties of adversarial training have also been
investigated in nonparametric regression
\citep[see, e.g.,][]{Imaizumi2023SupNorm, Ribeiro2025Kernel,Peng2025Adversarial,
Xie2026Noise} and high-dimensional regression
\citep[see, e.g.,][]{Javanmard2020Precise, Hassani2024Curse,
Xie2024HighDimensional, Xing2025Adversarial}. 

Despite the widespread application of adversarial training procedures and the aforementioned theoretical advances, a recurring observation in the literature is that once a seemingly effective defense procedure is proposed, it is often quickly circumvented by carefully designed adversarial attacks \citep[see, e.g.,][]{Raghunathan2018Certified, Athalye2018Obfuscated, Shafahi2019Inevitable, Tramer2020Adaptive}. Thus, in the existing literature, considerable efforts have been devoted to developing reliable empirical evaluation methods for benchmarking the adversarial robustness of different procedures \citep[see, e.g.,][]{Croce2020Reliable, Croce2021RobustBench}. However, from a theoretical perspective, a fundamental question is whether these widely used adversarial training procedures can attain the best possible rate of convergence among all robust learning estimators. 

Recently, \cite{Peng2025Adversarial} established statistical benchmark for adversarial learning via minimax rate for regression estimation, which provides a testbed for examining the theoretical optimality of existing adversarial training methods. In this paper, we investigate the minimax optimality of adversarial ERM, TRADES, and randomized smoothing in a nonparametric regression setting with shallow ReLU neural networks. Our main contributions are summarized as follows.

\subsection{Contributions}

First, we establish upper and lower bounds for adversarial ERM and show that its minimax optimality in regression estimation depends on the perturbation magnitude $r$. Specifically, adversarial ERM can attain the optimal rate up to logarithmic factors under the adversarial squared loss when $r$ is relatively small. However, it is provably suboptimal when $r$ is relatively large, even if $r$ tends to zero. Our analysis further reveals that the suboptimality arises from excessive penalization of the variation of the fitted function within the perturbation sets induced by the noisy responses.

Second, we establish the theoretical advantages of TRADES and randomized smoothing over adversarial ERM under the adversarial squared loss for regression estimation. With an appropriate choice of the network width, TRADES with a fixed positive regularization parameter attains the minimax rate up to logarithmic factors over the entire range of $r$. The same optimality can be achieved by randomized smoothing of a shallow ReLU network least-squares estimator when the smoothing bandwidth is chosen in proportion to the perturbation magnitude. 

Third, we further investigate the performance of the three procedures under the localized and global squared sup-norm losses for regression estimation. Under the localized sup-norm loss, all three procedures can attain the minimax rate up to logarithmic factors when $r$ is relatively small. However, our lower bounds show that the same optimality generally fails for relatively large $r$ under the tuning parameters considered. Under the global squared sup-norm loss, we show that minimax optimality can be achieved in the univariate setting for specific tuning choices. 

Fourth, we also examine the minimax optimality of the three procedures under the adversarial prediction risk. An interesting finding is that adversarial ERM, which is provably suboptimal for adversarial regression estimation in the large-$r$ regime, turns out to be minimax optimal up to logarithmic factors for the adversarial prediction risk over the entire range of $r$. In contrast, TRADES and randomized smoothing with the tuning choices used for regression estimation are suboptimal for prediction. This reversal in the relative performance of the three procedures illustrates how the choice of risk affects comparisons of robustness. Our numerical results support the theoretical findings. 

\subsection{Organization}

The remainder of this paper is organized as follows.
In Section~\ref{sec:setup}, we introduce the nonparametric
regression model, the adversarial losses, and the three
procedures considered in this paper.
In Section~\ref{sec:main}, we investigate the minimax
optimality of adversarial ERM, TRADES, and randomized smoothing
under the different losses.
Section~\ref{sec:simulation} presents simulation studies to
illustrate our theoretical findings. The results under the adversarial prediction risk are discussed in Section~\ref{subsec:predictive_loss}. We conclude the paper in Section~\ref{sec:discussion}.
The proofs of the theoretical results are deferred to the Appendix.

\section{Problem setup}\label{sec:setup}

\subsection{Model and data}

Consider the nonparametric regression model
\begin{equation}\label{eq:regression_model}
  Y=f^*(X)+\xi,
\end{equation}
where $Y\in\mathbb R$ is the response, $X\in\mathcal X=[0,1]^d$
is the input, and $f^*:\mathcal X\to\mathbb R$ is the unknown
regression function. The random error $\xi$ satisfies
$
  \mathbb E(\xi| X)=0$ and
  $
  \mathbb E(\xi^2| X)\le \sigma^2$ almost surely for some $\sigma>0$. Let
$\mathcal D_n\triangleq\{(X_i,Y_i)\}_{i=1}^{n}$ denote a sample of
$n$ independent copies of $(X,Y)$ from (\ref{eq:regression_model}).
Throughout this paper, we make the following assumptions on
the marginal distribution $\mathbb P_X$ and the random error $\xi$.

\begin{assumption}[Bounded design density]\label{ass:design}
The distribution $\mathbb P_X$ admits a density $\mu_X$ with
respect to Lebesgue measure on $\mathcal X$. There exist
constants $0<c_{\min}\le c_{\max}<\infty$ such that
$
  c_{\min}\le \mu_X(x)\le c_{\max}
$
for almost every $x\in\mathcal X$.
\end{assumption}

\begin{assumption}[Sub-Gaussianity]\label{ass:noise}
The error $\xi$ is conditionally $\sigma$-sub-Gaussian given $X$:
\[
  \mathbb E\left[\exp(t\xi)| X\right]
  \le \exp\left(\sigma^2t^2/2\right)
  \quad\text{almost surely},
  \qquad t\in\mathbb R.
\]
\end{assumption}

We also impose a H\"older smoothness assumption on the true regression function $f^*$.

\begin{assumption}[H\"older smoothness]\label{ass:holder}

For $\beta>0$, let $s=\lceil\beta\rceil-1$ and $\alpha=\beta-s\in(0,1]$.
Let $\mathcal H(\beta,L)$ denote the class of functions
$f\in C^s(\mathcal X)$ satisfying
\[
  \max_{|\nu|\le s}\|D^\nu f\|_\infty\le L,
  \qquad
  \max_{|\nu|=s}
  \sup_{\substack{x,x'\in\mathcal X\\x\ne x'}}
  \frac{|D^\nu f(x)-D^\nu f(x')|}
       {\|x-x'\|_2^\alpha}
  \le L,
\]
where $\nu\in\mathbb N_0^d$ is a multi-index,
$|\nu|=\sum_{j=1}^{d}\nu_j$, and $D^\nu$ denotes the
corresponding partial derivative. For some fixed $\beta>0$ and $L>0$,
$f^*\in\mathcal H(\beta,L)$.
\end{assumption}

Assumptions~\ref{ass:design}--\ref{ass:holder} constitute a standard setting for investigating the statistical properties of nonparametric regression problems \citep[see, e.g.,][]{Stone1982, Tsybakov2009}. Our goal is to construct an estimator $\hat f$ of $f^*$ based
on $\mathcal D_n$ and assess its statistical performance under
adversarial input perturbations at the testing stage. 

We write $a\wedge b=\min\{a,b\}$ and $a\vee b=\max\{a,b\}$.
For nonnegative quantities, $a\lesssim b$ means $a\leq Cb$ for
a positive constant $C$ that does not depend on the sample size or
the tuning parameters unless otherwise indicated. We write
$a\asymp b$ if $a\lesssim b$ and $b\lesssim a$. The symbol
$\mathbf 1_A$ denotes the indicator of $A$.
\subsection{Adversarial risks for regression estimation}\label{subsec:Adversarial_risks}

In the existing literature, several criteria have been used to assess robustness to adversarial input perturbations, including adversarial prediction loss \citep[see, e.g.,][]{Szegedy2014Intriguing, Goodfellow2015Explaining}, Lipschitz constant \citep[see, e.g.,][]{Bubeck2021Law}, and certified robustness radii \citep[see, e.g.,][]{Cohen2019Certified}. In this paper, we mainly focus on adversarial robustness for estimating the true regression function $f^*$. For the analysis and comparison under the adversarial prediction loss, see Section~\ref{subsec:predictive_loss}. 

For $p\in\{2,\infty\}$, define the adversarial perturbation set at $x$ as 
\begin{equation}\label{eq:adversarial_ball}
 B_p(x,r)\triangleq
 \{x'\in\mathcal X:\|x'-x\|_p\le r\}, 
\end{equation}
where $r \geq 0$ is the perturbation magnitude, and $\| \cdot \|_p$ is the $\ell_p$-norm in $\mathbb{R}^d$. Let $X$ denote a test input drawn independently of the training sample. 

The first criterion is the adversarial squared loss for regression estimation:  
\begin{equation}\label{eq:adversarial_loss}
 L_{p,r}^{\mathrm{adv}}(\hat f,f^*)
 \triangleq
 \mathbb E_X\left[
   \sup_{x'\in B_p(X,r)}
   \left|\hat f(x')-f^*(X)\right|^2
 \right], 
\end{equation}
which evaluates the estimation error at a perturbed input $x'$ against the regression function at the original input $X$. The measure (\ref{eq:adversarial_loss}) has been adopted by \cite{Xing2021Adversarially, Donhauser2021Interpolation, Scetbon2023Robust, Peng2025Adversarial, Hao2026Surprising} in regression settings. The second criterion is the localized squared sup-norm loss:  
\begin{equation}\label{eq:localized_sup_loss}
 L_{p,r}^{\mathrm{loc}}(\hat f,f^*)
 \triangleq
 \mathbb E_X\left[
   \sup_{x'\in B_p(X,r)}
   \left|\hat f(x')-f^*(x')\right|^2
 \right], 
\end{equation}
which measures the largest estimation error within each perturbation set, averaged over the test input $X$. The third is the global squared sup-norm loss,
\begin{equation}\label{eq:global_sup_loss}
 L_{\infty}(\hat f,f^*)
 \triangleq
 \|\hat f-f^*\|_{\infty}^{2}
 =
 \sup_{x\in\mathcal X}
 \left|\hat f(x)-f^*(x)\right|^2.
\end{equation}
The three losses in (\ref{eq:adversarial_loss}), (\ref{eq:localized_sup_loss}), and (\ref{eq:global_sup_loss}) satisfy
\begin{equation}\label{eq:loss_comparison}
 L_{p,r}^{\mathrm{adv}}(\hat f,f^*)
 \lesssim
 L_{p,r}^{\mathrm{loc}}(\hat f,f^*)
 + \omega_{p,r}^{2}(f^*)
 \leq
 L_{\infty}(\hat f,f^*)
 + \omega_{p,r}^{2}(f^*),
\end{equation}
where $\omega_{p,r}^{2}(f^*)
 \triangleq
 \mathbb E_X[
   \sup_{x'\in B_p(X,r)}
   |f^*(x')-f^*(X)|^2
 ]$ measures the averaged squared variation of the true regression function within the perturbation sets and does not depend on the estimator $\hat f$. Thus, controlling the global squared sup-norm loss $L_{\infty}(\hat f,f^*)$ suffices to bound the localized squared sup-norm loss $L_{p,r}^{\mathrm{loc}}(\hat f,f^*)$. A bound on either loss, together with a bound on $\omega_{p,r}^{2}(f^*)$, yields a bound on the adversarial squared loss. 
 
To establish statistical benchmarks under adversarial input perturbations, we consider minimax risks over the H\"older class $\mathcal H(\beta,L)$. For the two minimax benchmarks below, we take independent $N(0,\sigma^2)$ errors with $\sigma>0$, independent of the inputs, and $0\leq r\leq1$. For the adversarial squared loss, \cite{Peng2025Adversarial} established that 
\begin{equation}\label{eq:minimax_adversarial} 
 \inf_{\hat f}
 \sup_{f^*\in\mathcal H(\beta,L)}
 \mathbb E
   L_{p,r}^{\mathrm{adv}}(\hat f,f^*)
 \asymp
 n^{-\frac{2\beta}{2\beta+d}}
 + r^{2(\beta\wedge1)}, 
\end{equation}
where the infimum is taken over all measurable estimators based on the training sample. Under the global squared sup-norm loss $L_{\infty}(\hat f,f^*)$, it has been established by \cite{Stone1982,Tsybakov2009} that 
\begin{equation}\label{eq:minimax_global_sup}
 \inf_{\hat f}
 \sup_{f^*\in\mathcal H(\beta,L)}
 \mathbb E
   L_{\infty}(\hat f,f^*)
 \asymp
 \left(n/\log n\right)^{-\frac{2\beta}{2\beta+d}}.  
\end{equation}
However, the minimax rate under the localized squared sup-norm loss $L_{p,r}^{\mathrm{loc}}(\hat f,f^*)$ remains unknown. To complement the statistical benchmarks, we pose the first question:
\begin{description}
 \item[Q1.]
 What is the minimax rate of
 $
  \inf_{\hat f}
  \sup_{f^*\in\mathcal H(\beta,L)}
  \mathbb E
    L_{p,r}^{\mathrm{loc}}(\hat f,f^*)
  ,
 $
 and how does it depend on the perturbation magnitude $r$?
\end{description}
Answering Q1, together with (\ref{eq:minimax_adversarial}) and (\ref{eq:minimax_global_sup}), provides benchmarks under all three losses for assessing the statistical optimality of specific adversarial training procedures.

\subsection{Adversarial training procedures}\label{subsec:adv_train}

To construct estimators $\hat{f}$ with desirable robustness under the adversarial input perturbations, we consider regression versions of two widely used adversarial training procedures: adversarial ERM \citep[see, e.g.,][]{Goodfellow2015Explaining, Huang2015Learning, Madry2018Towards} and TRADES \citep{Zhang2019TRADES}. Both procedures minimize some empirical objective over a prescribed working model class $\mathcal{F}$, which may depend on the sample size $n$. To specify $\mathcal{F}$ in this paper, we consider the bounded shallow ReLU network class
\begin{equation}\label{eq:class}
 \F_{m,d}(B)\triangleq\left\{f:x\mapsto
 c+b^\top x+\sum_{j=1}^{k}a_j(w_j^\top x+t_j)_+
 ,\\ k\le m,\ \|f\|_{\infty}\le B\right\},
\end{equation}
where $0\leq k\leq m$ is an integer, $c,a_j,t_j\in\mathbb R$, $b,w_j\in\mathbb R^d$, $(u)_+=\max\{u,0\}$ is the ReLU activation function, $b^\top x$ is a linear skip connection, and the width $m=m_n$ may grow with $n$.
Throughout, an empirical minimizer denotes any measurable choice
from the set of global minimizers, whenever the minimum is attained.

The adversarial ERM estimator is defined as a global minimizer of the empirical adversarial squared loss: 
\begin{equation}\label{eq:adversarial_erm}
 \hat{f}_{\mathrm{A}}
 \in
 \argmin_{f\in\F_{m,d}(B)}
 \sum_{i=1}^{n}
 \max_{x'\in B_p(X_i,r)}
 \left[Y_i-f(x')\right]^2,
\end{equation}
where the inner maximization perturbs the input $X_i$ in the adversarial set while keeping the observed response $Y_i$ fixed. The regression version of TRADES defines the estimator
\begin{equation}\label{eq:trades}
 \hat{f}_{\mathrm{T},\lambda}
 \in
 \argmin_{f\in\F_{m,d}(B)}
 \left\{
 \sum_{i=1}^{n}\left[Y_i-f(X_i)\right]^2
 +
 \lambda\sum_{i=1}^{n}
 \max_{x'\in B_p(X_i,r)}
 \left[f(x')-f(X_i)\right]^2
 \right\},
\end{equation}
where $\lambda>0$ controls the trade-off between the standard squared loss and largest changes in predictions under input perturbations. The two criteria in (\ref{eq:adversarial_erm}) and (\ref{eq:trades}) differ in how the response enters the inner maximization. Given the extensive use of adversarial ERM and TRADES in machine learning practice, we investigate whether these procedures attain minimax rates over the H\"older class $\mathcal H(\beta,L)$ under the three losses for regression estimation introduced in Section~\ref{subsec:Adversarial_risks}. Specifically, we raise the following questions: 
\begin{description}
  \item[Q2.]
  Does the adversarial ERM estimator $\hat{f}_{\mathrm{A}}$ attain the minimax rates under $L_{p,r}^{\mathrm{adv}}$, $L_{p,r}^{\mathrm{loc}}$, and $L_{\infty}$? If not, what causes its suboptimality?
  
  \item[Q3.]
  Can the TRADES estimator $\hat{f}_{\mathrm{T},\lambda}$ attain the minimax rates under these three adversarial losses? What is the optimal choice of the
  regularization parameter $\lambda$?
\end{description}

Unlike the empirical risk minimization formulations of adversarial ERM and TRADES, randomized smoothing can be viewed as a test-time fine-tuning procedure that improves the adversarial robustness of the original estimator \citep[see, e.g.,][]{Cohen2019Certified, Yang2020Shapes}. Extensions of randomized smoothing to regression setting have been studied by \cite{Chiang2020Detection, Rekavandi2024Alpha, Rekavandi2025RSReg}. In this paper, we consider mean-based smoothing of a shallow ReLU network and restrict the randomization to the input domain $\mathcal X$. 

\begin{description}
 \item[Step 1.] Construct a least-squares estimator
 \begin{equation}\label{eq:rs_ls}
  \hat f_{\mathrm{LS}}\in
  \argmin_{f\in\F_{m,d}(B)}
  \sum_{i=1}^n [Y_i-f(X_i)]^2.
 \end{equation}

 \item[Step 2.] For a bandwidth $h>0$, draw
 $U_x$ uniformly from $B_p(x,h)$, independently of the training sample,
 and define
 \begin{equation}\label{eq:randomized_smoothing}
 \hat f_{\mathrm{S},h}(x)
 = \left[S_h \hat f_{\mathrm{LS}}\right](x)
 \triangleq\frac{1}{|B_p(x,h)|}\int_{B_p(x,h)}\hat f_{\mathrm{LS}}(u)\,du, 
 \end{equation}
 where $|B_p(x,h)|$ denotes Lebesgue volume. For any integrable
 $g$ on $\mathcal X$, $S_hg(x)=\mathbb E[g(U_x)]$ for $h>0$,
 and we set $S_0g=g$.
\end{description}
By definition in (\ref{eq:adversarial_ball}), $B_p(x,h)$ is the intersection of the full $\ell_p$-ball with $\mathcal X$. Thus, near the boundary, we average over the part of the ball inside $\mathcal X$, normalizing by its volume. 
\begin{description}
  \item[Q4.]
  Can randomized smoothing of a shallow ReLU least-squares
  estimator attain the minimax rates under
  $L_{p,r}^{\mathrm{adv}}$, $L_{p,r}^{\mathrm{loc}}$, and
  $L_{\infty}$? What is the optimal order of the
  smoothing bandwidth $h$?
\end{description}

Addressing Q2, Q3, and Q4 can establish the statistical foundation of these three widely used adversarial training procedures from a minimax perspective. Moreover, Section~\ref{subsec:predictive_loss} also provides further insight into the difference between the adversarial risk for regression estimation and the adversarial prediction risk.

\section{Main results}\label{sec:main}

Before examining the minimax optimality of the adversarial training procedures in Section~\ref{subsec:adv_train}, we first answer Q1 by establishing the minimax rate under the localized squared sup-norm loss $L_{p,r}^{\mathrm{loc}}$.

\begin{proposition}[Minimax rate]\label{prop:local_minimax_rate}
Suppose Assumption~\ref{ass:design} holds, and the random errors are i.i.d. $N(0,\sigma^2)$ and are independent of the inputs. For $p\in\{2,\infty\}$ and $r\geq 0$, we have 
\begin{equation}\label{eq:minimax_local_sup}
  \inf_{\hat f}
  \sup_{f^*\in\mathcal H(\beta,L)}
  \mathbb E
  L_{p,r}^{\mathrm{loc}}(\hat f,f^*)
  \asymp
  \left(\frac{n}{\log (e+(r\wedge 1)n^{1/(2\beta+d)})}\right)^{-\frac{2\beta}{2\beta+d}},
\end{equation}
where the infimum is taken over all measurable estimators based on $\mathcal D_n$. 
\end{proposition}

Proposition~\ref{prop:local_minimax_rate} demonstrates that the minimax rate under $L_{p,r}^{\mathrm{loc}}$ exhibits a phase transition with respect to $r$. When $r\lesssim n^{-1/(2\beta+d)}$, the rate in (\ref{eq:minimax_local_sup}) has the same order as the standard squared $L_2$ minimax risk; see (\ref{eq:minimax_adversarial}) with $r = 0$. In contrast, when $r\gtrsim n^{-\rho}$ for a fixed $0 \leq \rho < 1/(2\beta+d)$, (\ref{eq:minimax_local_sup}) exhibits an additional logarithmic factor and is of the same order as the global squared sup-norm minimax risk in (\ref{eq:minimax_global_sup}). 

With the statistical benchmarks now available in (\ref{eq:minimax_adversarial}), (\ref{eq:minimax_local_sup}), and (\ref{eq:minimax_global_sup}), we are now ready to study whether the adversarial training procedures can attain them under the respective losses.

\subsection{Adversarial ERM}\label{subsec:adv_erm}

In this subsection, we first investigate the minimax optimality of the adversarial ERM estimator $\hat f_{\mathrm A}$ in (\ref{eq:adversarial_erm}). The theorem below establishes the upper bounds of $\hat f_{\mathrm A}$ under the adversarial squared loss $L_{p,r}^{\mathrm{adv}}$ and the localized squared sup-norm loss $L_{p,r}^{\mathrm{loc}}$. 

\begin{theorem}[Upper bounds under $L_{p,r}^{\mathrm{adv}}$ and $L_{p,r}^{\mathrm{loc}}$]\label{thm:aerm_upper}

Suppose Assumptions~\ref{ass:design}--\ref{ass:holder} hold with $0<\beta<(d+3)/2$ and $B\geq L$. For any $p\in\{2,\infty\}$, $1\leq m\leq n$, and $0 \leq r\leq1$, the estimator $\hat f_{\mathrm A}$ defined in (\ref{eq:adversarial_erm}) satisfies
\begin{equation}\label{eq:aerm_averaged_upper}
 \sup_{f^*\in\mathcal H(\beta,L)}
 \mathbb EL_{p,r}^{\mathrm{j}}(\hat f_{\mathrm A},f^*)
 \leq C\left\{
   m^{-\frac{2\beta}{d}}+\frac{(m+1)\log^3(en)}{n}+r^{\frac{2(\beta\wedge1)}{1+(\beta\wedge1)}}
 \right\},
 \qquad \mathrm{j}\in\{\mathrm{adv},\mathrm{loc}\}, 
\end{equation}
where the constant $C>0$ does not depend on $n$, $m$, $r$, and $p$.
\end{theorem}

Theorem~\ref{thm:aerm_upper} establishes the same worst-case upper bound for $\mathbb EL_{p,r}^{\mathrm{adv}}(\hat f_{\mathrm A},f^*)$ and $\mathbb EL_{p,r}^{\mathrm{loc}}(\hat f_{\mathrm A},f^*)$. Define
\begin{equation}\label{eq:r_n_ERM}
 r_n\triangleq
 \left(\log^3(en)/n\right)^{\frac{\beta+(\beta\vee1)}{2\beta+d}}.
\end{equation}
To balance the first two terms in (\ref{eq:aerm_averaged_upper}), we set the network width to $m=m_n\asymp(\log^3(en)/n)^{-d/(2\beta+d)}$. Then, (\ref{eq:aerm_averaged_upper}) reduces to
\begin{equation}\label{eq:resulting_bound_1}
 \sup_{f^*\in\mathcal H(\beta,L)}
 \mathbb E L_{p,r}^{\mathrm{j}}(\hat f_{\mathrm A},f^*)
 \lesssim
 \left(\log^3(en)/n\right)^{\frac{2\beta}{2\beta+d}}
 +r^{\frac{2(\beta\wedge1)}{1+(\beta\wedge1)}},
 \qquad \mathrm{j}\in\{\mathrm{adv},\mathrm{loc}\}.
\end{equation}
When $r\lesssim r_n$, the bound in (\ref{eq:resulting_bound_1}) is of order $(\log^3(en)/n)^{2\beta/(2\beta+d)}$, and the minimax risks in (\ref{eq:minimax_adversarial}) and (\ref{eq:minimax_local_sup}) are both of order $n^{-2\beta/(2\beta+d)}$. Thus, adversarial ERM attains both minimax rates up to logarithmic factors in this regime. When $r\to0$ and $r/r_n\to\infty$, the radius term determines the best order of (\ref{eq:aerm_averaged_upper}) even if the width can depend on $r$. For example, choosing $m = m_{n,r}\asymp(\log^3(en)/n)^{-d/(2\beta+d)}\wedge r^{-d/\{\beta+(\beta\vee1)\}}$ gives the same bound as (\ref{eq:resulting_bound_1}), which is of order $r^{2(\beta\wedge1)/\{1+(\beta\wedge1)\}}$ when $r/r_n\to\infty$ and exceeds both minimax benchmarks in (\ref{eq:minimax_adversarial}) and (\ref{eq:minimax_local_sup}).

In the following, we prove that, in the large-$r$ regime, the suboptimality of $\hat f_{\mathrm A}$ under both the adversarial squared loss and the localized squared sup-norm loss is an intrinsic limitation of adversarial ERM. 

\begin{theorem}[Lower bounds under $L_{p,r}^{\mathrm{adv}}$ and $L_{p,r}^{\mathrm{loc}}$]\label{thm:aerm_bias_lower}

Suppose $X$ is uniformly distributed on $\mathcal X$ and the errors are i.i.d.\ $N(0,\sigma^2)$ with $\sigma>0$, independent of the inputs. For any $\beta>0$ and $L>0$, there exist constants $r_0,c,C>0$ such that, for each $0<r\leq r_0$, there is a regression function $f_r^*\in\mathcal H(\beta,L)$ for which every measurable $\hat f_{\mathrm A}$ in (\ref{eq:adversarial_erm}) satisfies
\begin{equation}\label{eq:aerm_averaged_lower}
 \mathbb E L_{p,r}^{\mathrm{j}}(\hat f_{\mathrm A},f_r^*)
 \geq c r^{\frac{2\beta}{\beta+1}}
 -\frac{C(m+1)\log^3(en)}{n},
 \qquad \mathrm{j}\in\{\mathrm{adv},\mathrm{loc}\},
\end{equation}
for any $p\in\{2,\infty\}$ and $1\leq m\leq n$, where the function $f_r^*$ depends on $r$ but not on $n$, $m$, or $p$.

\end{theorem}

Theorem~\ref{thm:aerm_bias_lower} establishes lower bounds for $\hat f_{\mathrm A}$ under both the adversarial squared loss and the localized squared sup-norm loss. These bounds show that when the network width $m$ is not too large and $r$ is relatively large, the lower bound in (\ref{eq:aerm_averaged_lower}) can be of strictly larger order than the minimax risks in (\ref{eq:minimax_adversarial}) and (\ref{eq:minimax_local_sup}). For example, suppose $0<\beta\leq1$ and $m\asymp(\log^3(en)/n)^{-d/(2\beta+d)}$. When $r\to0$ and $r/r_n\to\infty$, where $r_n$ is defined in (\ref{eq:r_n_ERM}), we have
\begin{equation*}
 \mathbb E L_{p,r}^{\mathrm{j}}(\hat f_{\mathrm A},f_r^*)
 \gtrsim r^{\frac{2\beta}{\beta+1}},
 \qquad \mathrm{j}\in\{\mathrm{adv},\mathrm{loc}\}.
\end{equation*}
The minimax risks in (\ref{eq:minimax_adversarial}) and (\ref{eq:minimax_local_sup}) are of orders $n^{-2\beta/(2\beta+d)}+r^{2\beta}$ and $\{\log(e+rn^{1/(2\beta+d)})/n\}^{2\beta/(2\beta+d)}$, respectively, both of which are $o(r^{2\beta/(\beta+1)})$. Therefore, adversarial ERM is suboptimal under both losses in the large-$r$ regime.

\begin{remark}
The proof of Theorem~\ref{thm:aerm_bias_lower} traces the suboptimality of $\hat f_{\mathrm A}$ to a bias in the population version of (\ref{eq:adversarial_erm}). In (\ref{eq:adversarial_erm}), the inner maximization varies the input while holding the noisy response $Y_i$ fixed. Under Gaussian errors, this introduces a penalty lower bounded by a positive constant $\mathbb E|\xi|$ times the average range of the fitted values within the perturbation sets $B_p(X,r)$. For the nonzero regression function $f_r^*$ constructed in the proof, this penalty is large enough that the zero function $f(x)\equiv0$ minimizes the population objective $\mathbb E_{X,Y}[\sup_{z\in B_p(X,r)}(Y-f(z))^2]$ over $\mathcal F_{m,d}(B)$. 
\end{remark}

Finally, we examine the performance of $\hat f_{\mathrm A}$ under the global squared sup-norm loss in (\ref{eq:global_sup_loss}), which is the strongest guarantee among the three losses. We first present negative results under the Gaussian and noiseless settings, respectively.  

\begin{theorem}[Lower bounds under $L_\infty$]\label{thm:aerm_global_lower}

(i) Under the same conditions of Theorem~\ref{thm:aerm_bias_lower}, the same functions $f_r^*$ satisfy $\mathbb E L_\infty(\hat f_{\mathrm A},f_r^*)\geq
c r^{2\beta/(\beta+1)}-C(m+1)\log^3(en)/n$ for every $\hat f_{\mathrm A}$ of (\ref{eq:adversarial_erm}). (ii) Moreover, under the uniform design with $f^*=0$ and $\xi=0$, for every $m\geq1$
and $0<r\leq1/4$, there exists an adversarial ERM $\hat f_{\mathrm A}$ in (\ref{eq:adversarial_erm}) such that
\begin{equation}\label{eq:aerm_global_corner}
 \mathbb E L_\infty(\hat f_{\mathrm A},0)
 \geq B^2\exp(-Cnr^d),
\end{equation}
with $C=2^{d+1}$.
\end{theorem}

The two parts of Theorem~\ref{thm:aerm_global_lower} concern
different regimes. In the noiseless setting, if $nr^d=o(\log n)$,
the lower bound in (\ref{eq:aerm_global_corner}) is of strictly
larger order than the benchmark $(\log n/n)^{2\beta/(2\beta+d)}$.
In particular, when $nr^d=O(1)$, the minimizer constructed in
part~(ii) is inconsistent under the global squared sup-norm loss.
Under Gaussian errors, suppose $m\asymp(\log^3(en)/n)^{-d/(2\beta+d)}$,
$r\to0$, and $(\log^3(en)/n)^{(\beta+1)/(2\beta+d)}=o(r)$.
Part~(i) then gives $\mathbb E L_\infty(\hat f_{\mathrm A},f_r^*)
\gtrsim r^{2\beta/(\beta+1)}$ for every minimizer. This lower bound
exceeds the minimax rate in (\ref{eq:minimax_global_sup}) in order.

In view of the lower bounds in Theorem~\ref{thm:aerm_global_lower}, it seems that there may still be a possibility that with a moderate $r$, $\hat f_{\mathrm A}$ can achieve desired sup-norm convergence. The following proposition realizes this possibility in the univariate case $d = 1$. 

\begin{proposition}[Upper bound under $L_\infty$]\label{prop:aerm_global_upper}

Suppose Assumptions~\ref{ass:design} and \ref{ass:holder} hold with $d=1$, $0<\beta\leq1$, and $B\geq L$. Suppose that the errors are i.i.d.\ $N(0,\sigma^2)$ with $\sigma>0$ and are independent of the inputs. There exist constants $C_0,C_1,C,r_0>0$ such that, if $C_0\log(en)/n\leq r\leq r_0$ and $C_1\{ r^{-1/(\beta+1)}\vee\frac{\log(en)}{nr^2}\}\leq m\leq n$, then every adversarial ERM estimator $\hat f_{\mathrm A}$ of (\ref{eq:adversarial_erm}) satisfies
\begin{equation}\label{eq:aerm_global_upper}
 \sup_{f^*\in\mathcal H(\beta,L)}
 \mathbb E L_\infty(\hat f_{\mathrm A},f^*)
 \leq C\left\{
 r^{\frac{2\beta}{\beta+1}}
 +\left(\frac{\log(en)}{nr}\right)^2
 \right\}.
\end{equation}
\end{proposition}

In the existing literature, sup-norm upper bound of neural network estimator has also been derived by \cite{Imaizumi2023SupNorm} by adversarial ERM. Compared with \cite{Imaizumi2023SupNorm}, Proposition~\ref{prop:aerm_global_upper} provides a sup-norm upper bound for $\hat f_{\mathrm A}$ without any data preprocessing. The proof of this proposition adapts the local perturbation analysis of Section~3.2 in \cite{Peng2026LocalPerturbations} to the empirical adversarial loss in (\ref{eq:adversarial_erm}). When $r=(\log(en)/n)^{\frac{\beta+1}{2\beta+1}}$ and the network width satisfies $C_1(n/\log(en))^{1/(2\beta+1)}\leq m\leq n$, then Proposition~\ref{prop:aerm_global_upper} gives 
\[
 \sup_{f^*\in\mathcal H(\beta,L)}
 \mathbb E L_\infty(\hat f_{\mathrm A},f^*)
 \lesssim
 \left(n/\log n\right)^{-\frac{2\beta}{2\beta+1}}, 
\]
which attains the minimax optimal rate in (\ref{eq:minimax_global_sup}) under the univariate setting. Whether $\hat f_{\mathrm A}$ can be optimal for some specific regime of $r$ in the multivariate setting remains an open question.

\subsection{TRADES}\label{subsec:trades}

In this subsection, we investigate the adversarial performance of the TRADES estimator $\hat f_{\mathrm{T},\lambda}$ introduced in (\ref{eq:trades}), where $\lambda$ is the penalty parameter and can be tuned for optimality. The following theorem presents the upper bounds under the adversarial squared loss and the localized squared sup-norm loss. 

\begin{theorem}[Upper bounds under $L_{p,r}^{\mathrm{adv}}$ and $L_{p,r}^{\mathrm{loc}}$] \label{thm:trades_adv_upper}

Suppose Assumptions~\ref{ass:design}--\ref{ass:holder} hold with $0<\beta<(d+3)/2$ and $B\geq L$. For every $p\in\{2,\infty\}$, $1\leq m\leq n$, $0\leq r\leq1$, and $\lambda>0$, every TRADES estimator $\hat f_{\mathrm{T},\lambda}$ in (\ref{eq:trades}) satisfies
\begin{equation}\label{eq:trades_adv_upper}
\begin{aligned}
\sup_{f^*\in\mathcal H(\beta,L)}
 \mathbb E L_{p,r}^{\mathrm{j}}(\hat f_{\mathrm{T},\lambda},f^*)&\leq
 C(1+\lambda^{-1})
 \left\{
 m^{-\frac{2\beta}{d}}
 +\frac{(m+1)\log(en)}{n} 
 +\lambda\left[
 r^{2(\beta\wedge1)}
 \wedge
 r^2m^{\frac{2\{1-(\beta\wedge1)\}}{d}}
 \right]
 \right\}\\
 &\quad + C{\bf1}_{\{ \mathrm{j} = \mathrm{loc} \}}r^{2(\beta\wedge1)},
 \qquad \mathrm{j}\in\{\mathrm{adv},\mathrm{loc}\},
\end{aligned}
\end{equation}
where the constant $C>0$ does not depend on $n$, $m$, $r$, $p$, or
$\lambda$. 
\end{theorem}

The upper bound in (\ref{eq:trades_adv_upper}) involves the network width
$m$, the penalty parameter $\lambda$, and the perturbation magnitude $r$. Taking $\lambda$ to be a fixed positive constant and choosing
$m\asymp\{n/\log(en)\}^{d/(2\beta+d)}$ gives
\begin{equation}\label{eq:trades_adv_rate}
 \sup_{f^*\in\mathcal H(\beta,L)}
 \mathbb E L_{p,r}^{\mathrm{adv}}(\hat f_{\mathrm{T},\lambda},f^*)
 \lesssim
 \left(\log(en)/n\right)^{\frac{2\beta}{2\beta+d}}
 +r^{2(\beta\wedge1)}.
\end{equation}
By (\ref{eq:minimax_adversarial}), TRADES attains the minimax
rate up to logarithmic factors for all $0\leq r\leq1$, without
using $r$ to choose $\lambda$ or $m$. To compare the two procedures,
suppose $0<\beta\leq1$ and use the uniform design and Gaussian
errors of Theorem~\ref{thm:aerm_bias_lower}. Keep the width in
(\ref{eq:trades_adv_rate}) for TRADES and use
$m\asymp\{n/\log^3(en)\}^{d/(2\beta+d)}$ for adversarial ERM,
as in (\ref{eq:resulting_bound_1}). When $r\to0$ and
$r/r_n\to\infty$, with $r_n$ defined in (\ref{eq:r_n_ERM}),
Theorems~\ref{thm:aerm_upper} and~\ref{thm:aerm_bias_lower}
give a worst-case risk of order $r^{2\beta/(\beta+1)}$ for
adversarial ERM. Both terms in (\ref{eq:trades_adv_rate}) are
$o(r^{2\beta/(\beta+1)})$. Thus TRADES has a strictly smaller
worst-case risk in this regime.

However, the upper bound (\ref{eq:trades_adv_upper}) cannot establish the optimal upper bound for $\hat f_{\mathrm{T},\lambda}$ under the localized squared sup-norm loss. For example, suppose $0<\beta\leq1$ and use the same fixed positive $\lambda$ and $m$ discussed above. We have 
\begin{equation}\label{eq:trades_loc_rate}
 \sup_{f^*\in\mathcal H(\beta,L)}
 \mathbb E L_{p,r}^{\mathrm{loc}}(\hat f_{\mathrm{T},\lambda},f^*)
 \lesssim
 \left(\log(en)/n\right)^{2\beta/(2\beta+d)}+r^{2\beta}.
\end{equation}
By Proposition~\ref{prop:local_minimax_rate}, TRADES attains the localized minimax rate up to logarithmic factors when $r\lesssim(\log(en)/n)^{1/(2\beta+d)}$. However, when $r/(\log(en)/n)^{1/(2\beta+d)}\to\infty$, the upper bound in (\ref{eq:trades_loc_rate}) exceeds the minimax rate in (\ref{eq:minimax_local_sup}). 

The following lower bound confirms the suboptimality of TRADES in this regime under the localized squared
sup-norm loss and the global squared sup-norm loss.

\begin{theorem}[Lower bounds under $L_{p,r}^{\mathrm{loc}}$ and $L_\infty$]\label{thm:trades_loc_lower}

Suppose Assumptions~\ref{ass:design} and \ref{ass:noise} hold. For any $\beta>0$ and $L>0$, there exist positive constants $c,C,C_0$ such that, for each $0<r\leq1$ and $\lambda>0$, there is a regression function $f^*_{r,\lambda}\in\mathcal H(\beta,L)$ for which every measurable TRADES estimator $\hat f_{\mathrm{T},\lambda}$ in (\ref{eq:trades}) satisfies
\begin{equation}\label{eq:trades_loc_bias}
 \mathbb E L_\infty
 (\hat f_{\mathrm{T},\lambda},f^*_{r,\lambda}) \geq \mathbb E
 L_{p,r}^{\mathrm{loc}}
 (\hat f_{\mathrm{T},\lambda},f^*_{r,\lambda})
 \geq
 \left[
 c r^{2\beta}
 \left(\frac{\lambda}{1+\lambda}\right)^{\frac{2\beta}{d}}
 -
 C\frac{1+\lambda}{\lambda}
 \frac{(m+1)\log(en)}{n}
 \right]_+,
\end{equation}
for any $p\in\{2,\infty\}$ and $1\leq m\leq n$.
Moreover, in the noiseless setting with $\xi=0$, the same
regression function $f^*_{r,\lambda}$ satisfies
$
 \mathbb E L_\infty
 (\hat f_{\mathrm{T},\lambda},f^*_{r,\lambda}) \geq \mathbb E
 L_{p,r}^{\mathrm{loc}}
 (\hat f_{\mathrm{T},\lambda},f^*_{r,\lambda})
 \geq
 c r^{2\beta}
 \left(\lambda/(1+\lambda)\right)^{2\beta/d}
$
whenever $nr^d\geq C_0$. 
\end{theorem}

We discuss the implications of Theorem~\ref{thm:trades_loc_lower} for the choices of $m$ and $\lambda$ used in (\ref{eq:trades_adv_rate}) and (\ref{eq:trades_loc_rate}). Suppose $0<\beta\leq1$, take $\lambda$ to be a fixed positive constant, and set $m\asymp\{n/\log(en)\}^{d/(2\beta+d)}$. When $r/(\log(en)/n)^{1/(2\beta+d)}\to\infty$, the second term in (\ref{eq:trades_loc_bias}) is of order $(\log(en)/n)^{2\beta/(2\beta+d)}=o(r^{2\beta})$. Combining (\ref{eq:trades_loc_rate}) and (\ref{eq:trades_loc_bias}), we obtain 
\begin{equation*}
 \sup_{f^*\in\mathcal H(\beta,L)}
 \mathbb E L_\infty(\hat f_{\mathrm{T},\lambda},f^*)
 \geq \sup_{f^*\in\mathcal H(\beta,L)}
 \mathbb E L_{p,r}^{\mathrm{loc}}
 (\hat f_{\mathrm{T},\lambda},f^*)
 \asymp r^{2\beta}, 
\end{equation*}
which is suboptimal compared with (\ref{eq:minimax_global_sup}) and (\ref{eq:minimax_local_sup}) when $r$ is relatively large. 

A question of interest is whether the TRADES estimator $\hat f_{\mathrm{T},\lambda}$ can still attain the minimax rate under the global squared sup-norm loss by appropriately choosing the perturbation magnitude $r$ and the penalty parameter $\lambda$. We consider the univariate case, for which the following proposition provides a positive answer when $0<\beta\leq1$. 

\begin{proposition}[Upper bound under $L_\infty$]
\label{thm:trades_global_univariate}

Suppose Assumptions~\ref{ass:design}--\ref{ass:holder} hold
with $d=1$, $\beta>0$, and $B\geq L$.
Let $\lambda\geq\lambda_0>0$ and define
$H\triangleq1\wedge\{r(1\vee\sqrt{\lambda})\}$.
There exist positive constants $C_0,C_1,C$ such that,
if $C_0\log(en)/n\leq r\leq1$ and
$C_1/H\leq m\leq n$, then every measurable TRADES
estimator $\hat f_{\mathrm{T},\lambda}$ in
(\ref{eq:trades}) satisfies
\begin{equation}\label{eq:trades_global_univariate}
\begin{aligned}
 &\sup_{f^*\in\mathcal H(\beta,L)}
 \mathbb E L_\infty(\hat f_{\mathrm{T},\lambda},f^*)\leq C\left[
 H^{2(\beta\wedge1)}
 +\left\{
 \frac{(m+1)\log(en)}{nH}
 \wedge
 \left(\frac{\log(en)}{nH}+\frac1\lambda\right)
 \right\}\right], 
\end{aligned}
\end{equation}
where the constants $C_0,C_1,C$ may depend on $\lambda_0$ but do not depend on $n$, $m$, $r$, or $\lambda$.
\end{proposition}

The proof of Proposition~\ref{thm:trades_global_univariate} adapts the local perturbation analysis of \cite{Peng2026LocalPerturbations} to the TRADES objective in (\ref{eq:trades}). A key step is to construct a local perturbation of the fitted network that simultaneously controls the increase in the empirical squared loss and the TRADES penalty while respecting the prescribed network width. Suppose $0<\beta\leq1$ and take $r=(\log(en)/n)^{\frac{\beta+1}{2\beta+1}}$ and $\lambda=(n/\log(en))^{\frac{2\beta}{2\beta+1}}$. Then, $H=(\log(en)/n)^{1/(2\beta+1)}$ and $H^{2\beta}=\log(en)/(nH)=1/\lambda$. Consequently, for any $C_1(n/\log(en))^{1/(2\beta+1)}\leq m\leq n$, (\ref{eq:trades_global_univariate}) gives
\begin{equation}\label{eq:trades_global_univariate_optimal}
 \sup_{f^*\in\mathcal H(\beta,L)}
 \mathbb E L_\infty(\hat f_{\mathrm{T},\lambda},f^*)
 \lesssim
 \left(\log(en)/n\right)^{\frac{2\beta}{2\beta+1}},
\end{equation}
which attains the minimax rate in (\ref{eq:minimax_global_sup}).

\subsection{Randomized smoothing}\label{subsec:randomized_smoothing}

We first show that setting the smoothing bandwidth $h$ equal to the perturbation radius $r$ establishes a connection between the adversarial risk and the ordinary $L_2$ risk of the base estimator. 

\begin{proposition}\label{prop:rs_oracle}

Under Assumption~\ref{ass:design}, for any bounded measurable $f^*$ and square-integrable base estimator $\hat f$, conditionally on the training sample, 
\begin{equation}\label{eq:rs_oracle}
 L_{p,r}^{\mathrm{adv}}(S_r\hat f,f^*)
 \leq C\left\{\|\hat f-f^*\|_{2,X}^2+
 \inf_g L_{p,r}^{\mathrm{adv}}(g,f^*)\right\}, 
\end{equation}
where $\|v\|_{2,X}^2=\mathbb E_X|v(X)|^2$, and the infimum is over all measurable functions. 
\end{proposition}

Taking expectations in (\ref{eq:rs_oracle}) and then the supremum
over the H\"older class bounds the worst-case adversarial risk of
$S_r\hat f$ in terms of the ordinary squared $L_2$ risk of $\hat f$.
Taking the infimum over base estimators gives
\begin{equation}\label{eq:rs_worst_case}
\begin{split}
     \inf_{\hat f}\sup_{f^*\in\mathcal H(\beta,L)}
 \mathbb E L_{p,r}^{\mathrm{adv}}(\hat f,f^*)  & \leq \inf_{\hat f}\sup_{f^*\in\mathcal H(\beta,L)}
 \mathbb E L_{p,r}^{\mathrm{adv}}(S_r\hat f,f^*) \\
     & \lesssim
 \inf_{\hat f}\sup_{f^*\in\mathcal H(\beta,L)}
 \mathbb E\|\hat f-f^*\|_{2,X}^2
 +\sup_{f^*\in\mathcal H(\beta,L)}\inf_g
 L_{p,r}^{\mathrm{adv}}(g,f^*).
\end{split}
\end{equation}
The first inequality holds because each smoothed estimator is
itself an admissible estimator. Conversely, the loss of any fitted
function is at least its squared $L_2$ error and at least the loss
of the best predictor for the given $f^*$. Thus
\begin{equation}\label{eq:rs_lower_bound}
\inf_{\hat f}\sup_{f^*\in\mathcal H(\beta,L)}
 \mathbb E L_{p,r}^{\mathrm{adv}}(\hat f,f^*) \geq \max\left\{\inf_{\hat f}\sup_{f^*\in\mathcal H(\beta,L)}
 \mathbb E\|\hat f-f^*\|_{2,X}^2 , \sup_{f^*\in\mathcal H(\beta,L)}\inf_g
 L_{p,r}^{\mathrm{adv}}(g,f^*)\right\}. 
\end{equation}
Combining (\ref{eq:rs_worst_case}) with (\ref{eq:rs_lower_bound}), we see that if a base estimator $\hat f$ attains the minimax optimal rate under the standard $L_2$ loss, then its randomized smoothing counterpart $S_r \hat f$ automatically attains the minimax optimal rate under the adversarial risk. 

We next specialize Proposition~\ref{prop:rs_oracle} to the shallow ReLU network least-squares estimator $\hat f_{\mathrm{LS}}$ and further investigate the effect of choosing a smoothing bandwidth $h$ different from the perturbation magnitude $r$.

\begin{theorem}[Upper bound under $L_{p,r}^{\mathrm{adv}}$]\label{thm:rs_adv}
Suppose Assumptions~\ref{ass:design}--\ref{ass:holder} hold with $0<\beta<(d+3)/2$ and $B\geq L$. For $0<h\leq1$,
\begin{equation}\label{eq:rs_adv}
\begin{aligned}
 &\sup_{f^*\in\mathcal H(\beta,L)}
 \mathbb E L_{p,r}^{\mathrm{adv}}(\hat f_{\mathrm{S},h},f^*)\leq C\left[
 \left(1+\frac rh\right)^d
 \left\{m^{-2\beta/d}+\frac{(m+1)\log(en)}n\right\}
 +(r+h)^{2(\beta\wedge1)}\right].
\end{aligned}
\end{equation}
\end{theorem}

Take the network width to be $m\asymp (n/\log(en) )^{d/(2\beta+d)}$. With $h=r\vee n^{-1}$, Theorem~\ref{thm:rs_adv} gives
\begin{equation}\label{eq:rs_adv_rate}
 \sup_{f^*\in\mathcal H(\beta,L)}
 \mathbb E L_{p,r}^{\mathrm{adv}}(\hat f_{\mathrm{S},h},f^*)
 \lesssim
 \left(\log(en)/n\right)^{2\beta/(2\beta+d)}
 +r^{2(\beta\wedge1)} .
\end{equation}
For $r>0$, taking $h=r$ gives the same bound (\ref{eq:rs_adv_rate}). By (\ref{eq:minimax_adversarial}), randomized smoothing attains the minimax rate up to logarithmic factors over the entire range of attack magnitude. The bound is of the same order as that for TRADES in (\ref{eq:trades_adv_rate}). In particular, the same least-squares fit (\ref{eq:rs_ls}) can be used at different attack magnitudes $r$ by adjusting only the
smoothing bandwidth.

Next, we investigate the performance of randomized smoothing under the localized sup-norm loss. 

\begin{theorem}[Upper and lower bounds under $L_{p,r}^{\mathrm{loc}}$]\label{thm:rs_loc}
Suppose Assumptions~\ref{ass:design}--\ref{ass:holder} hold with
$0<\beta<(d+3)/2$ and $B\geq L$. For $0<h\leq1$ and $0\leq r\leq1$,
\begin{equation}\label{eq:rs_loc_upper}
\begin{aligned}
 &\sup_{f^*\in\mathcal H(\beta,L)}
  \mathbb E L_{p,r}^{\mathrm{loc}}(\hat f_{\mathrm{S},h},f^*)\leq C\left[
 \left(1+\frac rh\right)^d
 \left\{m^{-2\beta/d}+\frac{(m+1)\log(en)}n\right\}
 +h^{(2\beta)\wedge4}+(r+h)h^2\right].
\end{aligned}
\end{equation}
If the design distribution is uniform on $\mathcal{X}$, then, for every random error distribution satisfying Assumption~\ref{ass:noise}, 
\begin{equation}\label{eq:rs_loc_lower}
\begin{aligned}
 &\sup_{f^*\in\mathcal H(\beta,L)}
  \mathbb E L_{p,r}^{\mathrm{loc}}(\hat f_{\mathrm{S},h},f^*)\geq c\{h^{(2\beta)\wedge4}+(r+h)h^2\} -C\left\{m^{-2\beta/d}+\left(1+\frac rh\right)\frac{(m+1)\log(en)}n\right\}.
\end{aligned}
\end{equation}
\end{theorem}

Under uniform design, for the network width $m\asymp (n/\log(en) )^{d/(2\beta+d)}$ and the choice $h\asymp r>0$, the two bounds in Theorem~\ref{thm:rs_loc} give
\begin{equation}\label{eq:rs_loc_fixed}
 \sup_{f^*\in\mathcal H(\beta,L)}
  \mathbb E L_{p,r}^{\mathrm{loc}}(\hat f_{\mathrm{S},h},f^*)
 \asymp r^{(2\beta)\wedge3}
\end{equation}
if $(\log(en)/n)^{2\beta/(2\beta+d)}=o(r^{(2\beta)\wedge3})$. By Proposition~\ref{prop:local_minimax_rate}, this rate is suboptimal. In contrast, if $r$ is small, then the optimality under $L_{p,r}^{\mathrm{loc}}$ can be achieved. To see this, suppose $0<\beta\leq1$ and define $h_n=(\log(en)/n)^{1/(2\beta+d)}$. For the width
$m\asymp (n/\log(en) )^{d/(2\beta+d)}$, the right-hand side of (\ref{eq:rs_loc_upper}) has order $(1+r/h)^d h_n^{2\beta}+h^{2\beta}$. A bandwidth minimizing its order is
\begin{equation}\label{eq:rs_loc_bandwidth}
 h\asymp
 \begin{cases}
  h_n,&0\leq r\leq h_n,\\
  (h_n^{2\beta}r^d)^{1/(2\beta+d)},&h_n<r\leq1.
 \end{cases}
\end{equation}
It follows that
\begin{equation}\label{eq:rs_loc_rate}
 \sup_{f^*\in\mathcal H(\beta,L)}
  \mathbb E L_{p,r}^{\mathrm{loc}}(\hat f_{\mathrm{S},h},f^*)
 \lesssim h_n^{2\beta}
 \left\{1\vee\left(r/h_n\right)^{2\beta d/(2\beta+d)}\right\}.
\end{equation}
For $r\lesssim h_n$, this gives the minimax rate in (\ref{eq:minimax_local_sup}) up to logarithmic
factors. 

Since $L_\infty\geq L_{p,r}^{\mathrm{loc}}$, the same lower
bound rules out minimax optimality under the global squared
sup-norm loss in the regime of (\ref{eq:rs_loc_fixed}) with
$h\asymp r$. The global loss itself does not depend on $r$.
We next investigate how the choice of $h$ affects the global
loss in one dimension.

\begin{proposition}[Upper bound under $L_\infty$]
\label{thm:rs_one_upper}
Suppose $d=1$, $X$ is uniform on $[0,1]$, $B>L>0$, and
Assumptions~\ref{ass:noise} and~\ref{ass:holder} hold with $\beta>0$.
For $m_0\leq m\leq n$ and $0<h\leq1$,
\begin{equation}\label{eq:rs_one_upper}
\begin{aligned}
 &\sup_{f^*\in\mathcal H(\beta,L)}
  \mathbb E L_\infty(\hat f_{\mathrm{S},h},f^*)\leq C\left[
 h^{2(\beta\wedge1)}
 +\frac{m^{-\{2(\beta\wedge2)+1\}}}{h}
 +\frac{\log(en)}{nh}
 +\left\{\frac{(m+1)\log(en)}{nh}\right\}^2\right], 
\end{aligned}
\end{equation}
where $m_0$ is an absolute constant, and $C$ may depend on $B$ and $L$.
\end{proposition}

For $0<\beta\leq1$, the approximation term in
(\ref{eq:rs_one_upper}) is smaller than that in
(\ref{eq:rs_global_upper}) by a factor of $m$.
The contribution of order $(m+1)\log(en)/(nh)$ in the general
bound now enters the squared risk through its square and the
additional term $\log(en)/(nh)$. Taking
\begin{equation}\label{eq:rs_one_tuning}
 m\asymp \{n/\log(en)\}^{1/\{(\beta\wedge1)+2\}},\qquad
 h\asymp \{\log(en)/n\}^{1/\{(\beta\wedge1)+2\}}
\end{equation}
yields
\begin{equation}\label{eq:rs_one_rate}
 \sup_{f^*\in\mathcal H(\beta,L)}
 \mathbb E L_\infty(\hat f_{\mathrm{S},h},f^*)
 \lesssim
 \left(\log(en)/n\right)^{
  2(\beta\wedge1)/\{(\beta\wedge1)+2\}} .
\end{equation}
For $\beta=1$ this is the minimax rate $(\log(en)/n)^{2/3}$.
For $0<\beta<1$, the lower bound (\ref{eq:rs_cosine}) in
Section~\ref{app:rs_one_upper} shows that this particular choice
of $h$ gives a strictly slower rate than (\ref{eq:minimax_global_sup}).

Table~\ref{tab:summary} summarizes the regimes in which we
establish minimax optimality up to logarithmic factors.
The global sup-norm guarantees in the last column are univariate.
\begin{table}[!htbp]
\centering
\begin{threeparttable}
\caption{Summary of the regimes of $r$ under which the three
procedures attain the minimax rates for regression estimation,
up to logarithmic factors, for $0<\beta\leq1$.}
\label{tab:summary}
\small
\renewcommand{\arraystretch}{1.3}
\setlength{\tabcolsep}{8pt}
\begin{tabular}{lccc}
\toprule
Method
& \shortstack{Adversarial\\loss}
& \shortstack{Localized\\sup-norm loss}
& \shortstack{Global\\sup-norm loss}\\
\midrule
Adversarial ERM
& Small $r$ & Small $r$ & Specific $r$\\
TRADES
& All $r$ & Small $r$ & Specific $r$\\
Randomized smoothing
& All $r$ & Small $r$ & Specific $h$ ($\beta=1$)\\
\bottomrule
\end{tabular}
\begin{tablenotes}[flushleft]
\footnotesize
\item Note: For adversarial ERM, small $r$ means $r\lesssim r_n$ in
(\ref{eq:r_n_ERM}). For the other two procedures it means
$r\lesssim\{\log(en)/n\}^{1/(2\beta+d)}$. All $r$ means $0\leq r\leq1$.
The last column uses the assumptions and tuning choices of
Propositions~\ref{prop:aerm_global_upper},
\ref{thm:trades_global_univariate}, and~\ref{thm:rs_one_upper},
respectively.
\end{tablenotes}
\end{threeparttable}
\end{table}

\section{Numerical experiments}\label{sec:simulation}

\subsection{Simulation studies}\label{sec:simulation_studies}

\begin{figure}[!t]
\centering
\includegraphics[width=\linewidth]{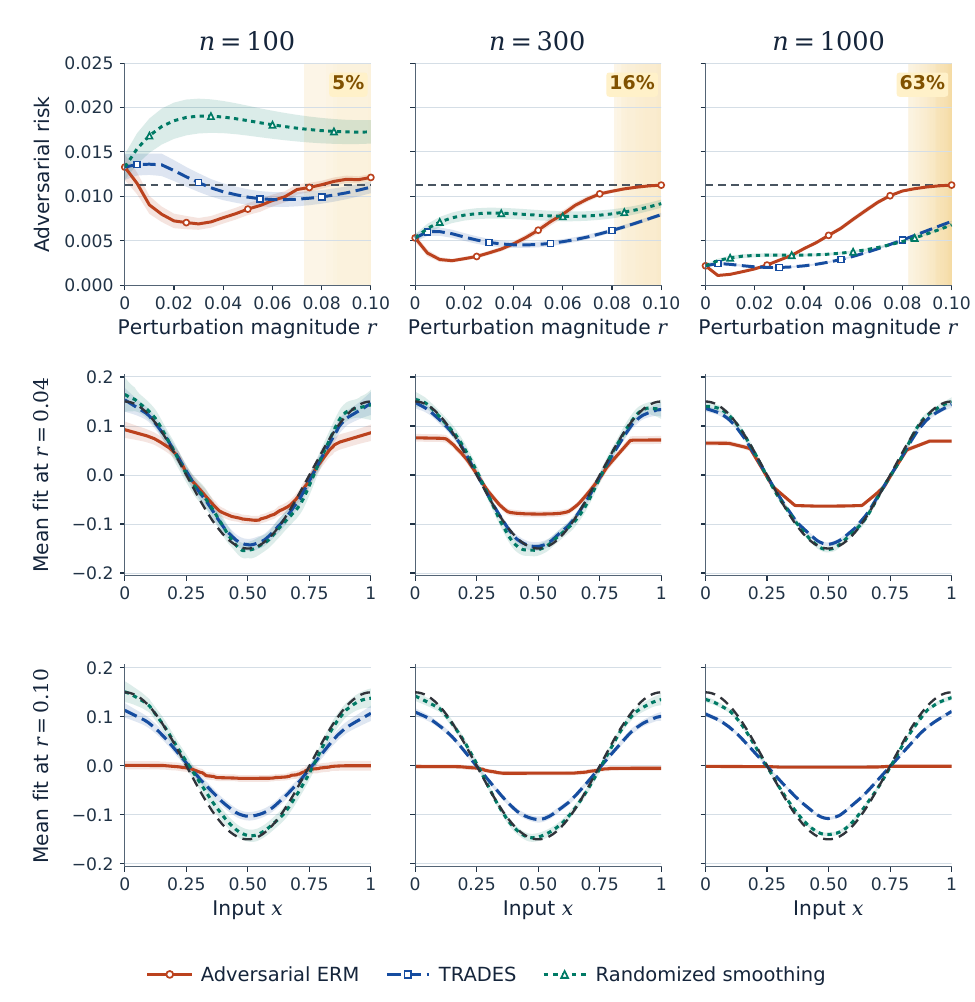}
\caption{Comparison of the three competing methods under the adversarial squared loss $L_{p,r}^{\mathrm{adv}}$ in Case~1. The first row shows the averaged adversarial loss, with the horizontal dashed line representing the adversarial loss of the zero function. The second and third rows show the mean fitted functions of the three methods at $r=0.04$ and $r=0.10$, respectively, with the black dashed curves representing the true regression function $f^*_1$.}
\label{fig:cosine}
\end{figure}

\begin{figure}[!t]
\centering
\includegraphics[width=\linewidth]{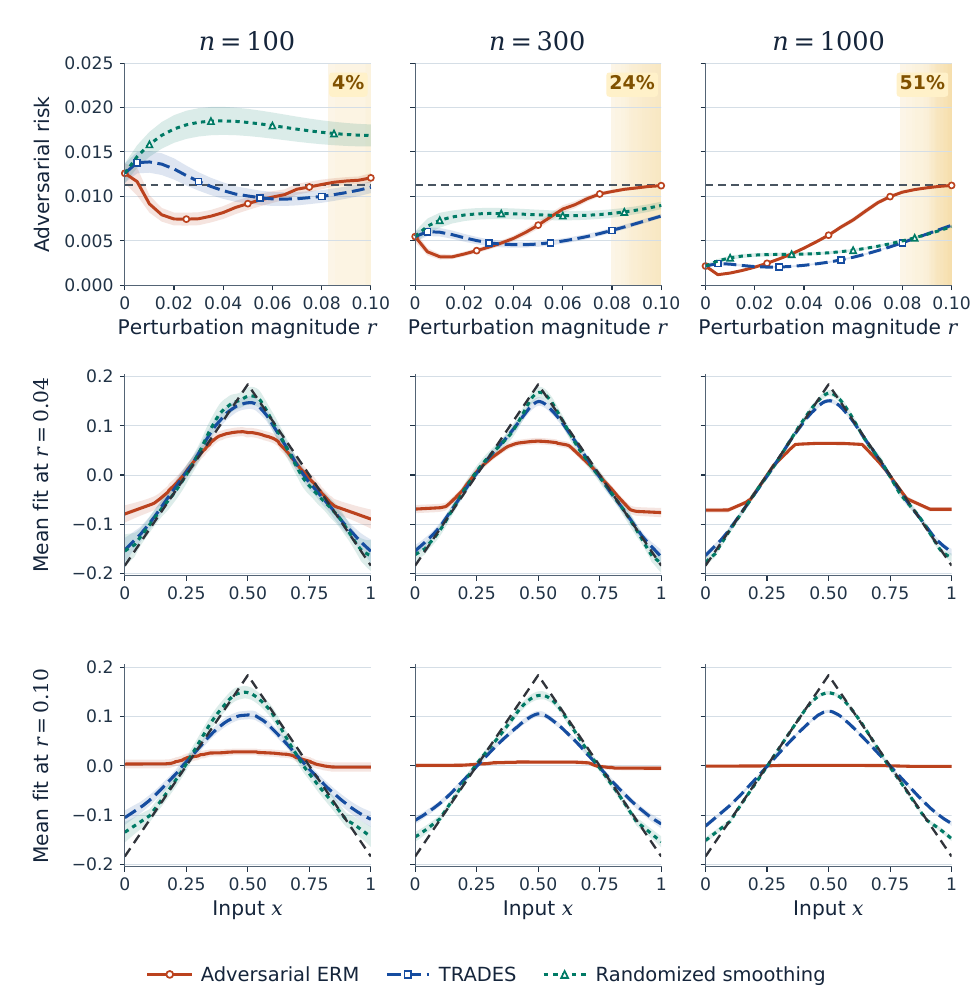}
\caption{Comparison of the three competing methods under the adversarial squared loss $L_{p,r}^{\mathrm{adv}}$ in Case~2. The first row shows the averaged adversarial loss, with the horizontal dashed line representing the adversarial loss of the zero function. The second and third rows show the mean fitted functions of the three methods at $r=0.04$ and $r=0.10$, respectively, with the black dashed curves representing the true regression function $f^*_2$.}
\label{fig:tent}
\end{figure}

In this section, we conduct numerical simulations to compare the performance of adversarial ERM, TRADES, and randomized smoothing in regression estimation under adversarial input perturbations. The simulation data are generated from the regression model in (\ref{eq:regression_model}), with $d = 1$, $X \sim \mathrm{Unif}[0, 1]$, and $\xi\sim N(0,0.3^2)$ independent of $X$. For the regression function $f^*$, we consider two cases: 
\begin{description}
  \item[Case 1:] $f_1^*(x)=0.15\cos(2\pi x)$; 
  \item[Case 2:] $f_2^*(x)=0.15\sqrt{3/2}\,(1-4|x-1/2|)$. 
\end{description}
Both functions have mean zero and the same squared $L_2$ norm. We consider sample sizes $n=100$, $300$, and $1000$. To estimate the regression function from the simulated data, we consider shallow ReLU networks with widths $m = 5$, $7$, and $10$ for each of the three sample sizes. The attack magnitude $r$ is varied from $0$ to $0.1$. The adversarial ERM estimator is implemented as in (\ref{eq:adversarial_erm}). We take $\lambda=1$ for TRADES and $h=r$ for randomized smoothing, as suggested by our optimality theory. We conduct 100 independent replications. The performance of the three competing methods under the adversarial squared loss in (\ref{eq:adversarial_loss}) is presented in Figures~\ref{fig:cosine}--\ref{fig:tent}. 

The first rows of Figures~\ref{fig:cosine} and~\ref{fig:tent} show the adversarial squared loss averaged over $100$ independent replications as a function of the perturbation magnitude $r$. On the right side of each panel, the gold shading becomes progressively darker as $r$ increases toward $0.10$. Darker shading indicates a larger proportion of replications in which the constant function $f(x)\equiv\bar Y$ is a global minimizer of the empirical adversarial loss in (\ref{eq:adversarial_erm}). The percentage in the upper right corner of each panel gives the corresponding proportion at $r=0.10$. The second and third rows of Figures~\ref{fig:cosine} and~\ref{fig:tent} show the mean fitted functions of the three methods at $r=0.04$ and $r=0.10$, respectively. 

The patterns observed in Figures~\ref{fig:cosine}--\ref{fig:tent} are broadly consistent with our theoretical understanding. For example, we observe that as the attack magnitude $r$ gradually increases from $0.02$ to $0.1$, the adversarial risk of all three methods shows an upward trend. This is consistent with (\ref{eq:minimax_adversarial}), which indicates that no method can maintain the standard minimax rate when $r$ becomes large. The relative performance of the three competing methods also supports our optimality results in Section~\ref{sec:main}. Specifically, when $r$ is relatively small, we see that the adversarial ERM estimator exhibits lower adversarial risk than the other two methods for $n = 100, 300$, and comparable performance for $n=1000$. In contrast, when $r$ is relatively large (e.g., $r>0.06$), we observe degraded performance of the adversarial ERM estimator. More severely, when $r>0.08$, as seen in the third row of Figures~\ref{fig:cosine} and~\ref{fig:tent}, the adversarial ERM estimator merely mimics the trivial estimator $f(x)\equiv\bar Y$. This observation aligns with the suboptimality results in Section~\ref{subsec:adv_erm}, which show that adversarial ERM can induce excessive penalization when $r$ is large enough to cause substantial bias in estimation. For example, as shown in the first row of Figure~\ref{fig:cosine}, when $n = 1000$ and $r = 0.1$, in $63\%$ of replications the adversarial ERM estimator coincides with the trivial estimator $f(x)\equiv\bar Y$. 

We observe that TRADES with the regularization parameter fixed at $\lambda=1$ performs consistently well compared with adversarial ERM and randomized smoothing over the entire range of $r$ considered. For example, in Case~1, when $n=300$ and $r=0.05$, the adversarial risks of adversarial ERM, TRADES, and randomized smoothing are $6.18\mathrm{e}{-3}\,(1.9\mathrm{e}{-4})$, $4.57\mathrm{e}{-3}\,(1.7\mathrm{e}{-4})$, and $7.87\mathrm{e}{-3}\,(3.0\mathrm{e}{-4})$, respectively, with standard errors in parentheses. This observation is consistent with our theoretical finding that TRADES can attain the minimax rate under the adversarial squared loss over the entire range of $r$ with a fixed regularization parameter. For randomized smoothing, we observe that when the sample size is small (e.g., $n=100$), its relatively poor performance may be attributed in part to the large variability of the underlying least-squares estimator. As the sample size increases, its performance improves considerably and becomes comparable to that of TRADES, particularly for relatively large values of $r$.

Finally, we examine the performance of the three competing methods under the localized squared sup-norm loss $L_{p,r}^{\mathrm{loc}}$ and the global squared sup-norm loss $L_\infty$. In Case~1 with $n=1000$ and $r=0.04$, the risks of adversarial ERM, TRADES, and randomized smoothing, are $4.53\mathrm{e}{-3}\,(1.2\mathrm{e}{-4})$, $1.09\mathrm{e}{-3}\,(4\mathrm{e}{-5})$, and $2.43\mathrm{e}{-3}\,(8\mathrm{e}{-5})$ under $L_{p,r}^{\mathrm{loc}}$, and $1.073\mathrm{e}{-2}\,(3.6\mathrm{e}{-4})$, $3.63\mathrm{e}{-3}\,(2.0\mathrm{e}{-4})$, and $7.31\mathrm{e}{-3}\,(3.5\mathrm{e}{-4})$ under $L_\infty$, respectively. When $r$ increases to $0.10$, the corresponding risks become $1.907\mathrm{e}{-2}\,(5\mathrm{e}{-5})$, $2.70\mathrm{e}{-3}\,(8\mathrm{e}{-5})$, and $1.19\mathrm{e}{-3}\,(5\mathrm{e}{-5})$ under $L_{p,r}^{\mathrm{loc}}$, and $2.506\mathrm{e}{-2}\,(2.3\mathrm{e}{-4})$, $5.01\mathrm{e}{-3}\,(2.2\mathrm{e}{-4})$, and $2.63\mathrm{e}{-3}\,(1.4\mathrm{e}{-4})$ under $L_\infty$, respectively. The deterioration in the performance of adversarial ERM and TRADES can be attributed in part to the increasing estimation bias observed in the second and third rows of Figures~\ref{fig:cosine}--\ref{fig:tent}, which is consistent with our theoretical findings that these adversarial training methods are generally not optimal in sup-norm losses unless $r$ is properly selected.

\subsection{Real data examples}

In this subsection, we compare the three adversarial training procedures using two real datasets. The first is the electricity demand dataset for Australia,\footnote{\url{https://pkg.robjhyndman.com/fpp2/reference/elecdemand.html}}. We take the temperature as the input variable and the electricity demand as the response variable. We fit this dataset using shallow ReLU networks with width $m=10$. The second is the Combined Cycle Power Plant dataset from the UCI Machine Learning Repository,\footnote{\url{https://doi.org/10.24432/C5002N}} which contains $9,568$ observations. There are four input variables, and the response variable is the net hourly electrical power output of the plant. We fit this dataset using shallow ReLU networks with width $m=12$. For both datasets, we normalize each input variable to $[0,1]$. For the attack magnitude, we consider $r=0.01$, $0.02$, and $0.04$, with $p=\infty$ in (\ref{eq:adversarial_ball}). For each $r$, the regularization parameter $\lambda$ for TRADES and the multiplier $k$ of the bandwidth $h = kr$ for randomized smoothing are selected separately by cross-validation from $\{1/4,1/2,1,2,4\}$.

\begin{figure}[!htbp]
\centering
\includegraphics[width=\linewidth]{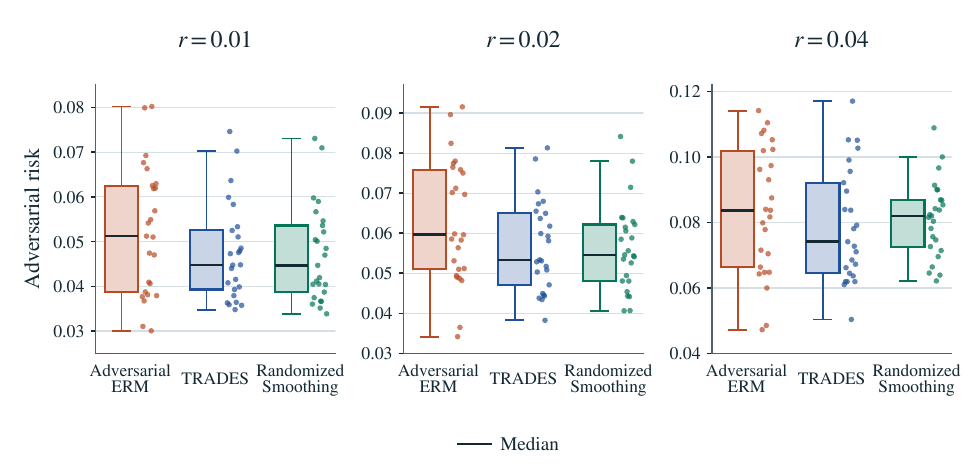}
\caption{Comparison of the three competing methods under the adversarial risk for the electricity demand dataset ($d=1$). Each dot represents the estimated adversarial risk on one test fold.}
\label{fig:data1}
\end{figure}

\begin{figure}[!htbp]
\centering
\includegraphics[width=\linewidth]{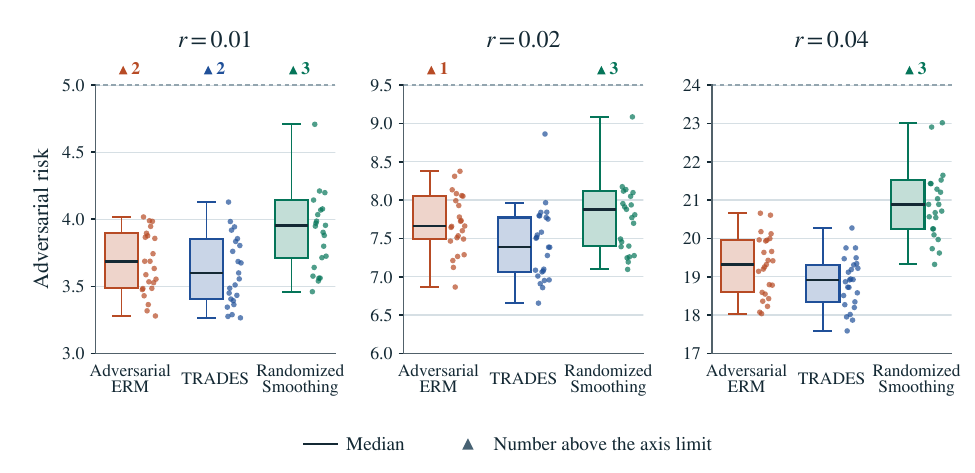}
\caption{Comparison of the three competing methods under the adversarial risk for the Combined Cycle Power Plant dataset ($d=4$). Each dot represents the estimated adversarial risk on one test fold.}
\label{fig:data2}
\end{figure}

To evaluate the performance of the three competing methods under the adversarial squared loss in (\ref{eq:adversarial_loss}), we construct a reference estimate of $f^*$ using local linear regression. Specifically, for a test sample indexed by $I$, we further divide it into five folds. For each $i\in I$, we construct a reference estimate $\widetilde f_i(X_i)$ by fitting a local linear regression using the $100$ nearest neighbors of $X_i$ from the other four folds. We then estimate the adversarial risk of $\hat f$ by
$
 \widehat L_{\infty,r}^{\mathrm{adv}}(\hat f)
 \triangleq
 1/|I|\sum_{i\in I}
 \sup_{x'\in B_\infty(X_i,r)}
 |\hat f(x')-\widetilde f_i(X_i)|^2.
$
We conduct five-fold cross-validation for method evaluation. For the electricity demand dataset, we divide the observations into $365$ consecutive blocks of $48$ observations each and randomly assign these blocks to the five folds to account for the temporal dependence. For the power plant dataset, we randomly assign individual observations to the five folds. Each time, we reserve one fold for testing and use the remaining four folds for model training and tuning, with the tuning parameters selected by an inner four-fold cross-validation. The boxplots of the adversarial risk for each method are presented in Figures~\ref{fig:data1} and~\ref{fig:data2}, respectively. 

From Figure~\ref{fig:data1}, we observe that both TRADES and randomized smoothing perform better than adversarial ERM in the univariate regression setting for all three values of $r$ considered. For example, when $r=0.02$, the adversarial risks of adversarial ERM, TRADES, and randomized smoothing are $6.287\mathrm{e}{-2}\,(2.06\mathrm{e}{-3})$, $5.670\mathrm{e}{-2}\,(2.34\mathrm{e}{-3})$, and $5.647\mathrm{e}{-2}\,(2.26\mathrm{e}{-3})$, respectively. In the multivariate regression setting, as shown in Figure~\ref{fig:data2}, TRADES continues to exhibit an advantage over adversarial ERM, while randomized smoothing performs worse than adversarial ERM. A related difficulty associated with randomized smoothing in higher dimensions has been discussed by \cite{Kumar2020Curse} in the context of certified robustness for classification.

\section{Extended discussion on adversarial prediction risk}\label{subsec:predictive_loss}

In the preceding sections, we evaluate the performance of $\hat f$ in estimating $f^*(X)$ under adversarial input perturbations. An alternative is to evaluate its performance in predicting a future response $Y$
\citep[see, e.g.,][]{Szegedy2014Intriguing, Goodfellow2015Explaining, Madry2018Towards}. Under the squared loss, the corresponding adversarial prediction loss is
\begin{equation}\label{eq:adversarial_prediction_risk}
 L_{p,r}^{\mathrm{pred}}(\hat f)
 \triangleq \mathbb E_{X,Y}\left[
 \sup_{z\in B_p(X,r)}|\hat f(z)-Y|^2\right], 
\end{equation}
where the expectation over the test pair $(X,Y)$ is independent of $\mathcal D_n$. 

\subsection{An observation from numerical experiments}

An interesting observation from the numerical experiments in Section~\ref{sec:simulation} is that the ranking of the three procedures can be reversed when we use $L_{p,r}^{\mathrm{pred}}$ as the robustness measure. Specifically, recall that in Case~1 with $n=1000$ and $r=0.10$ in Section~\ref{sec:simulation_studies}, adversarial ERM has the largest $L_{p,r}^{\mathrm{adv}}$ loss in regression estimation, because the constant function $f(x)\equiv\bar Y$ is frequently selected as a global minimizer of the empirical adversarial loss and hence leads to large bias. However, adversarial ERM attains the smallest adversarial prediction loss among three methods; see Table~\ref{tab:pred_decomp} for details. This observation suggests that the seemingly trivial estimator $f(x)\equiv\bar Y$ could be preferable under the adversarial prediction risk. 

\begin{table}[!htbp]
\centering
\caption{Comparison of the adversarial risk for regression estimation and the adversarial prediction risk in Case~1 with $n=1000$ and $r=0.10$ in Section~\ref{sec:simulation_studies}. Entries are means with standard errors in parentheses, in units of
$10^{-3}$. The noise variance is $90$ in these units, and $D_{p,r}$
is defined in (\ref{eq:adv_prediction_decomposition}).}\label{tab:pred_decomp}
\small
\begin{tabular}{@{}lrrr@{}}
\toprule
Method & $L_{p,r}^{\mathrm{adv}}$ &$L_{p,r}^{\mathrm{pred}}$ &$D_{p,r}$\\
\midrule
Adversarial ERM & $11.266\,(0.019)$ &$101.403\,(0.020)$ &$0.137\,(0.027)$\\
TRADES & $7.173\,(0.035)$ &$114.430\,(0.150)$ &$17.257\,(0.165)$\\
Randomized smoothing & $6.784\,(0.055)$ &$120.893\,(0.241)$ &$24.109\,(0.234)$\\
\bottomrule
\end{tabular}
\end{table}

To explain this reversal, let $M_f(x)$ and $V_f(x)$ denote the
midpoint and half-range of a bounded measurable function $f$
on $B_p(x,r)$. Explicitly, with
$f_+(x)=\sup_{z\in B_p(x,r)}f(z)$ and
$f_-(x)=\inf_{z\in B_p(x,r)}f(z)$, put
$M_f(x)=\{f_+(x)+f_-(x)\}/2$ and
$V_f(x)=\{f_+(x)-f_-(x)\}/2$.
For any $y\in\mathbb R$,
$\sup_{z\in B_p(x,r)}|f(z)-y|=|y-M_f(x)|+V_f(x)$.
Squaring, conditioning on $X$, and using
$\mathbb E(\xi\mid X)=0$ give
\[
 L_{p,r}^{\mathrm{pred}}(f)
 =L_{p,r}^{\mathrm{adv}}(f,f^*)+\mathbb E\xi^2+D_{p,r}(f,f^*),
\]
where
\begin{equation}\label{eq:adv_prediction_decomposition}
\begin{aligned}
 D_{p,r}(f,f^*)
 &\triangleq 2\mathbb E_X\left[V_f(X)\left\{
 \mathbb E\bigl[|Y-M_f(X)|\mid X\bigr]
 -|f^*(X)-M_f(X)|\right\}\right].
\end{aligned}
\end{equation}
By Jensen's inequality, $D_{p,r}(f,f^*)$ is nonnegative, and it
vanishes for any constant function. Under independent
$N(0,\sigma^2)$ errors, the expression in braces in
(\ref{eq:adv_prediction_decomposition}) equals
$2\mathbb E_\xi[(\xi-|f^*(X)-M_f(X)|)_+]$. Its maximum is
$\mathbb E|\xi|=\sigma\sqrt{2/\pi}$, attained at $M_f(X)=f^*(X)$.
Thus, when the fitted range is centered at $f^*(X)$ almost surely,
the additional term is $2\sigma\sqrt{2/\pi}\,\mathbb E_X V_f(X)$.
In Table~\ref{tab:pred_decomp}, TRADES reduces the estimation loss
relative to adversarial ERM by $4.093\times10^{-3}$, but increases
$D_{p,r}$ by $17.120\times10^{-3}$. The latter increase more than
offsets the reduction in estimation loss. The same comparison
explains the reversal for randomized smoothing.

\subsection{Comparison of minimax risks}\label{subsec:prediction_minimax}

We next ask how $D_{p,r}$ affects the attainable rates under
the two criteria. Throughout this subsection, the errors are
i.i.d.\ $N(0,\sigma^2)$ with $\sigma>0$, independent of the inputs.
We subtract the noise variance common to all predictors and define
\begin{align*}
 R_{\mathrm{adv}}(\hat f)
 &\triangleq\sup_{f^*\in\mathcal H(\beta,L)}
     \mathbb E L_{p,r}^{\mathrm{adv}}(\hat f,f^*),\\
 R_{\mathrm{pred}}(\hat f)
 &\triangleq\sup_{f^*\in\mathcal H(\beta,L)}
     \{\mathbb E L_{p,r}^{\mathrm{pred}}(\hat f)-\sigma^2\}.
\end{align*}
This centering retains the cost of an attack even when the
regression function is known.

\begin{theorem}[Minimax risk comparison]\label{thm:pred_minimax}
Suppose Assumption~\ref{ass:design} holds and the errors are i.i.d.\
$N(0,\sigma^2)$ with $\sigma>0$, independent of the inputs. Let $\beta>0$,
$\alpha=\beta\wedge1$, $p\in\{2,\infty\}$, and $0\leq r\leq1$.
Then
\begin{equation}\label{eq:pred_minimax}
 \inf_{\hat f}R_{\mathrm{pred}}(\hat f)\asymp
 n^{-\frac{2\beta}{2\beta+d}}+r^{\frac{2\alpha}{1+\alpha}},
\end{equation}
with the infimum taken over all measurable estimators. Moreover,
every estimator $\hat f$ with finite risks satisfies
\begin{equation}\label{eq:pred_tradeoff}
 R_{\mathrm{pred}}(\hat f)\gtrsim R_{\mathrm{adv}}(\hat f)
       +r\{R_{\mathrm{adv}}(\hat f)\}^{-\frac{1-\alpha}{2\alpha}} .
\end{equation}
For any fixed $B\geq L$, there exist constants $K,t_0>0$ such that
for $n^{-2\beta/(2\beta+d)}+r^{2\alpha}\leq t\leq t_0$,
\begin{equation}\label{eq:pred_third}
 \inf_{\substack{\|\hat f\|_\infty\leq B\\ R_{\mathrm{adv}}(\hat f)\leq Kt}}
 \sup_{f^*\in\mathcal H(\beta,L)}
      \mathbb E D_{p,r}(\hat f,f^*)
 \asymp r t^{-\frac{1-\alpha}{2\alpha}},
\end{equation}
where the constants do not depend on $n$, $r$, $t$, or $p$.
\end{theorem}

Theorem~\ref{thm:pred_minimax} gives the minimax rate for the
centered prediction risk. Equation~(\ref{eq:pred_third}) quantifies
how small $D_{p,r}$ can be when the estimator also has to estimate
$f^*$ accurately. Can a single estimator attain both minimax rates?
For $0<\beta<1$, suppose $r\to0$ and
$rn^{(\beta+1)/(2\beta+d)}\to\infty$. By (\ref{eq:pred_tradeoff}),
any estimator attaining the prediction rate in (\ref{eq:pred_minimax})
must satisfy
$R_{\mathrm{adv}}(\hat f)\asymp r^{2\beta/(1+\beta)}$, which is of strictly larger
order than the minimax estimation risk in (\ref{eq:minimax_adversarial}). Thus, no estimator can attain both
minimax rates in this regime. When $r\lesssim n^{-(\beta+1)/(2\beta+d)}$,
both rates can be attained by the same estimator. For $\beta\geq1$,
simultaneous optimality is possible for all $0\leq r\leq1$.
The proofs are given in Section~\ref{app:pred} of the Appendix.

We next return to the three adversarial training procedures. For $0<\beta<(d+3)/2$, $B\geq L$, and
$1\leq m\leq n$, the proof of Theorem~\ref{thm:aerm_upper} also gives
\begin{equation}\label{eq:pred_aerm}
 R_{\mathrm{pred}}(\hat f_{\mathrm A})\lesssim
 m^{-2\beta/d}+\frac{(m+1)\log^3(en)}n+r^{2\alpha/(1+\alpha)} .
\end{equation}
Thus, with $m\asymp\{n/\log^3(en)\}^{d/(2\beta+d)}$, adversarial ERM
attains (\ref{eq:pred_minimax}) up to logarithmic factors throughout
$0\leq r\leq1$. Table~\ref{tab:pred_ranking} compares the
three procedures when $0<\beta\leq1$, $r\to0$, and
$r\gtrsim\{\log(en)/n\}^{1/(2\beta+d)}$. We use the preceding
width for adversarial ERM and the choices in
(\ref{eq:trades_adv_rate}) and (\ref{eq:rs_adv_rate}) for TRADES
and randomized smoothing, respectively. For $0<\beta<1$, the
ranking by worst-case rates reverses across the two criteria.
At $\beta=1$, all three procedures attain the prediction rate,
while only TRADES and randomized smoothing attain the estimation
rate under these choices. The finite-sample comparison in
Table~\ref{tab:pred_decomp} concerns a particular regression function.

\begin{table}[!htbp]
\centering
\caption{Comparison of the worst-case adversarial estimation and
centered prediction risks of the three procedures when $0<\beta\leq1$,
$r\to0$, and $r\gtrsim\{\log(en)/n\}^{1/(2\beta+d)}$.}
\label{tab:pred_ranking}
\small
\renewcommand{\arraystretch}{1.4}
\setlength{\tabcolsep}{12pt}
\begin{tabular}{lcc}
\toprule
Method
& $R_{\mathrm{adv}}(\hat f)$
& $R_{\mathrm{pred}}(\hat f)$ \\
\midrule
Adversarial ERM
& $r^{2\beta/(1+\beta)}$
& $r^{2\beta/(1+\beta)}$ \\
TRADES
& $r^{2\beta}$
& $r^\beta$ \\
Randomized smoothing
& $r^{2\beta}$
& $r^\beta$ \\
\midrule
Minimax rate
& $r^{2\beta}$
& $r^{2\beta/(1+\beta)}$ \\
\bottomrule
\end{tabular}
\end{table}

\section{Conclusion}\label{sec:discussion}

This paper is motivated by the observation that widely used adversarial training procedures are primarily compared and evaluated through empirical studies on benchmark datasets. Despite their empirical success, whether their performance can be further improved in a statistical minimax sense remains largely unexplored. Building on the minimax benchmark established in \cite{Peng2025Adversarial}, we investigate the minimax optimality of adversarial ERM, TRADES, and randomized smoothing under the adversarial squared loss in nonparametric regression. Our main finding is that adversarial ERM is provably suboptimal in the large-$r$ regime under the adversarial risk for regression estimation, whereas TRADES and randomized smoothing, with appropriate tuning, can attain the minimax rate up to logarithmic factors over the entire range of $r$. Our further investigation under the localized and global squared sup-norm losses reveals that minimax optimality under the adversarial squared loss does not necessarily carry over to these stronger robustness criteria. 

This paper also clarifies the relative performance of the three adversarial training procedures under the adversarial prediction risk. Interestingly, adversarial ERM, which is suboptimal for adversarial regression estimation in the large-$r$ regime, attains the minimax rate for the centered adversarial prediction risk up to logarithmic factors over the entire range of $r$. Conversely, for $0<\beta<1$, TRADES and randomized smoothing with the tuning parameters chosen for regression estimation become suboptimal for adversarial prediction in the large-$r$ regime considered in Table~\ref{tab:pred_ranking}. Our further investigation reveals a fundamental incompatibility between the two criteria. When $0<\beta<1$, $r\to0$, and $rn^{(\beta+1)/(2\beta+d)}\to\infty$, no estimator can simultaneously attain the two minimax rates. As illustrated by our numerical experiments, minimizing the empirical adversarial prediction loss may even favor a constant function when $r$ is relatively large, leading to poor regression estimation despite its superior adversarial prediction performance.

Several directions deserve further investigation. By adapting the recently developed local perturbation analysis of \cite{Peng2026LocalPerturbations}, this paper takes a first step toward understanding the global sup-norm convergence of adversarially trained shallow neural network estimators in univariate regression. Extending this analysis to multivariate regression is of considerable interest. Since sup-norm convergence is not the main focus of this paper, we leave a systematic investigation of this issue for future work. In addition, it would be interesting to extend our analysis to deep neural networks and investigate how overparameterization affects the statistical optimality of adversarial training procedures. 

\section*{Statement on AI use}

During the preparation of this work, the author used OpenAI's ChatGPT (GPT-6.2 Sol) to assist with verification of technical details and refinement of the presentation. The author led the development of the research questions, theoretical framework, mathematical analysis, and interpretation of the results. The author takes full responsibility for the content of the publication.

\clearpage
\appendix

\section*{Appendix}
\addcontentsline{toc}{section}{Appendix}
\renewcommand{\thesection}{\Alph{section}}
\renewcommand{\thesubsection}{\thesection.\arabic{subsection}}
\renewcommand{\thesubsubsection}{\thesubsection.\arabic{subsubsection}}
\renewcommand{\theparagraph}{\thesubsubsection.\arabic{paragraph}}
\numberwithin{equation}{section}
\renewcommand{\theequation}{\thesection.\arabic{equation}}

\section{Proof of Proposition~\ref{prop:local_minimax_rate}}\label{app:prop1}

For a function $u$ of the input, write $\|u\|_{2,X}^2=\int u^2\,d\mathbb P_X$ and $\|u\|_{\infty,Q}=\sup_{x\in Q}|u(x)|$. Define $\rho=r\wedge1$ and $h=\{\log(e+\rho n^{1/(2\beta+d)})/n\}^{1/(2\beta+d)}$. We show that the minimax risk under the localized sup-norm risk is of order $h^{2\beta}$. We may take $n$ sufficiently large such that $h\leq1$.

\subsection{Upper bound}

We apply the intermediate bounds for the piecewise local polynomial estimator in \citet[Lemma~5 and equations~(B.46) and~(B.81)]{Peng2025Adversarial}. Take $q=2$, bandwidth $h$, $M=\lceil h^{-1}\rceil$ cells along each coordinate, polynomial degree $\lceil\beta\rceil$, and regularization parameter $(nh^d)^{-1}$. Here, $Mh\geq1$, $M=O(n^{1/(2\beta+d)})$, and $nh^d\geq n^{2\beta/(2\beta+d)}$, so the required growth conditions in \cite{Peng2025Adversarial} hold. Since $B_p(x,r)\subseteq B_\infty(x,\rho\vee h)$, at most $C_d(1+\rho/h)^d$ cells meet the perturbation set. The approximation error on each cell is $O(M^{-\beta})$. Thus, uniformly in $x$ and $f^*\in\mathcal H(\beta,L)$, \cite{Peng2025Adversarial} proves 
\[
 \mathbb E\sup_{z\in B_p(x,r)}|\hat f(z)-f^*(z)|^2
 \lesssim h^{2\beta}+\frac{\log(e+\rho/h)}{nh^d}
 \lesssim h^{2\beta}, 
\]
where the last step follows from $\log(e+\rho/h)\leq \log(e+\rho n^{1/(2\beta+d)})=nh^{2\beta+d}$.
Integration with respect to $\mathbb P_X$ proves the upper bound.

\subsection{Lower bound}

If $\rho n^{1/(2\beta+d)}$ is bounded, the result follows from
(\ref{eq:minimax_adversarial}) with $r=0$, since
$L_{p,r}^{\mathrm{loc}}(\hat f,f^*)\geq\|\hat f-f^*\|_{2,X}^2$.
We may therefore assume that $\rho n^{1/(2\beta+d)}$ exceeds a
sufficiently large constant.

Partition $\mathcal X$ into equal cubes of side comparable to $\rho$
and Euclidean diameter at most $\rho$. In each cube $Q$, choose
$M\asymp(\rho/h)^d$ centers $z_{Q,j}$ at distance at least $3h$
from one another and at least $h$ from the boundary. Let $\psi$ be
a smooth function supported in the open unit ball with
$0\leq\psi\leq1$ and $\psi(0)=1$. For each $Q$, independently choose
$J_Q$ uniformly from $\{1,\ldots,M\}$ and put
\[
 f_J(x)=a h^\beta\sum_Q\psi\bigl((x-z_{Q,J_Q})/h\bigr).
\]
By scaling and separation of the supports, all these functions belong
to $\mathcal H(\beta,L)$ for a sufficiently small fixed $a>0$.

Fix $Q$ and condition on the indices in all other cubes.
Two different choices of $J_Q$ yield functions $f$ and $g$
separated by $ah^\beta$ in sup-norm on $Q$. Write
$\mathbb P_f^{\,n}$ for the law of $\mathcal D_n$ under $f$ and
$\mathrm{KL}$ for the Kullback--Leibler divergence.
The two functions differ only on two balls of radius $h$, so
the Gaussian likelihood and Assumption~\ref{ass:design} give
\[
 \mathrm{KL}(\mathbb P_f^{\,n},\mathbb P_g^{\,n})
 =\frac{n}{2\sigma^2}\|f-g\|_{2,X}^2
 \leq C a^2nh^{2\beta+d}
 = C a^2\log(e+\rho n^{1/(2\beta+d)})
 \leq \tfrac18\log M .
\]
Indeed, $\log M\asymp\log(e+\rho n^{1/(2\beta+d)})$, and we may
decrease $a$ if necessary. Fano's inequality
\citep[Lemma~2.10]{Tsybakov2009} now gives a positive lower bound
on the average probability of misidentifying $J_Q$. Choosing the
largest fitted value at the $M$ centers identifies $J_Q$ whenever
$\|\hat f-f_J\|_{\infty,Q}<ah^\beta/2$.
Averaging over the other indices gives the same lower bound
$ch^{2\beta}$ for the mean squared sup-norm error on each $Q$.
For every $x\in Q$, $Q\subseteq B_p(x,r)$ under either norm. Hence
\[
 \sup_{f^*\in\mathcal H(\beta,L)}
 \mathbb E L_{p,r}^{\mathrm{loc}}(\hat f,f^*)
 \geq \sum_Q\mathbb P_X(Q)\,
 \mathbb E_J\mathbb E_{f_J}\|\hat f-f_J\|_{\infty,Q}^2
 \gtrsim h^{2\beta}.
\]
Here $\mathbb E_J$ averages over the indices and
$\mathbb E_{f_J}$ averages over the sample for fixed $J$.
Taking the infimum over estimators completes the proof.

\section{Proofs of the results in Section~\ref{subsec:adv_erm}}\label{app:aerm}

For any integrable function $u$ of an observation, write
$Pu=\mathbb E u(X,Y)$ and $P_nu=n^{-1}\sum_{i=1}^nu(X_i,Y_i)$.
For a fitted function, $P$ integrates only over an independent test
observation, holding the fit fixed. We write $P(A)=P\mathbf 1_A$,
$P_n(A)=P_n\mathbf 1_A$, and $\|u\|_n^2=P_nu^2$.
For functions of the input, $\|u\|_{2,X}^2=Pu^2$. Put
\[
 \ell_f(x,y)=\sup_{z\in B_p(x,r)}|y-f(z)|^2,\qquad
 w_f(x)=\sup_{z\in B_p(x,r)}|f(z)-f(x)|,\qquad
 e_f=f-f^* .
\]
Throughout the proofs, $c$ and $C$ denote positive constants
that may change from line to line. A subscript $d$ indicates
dependence on the dimension alone.

\subsection{Proof of Theorem~\ref{thm:aerm_upper}}

We first compare the empirical minimizer with a fixed network.
The choice of this network is important since the population
criterion depends on both its approximation error and its local
variation.

\subsubsection{A uniform deviation bound}\label{app:deviation}

\paragraph{Counting level sets.}
Write $z=(x,y)\in\mathcal Z=\mathcal X\times\mathbb R$ and fix
a measurable function $b:\mathcal Z\to\mathbb R$. Let $\mathcal A$
be the class of all sets of the form $\{z:u_f(z)>t\}$ or
$\{z:u_f(z)<t\}$, with $t\in\mathbb R$, $f\in\F_{m,d}(B)$, and
$u_f\in\{\ell_f-b,w_f^2,e_f^2\}$. We regard $w_f^2$ and $e_f^2$
as functions of $z$ that depend only on $x$. For each integer
$N\geq1$, we define the growth function of $\mathcal A$ by
\[
 \Pi(N)\triangleq
 \sup_{z_1,\ldots,z_N\in\mathcal Z}
 \left|\left\{(\mathbf 1_A(z_i))_{i=1}^N:A\in\mathcal A\right\}\right|.
\]
Thus $\Pi(N)$ is the largest number of distinct binary labelings
of $N$ observations induced by these sets. We claim that
\begin{equation}\label{eq:trades_growth}
 \log\Pi(N)\leq C_d(m+1)\log\{e(N+1)(m+1)\}.
\end{equation}
We give the argument for $\ell_f-b$. The calculation for
$w_f^2$ uses $y=f(x)$ and $b=0$, and that for $e_f^2$ uses
$r=0$, $y=f^*(x)$ and $b=0$. In the first substitution
the extra activation signs at $x$ determine $f(x)$ as a
polynomial of degree at most two in the parameters.

We pad the network to width $m$ with zero coefficients so that the
parameter count is $W=(d+2)m+d+1$. The hidden hyperplanes partition
the interior of the cube into at most $C_d(m+1)^d$
full-dimensional cells. On the closure of each cell, $f$ is affine
in its input, with coefficients of degree at most two in the
network parameters.

To determine the possible cells, write $\tilde x=(x,1)$ and
represent the affine forms by rows acting on $\tilde x$. Include
the strict cube inequalities and positivity of the last coordinate.
The signs of the entries identify any zero hidden forms, which
we discard. For a given activation pattern, multiply each inactive
hidden row by $-1$. The pattern occurs in the interior of a cell
if and only if all the resulting forms can be strictly positive
at once. Indeed, we can divide a feasible vector by its last
coordinate. By separation this is equivalent to the origin lying
outside the convex hull of the signed rows.

If the origin belongs to this hull, choose a positive dependence
with minimal support. Its space of dependencies has dimension one,
since otherwise we could vary the coefficients until one vanishes.
Its support therefore has at most $d+2$ rows, and the signs of its
coefficients, up to a common sign, are given by cofactors of a
full-rank set of columns. Thus the signs of the minors of orders
at most $d+1$ of the original row matrix determine the entire list
of cells. There are at most $C_d(m+1)^{d+1}$ such minors.

Fix a list of cells and an observation $(x,y)$. To compute
$\ell_f(x,y)$ it suffices to find the minimum and maximum of $f$
on the perturbation set, since $v\mapsto(y-v)^2$ is convex.
For $p=\infty$, the affine restriction of $f$ to a closed cell
attains its extrema over its intersection with the box at vertices.
Enumerating $d$ linearly independent active constraints therefore
gives a list containing all the required candidates, including
when the intersection is lower-dimensional.

For $p=2$, enumerate all independent subsets of at most $d$
cell constraints, including the empty subset. Let $H$ be the
affine space obtained by imposing equality in the selected
constraints, with $H=\mathbb R^d$ for the empty subset. Denote
by $x_H$ the projection of $x$ onto $H$ and by $v_H$ the projection
of the affine gradient of $f$ onto the direction space of $H$.
If $r^2-\|x-x_H\|_2^2\geq0$, include $x_H$ and, when $v_H\ne0$,
the candidates
\[
 x_H\pm
 \sqrt{r^2-\|x-x_H\|_2^2}\,\frac{v_H}{\|v_H\|_2}.
\]
To see that these candidates suffice, choose an extremizer closest
to $x$ and let $H$ be the affine hull of its minimal face. If $v_H\ne0$, a short move toward
a better point of the restricted ball would remain in the face,
a contradiction. If $v_H=0$, moving toward $x_H$ preserves the value
and decreases the distance unless the extremizer equals $x_H$.
In both cases we retain only feasible candidates.

For fixed $d$, each list requires only polynomially many
candidate points in $m$. Cramer's rule expresses the vertices
and the two projections as rational functions of the parameters
of degree bounded in terms of $d$. For $p=2$, a feasibility or
threshold comparison involves at most one square root after
expansion. We check signs before clearing denominators and squaring.
Thus all $N$ labels are determined by at most
$C_d(N+1)(m+1)^{C_d}$ polynomial sign tests of bounded degree in
the $W$ parameters and the common threshold $t$.
If there are fewer tests than variables we may pad the list
with constant polynomials.
Applying \citet[Corollary~2.1]{GoldbergJerrum1995} first to the
minors and then, for each list, to these tests gives at most
$\{C_d(N+1)(m+1)^{C_d}\}^{C_d(W+1)}$ labelings.
The union over three functions and two directions contributes
at most a factor of six. Taking logarithms proves
(\ref{eq:trades_growth}).

\paragraph{Relative deviations.}
Put $\delta_{n,m}=(m+1)\log(en)/n$. With probability at least $1-Cn^{-4}$, all the preceding level
sets $A$ satisfy
\begin{equation}\label{eq:relative_sets}
 |P_n(A)-P(A)|\lesssim\sqrt{\delta_{n,m}P(A)}+\delta_{n,m}.
\end{equation}
Let $\epsilon^2=C\delta_{n,m}$ with $C$ sufficiently large.
Suppose that $|P_n(A)-P(A)|>\epsilon\sqrt{P_n(A)+P(A)}$
for some $A\in\mathcal A$. Select one such set based on the sample.
Let $P_n'$ be the empirical measure of an independent sample
of size $n$. Conditional on the original sample, Chebyshev's
inequality gives
$|P_n'(A)-P(A)|\leq\epsilon\sqrt{P(A)}/2$
with probability at least $3/4$, since $n\epsilon^2\geq16$.
When $P(A)=0$ the second sample count vanishes almost surely.
On this event,
$|P_n(A)-P_n'(A)|>\epsilon\sqrt{P_n(A)+P_n'(A)}/3$.
Indeed, the assumed deviation implies $P_n(A)+P(A)>\epsilon^2$.
The change in the difference is at most half the original
threshold and $P_n(A)+P_n'(A)\leq 3\{P_n(A)+P(A)\}/2$.

By exchangeability we may independently swap the two observations
in each pair with probability $1/2$. Conditional on the pooled pairs,
$n(P_n-P_n')(A)$ is then a sum of independent random signs, one
for each pair with exactly one observation in $A$. Their number
is at most $n(P_n+P_n')(A)$. Hoeffding's inequality and a union
bound over the at most $\Pi(2n)$ labelings bound the original
probability by $C\Pi(2n)\exp(-cn\epsilon^2)$. By
(\ref{eq:trades_growth}) and $m\leq n$, this is at most $Cn^{-4}$.
Solving $u\leq\epsilon\sqrt{u+2P(A)}$ for
$u=|(P_n-P)(A)|$ proves (\ref{eq:relative_sets}).

For measurability, we may first restrict to a countable dense
subset of the admissible parameter set and rational thresholds.
For each $k$, approximate the network closely enough that the
score changes by at most $1/k$ uniformly on $\{|y|\leq k\}$.
This is possible by continuity in the parameters on compact sets,
since $b$ cancels. Approximate $t$ by a rational threshold in
$(t+1/k,t+2/k)$ for upper sets or $(t-2/k,t-1/k)$ for lower sets.
The indicators then converge pointwise, so bounded convergence
extends the bound to every set in the class.

We shall apply (\ref{eq:relative_sets}) to $T_f=\ell_f(X,Y)-b(X,Y)$
with $b(X,Y)=\xi^2$ or $Y^2$. Whenever
$P(T_f^2)\lesssim PT_f$ uniformly in $f$, we have, with probability
at least $1-Cn^{-3}$,
\begin{equation}\label{eq:aerm_relative_deviation}
 |(P_n-P)T_f|\leq\tfrac14 PT_f+C(m+1)\log^3(en)/n,
 \qquad f\in\F_{m,d}(B).
\end{equation}
Let $\xi^{\mathrm{tr}}$ be $\xi$ clipped to
$[-C_0\sigma\sqrt{\log(en)},C_0\sigma\sqrt{\log(en)}]$ and let
$W_f$ be $T_f$ evaluated at $Y^{\mathrm{tr}}=f^*(X)+\xi^{\mathrm{tr}}$,
including in the centering term $b$. For either choice of $b$,
the quadratic term in $\xi$ cancels, leaving a supremum of
affine functions of $\xi$ with uniformly bounded slopes.
Consequently $|W_f-T_f|\leq C|\xi^{\mathrm{tr}}-\xi|$.
By the sub-Gaussian tail bound, for $C_0$ large enough no sample
error is clipped with probability at least $1-Cn^{-3}$, and
\[
 |P(W_f-T_f)|\lesssim n^{-4},\qquad
 PW_f^2\lesssim PT_f+n^{-4},\qquad
 |W_f|\leq U_n\lesssim\sqrt{\log(en)},\quad U_n\geq1.
\]
The clipped level sets are inverse images under a fixed map,
so their growth function satisfies the same bound. Using
$W_f=\int_0^{U_n}(\mathbf 1_{\{W_f>t\}}-\mathbf 1_{\{W_f<-t\}})\,dt$
and integrating (\ref{eq:relative_sets}), we obtain
\[
 |(P_n-P)W_f|\lesssim
 \sqrt{\delta_{n,m}}\left\{n^{-1}
 +\sqrt{PW_f^2\log(nU_n)}\right\}+U_n\delta_{n,m}.
\]
Here we used Cauchy--Schwarz on $[1/n,U_n]$ with weights
$t^{1/2}$ and $t^{-1/2}$ and the identity
$2\int_0^{U_n}tP(|W_f|>t)\,dt=PW_f^2$.
Young's inequality gives (\ref{eq:aerm_relative_deviation}).

\subsubsection{Comparison with a fixed network}

Take $H_f=\ell_f(X,Y)-\xi^2$ and
$G_f(x)=\sup_{z\in B_p(x,r)}|f(z)-f^*(x)|$. For every
$z\in B_p(x,r)$, the conditional mean of $[Y-f(z)]^2-\xi^2$
given $X=x$ equals $|f^*(x)-f(z)|^2$. Taking the supremum
after conditioning gives $PH_f\geq PG_f^2=L_{p,r}^{\mathrm{adv}}(f,f^*)$.
Since $|H_f|\leq G_f^2+2|\xi|G_f$ and $G_f\leq B+L$,
$PH_f^2\lesssim PG_f^2\leq PH_f$. We may thus apply
(\ref{eq:aerm_relative_deviation}). For any $g\in\F_{m,d}(B)$,
$P_nH_{\hat f_{\mathrm A}}\leq P_nH_g$, so that
\[
 L_{p,r}^{\mathrm{adv}}(\hat f_{\mathrm A},f^*)\leq
 PH_{\hat f_{\mathrm A}}\lesssim PH_g+(m+1)\log^3(en)/n .
\]
Indeed, (\ref{eq:aerm_relative_deviation}) bounds
$3PH_{\hat f_{\mathrm A}}/4$ by $5PH_g/4$ plus twice the remainder.
For the comparator, use
$\ell_g(X,Y)\leq (|Y-g(X)|+w_g(X))^2$,
$\mathbb E(\xi\mid X)=0$, and $\mathbb E(|\xi|\mid X)\leq\sigma$.
Bounding $2|e_g|w_g$ by $e_g^2+w_g^2$ yields
\begin{equation}\label{eq:aerm_comparator_score}
 PH_g\lesssim \|g-f^*\|_{2,X}^2+P w_g^2+\sigma P w_g .
\end{equation}

\subsubsection{Approximation with control of local variation}\label{app:approx}

Let $\alpha=\beta\wedge1$ and write
$\operatorname{Lip}_p(g)=\sup_{x\ne z}|g(x)-g(z)|/\|x-z\|_p$
on $\mathcal X$. We show that for every
$m^{-1/d}\leq h\leq1$, there exists a network
$g\in\mathcal F_{m,d}(B)$ such that
\begin{equation}\label{eq:aerm_smooth_comparator}
 \|g-f^*\|_\infty\lesssim h^\beta,
 \qquad
 \operatorname{Lip}_p(g)\lesssim h^{\alpha-1}.
\end{equation}

Put $s=\lceil\beta\rceil-1$. Extend $f^*$ from the cube to a
bounded $C^{s,\beta-s}$ function $\bar f$ on $\mathbb R^d$, with
its H\"older norm bounded by a constant times $L$. For example,
at a left face extend in the normal coordinate by
$\bar f(-t)=\sum_{j=1}^{s+1}c_j f^*(jt)$ for small $t>0$,
holding the other coordinates fixed. The Vandermonde system
$\sum_j c_j(-j)^k=1$ for $0\leq k\leq s$ ensures agreement of
the derivatives. Repeat at the right face and in each coordinate,
then multiply by a smooth cutoff equal to one near the cube.
Convolve with $h^{-d}K_0(\cdot/h)$, where $K_0$ is smooth,
compactly supported, has integral one and vanishing moments of
orders $1,\ldots,s$. For the resulting function $v_h$, Taylor
expansion and cancellation against the differentiated kernel give,
for every integer $K>\beta$,
\[
 \|v_h-\bar f\|_{\infty,\mathbb R^d}\lesssim h^\beta,
 \qquad
 \|\nabla v_h\|_{\infty,\mathbb R^d}\lesssim h^{\alpha-1},
 \qquad
 \|v_h\|_{C^K(\mathbb R^d)}\lesssim h^{\beta-K}.
\]

\paragraph{One dimension.}
Since $\beta<2$, the linear interpolant $\widetilde g$ of $v_h$ on a regular
grid with $m$ interior knots has error at most
$Cm^{-2}\|v_h''\|_\infty\lesssim h^\beta$ and slopes bounded by
$\|v_h'\|_\infty$.

\paragraph{Several dimensions.}
For $d\geq2$, we apply a fixed affine rescaling so that the cube lies
in the Euclidean unit ball. We retain the notation $v_h$ in
these coordinates. Put $s_d=(d+3)/2$ and let
$\mathbb S^d$ denote the unit sphere in $\mathbb R^{d+1}$.
For $u=(u_{1:d},u_{d+1})$ on the cap $u_{d+1}\geq1/\sqrt2$, put
\[
 \widetilde v_h(u)=u_{d+1}v_h(u_{1:d}/u_{d+1}).
\]
On the upper hemisphere multiply the same formula by a fixed
smooth cutoff in $u_{d+1}$ equal to one on the cap and zero near
the equator. Extend by $\widetilde v_h(-u)=\widetilde v_h(u)$.
For the spherical Sobolev norm $H^t$, defined by weighting the
squared $L^2$ norm of the degree-$\ell$ harmonic component by
$(1+\ell)^{2t}$ and summing before taking the square root, we claim
\begin{equation}\label{eq:aerm_spherical_sobolev}
 \|\widetilde v_h\|_{H^{s_d}(\mathbb S^d)}
 \lesssim h^{\beta-s_d}.
\end{equation}
Set $u_j=\widetilde v_{2^{-j}}$ and fix an integer $K>s_d$.
The fixed cutoff keeps the coordinate map and its derivatives
bounded on its support. Thus $\|u_0\|_{H^K}\lesssim1$ and, for
$j\geq1$, the preceding approximation and derivative bounds give
\[
 \|u_j-u_{j-1}\|_{L^2(\mathbb S^d)}\lesssim2^{-j\beta},
 \qquad
 \|u_j-u_{j-1}\|_{H^K(\mathbb S^d)}
 \lesssim2^{j(K-\beta)}.
\]
H\"older's inequality for the harmonic coefficients, with
interpolation exponent $s_d/K$, gives
\[
 \|u_j-u_{j-1}\|_{H^{s_d}}\lesssim2^{j(s_d-\beta)}.
\]
Choose $J$ with $2^{-J-1}<h\leq2^{-J}$. The same bound holds
for $\widetilde v_h-u_J$ with $j=J+1$. Summing the resulting
geometric series proves (\ref{eq:aerm_spherical_sobolev}) since
$\beta<s_d$.

The spherical convolution with $(u^\top v)_+$ has nonzero
multipliers on the even spherical harmonics. At degree $\ell$,
their absolute values are of order $(1+\ell)^{-s_d}$
\citep[Proposition~3.2]{YangZhou2025}. Inverting these multipliers
on the even lift gives $\varphi_h\in L^2(\mathbb S^d)$ with
\[
 \widetilde v_h(u)=
 \int_{\mathbb S^d}(u^\top v)_+\varphi_h(v)\,d\nu(v),
 \qquad
 \|\varphi_h\|_2\lesssim h^{\beta-s_d},
\]
where $\nu$ is normalized surface measure on $\mathbb S^d$.
The identity holds everywhere by continuity of both sides.
Substituting $u=(x,1)/\sqrt{1+\|x\|_2^2}$ and using positive
homogeneity gives
$v_h(x)=\int_{\mathbb S^d}(x^\top v_{1:d}+v_{d+1})_+
\varphi_h(v)\,d\nu(v)$ on the unit ball.

A ridge with $|v_{d+1}|\geq\|v_{1:d}\|_2$ is affine or zero on
the ball and can be absorbed into the affine part. Normalize
the other ridges to $(\omega^\top x+b)_+$ with
$\|\omega\|_2=1$ and $|b|\leq1$, absorbing the scale into the
signed measure. The resulting measure has total variation at
most $\|\varphi_h\|_1\lesssim h^{\beta-s_d}$.
For $m\geq2$, normalize each nonzero part of the Jordan
decomposition to a probability measure. Apply
\citet[Theorem~2]{Siegel2025Zonoids} with $k=1$ and
$\lfloor m/2\rfloor$ atoms to each part and restore the masses.
The same discrete measure approximates the function and its first
derivatives. Adding back the affine term yields a network
$\widetilde g$ of width at most $m$ satisfying
\begin{align*}
 \|\widetilde g-v_h\|_\infty
 &\lesssim h^{\beta-s_d}m^{-s_d/d}\lesssim h^\beta,\\
 \|\nabla\widetilde g-\nabla v_h\|_\infty
 &\lesssim h^{\beta-s_d}m^{-(s_d-1)/d}
 \lesssim h^{\beta-1}.
\end{align*}
The gradient bound holds in essential supremum. On the convex
ball it bounds the Lipschitz constant, as follows by mollification
on smaller balls and passage to the limit. Undoing the affine
change of variables and using equivalence of norms gives
$\operatorname{Lip}_p(\widetilde g)\lesssim h^{\alpha-1}$.
For $m=1$ we may take $\widetilde g=0$, since then $h=1$.
In either dimension, if the approximant exceeds the output
bound, multiply it by $B/\|\widetilde g\|_\infty$. Because
$\|f^*\|_\infty\leq B$, this at most doubles the uniform
approximation error and does not increase the Lipschitz constant.
This proves (\ref{eq:aerm_smooth_comparator}).

\noindent\underline{Completion of the proof.} Choose $h=m^{-1/d}\vee r^{1/(1+\alpha)}$. Since $\beta\geq\alpha$,
(\ref{eq:aerm_smooth_comparator}) gives
\[
 \|g-f^*\|_{2,X}^2
 \lesssim m^{-2\beta/d}+r^{2\alpha/(1+\alpha)},
 \qquad
 w_g(x)\lesssim rh^{\alpha-1}
 \leq r^{2\alpha/(1+\alpha)}.
\]
Substituting these bounds into
(\ref{eq:aerm_comparator_score}) proves the adversarial loss
bound on the event in (\ref{eq:aerm_relative_deviation}).
Boundedness on the complement gives the same bound in
expectation. Finally,
\[
 L_{p,r}^{\mathrm{loc}}(\hat f_{\mathrm A},f^*)
 \leq 2L_{p,r}^{\mathrm{adv}}(\hat f_{\mathrm A},f^*)
 +2\mathbb E_X\sup_{z\in B_p(X,r)}
                     |f^*(z)-f^*(X)|^2.
\]
The last term is $O(r^{2\alpha})$, which is bounded by a constant
times $r^{2\alpha/(1+\alpha)}$ for $0\leq r\leq1$. This proves
(\ref{eq:aerm_averaged_upper}).

\subsection{Proof of Theorem~\ref{thm:aerm_bias_lower}}

We construct a nonzero regression function for which the zero
function minimizes the population adversarial loss. The deviation
bound (\ref{eq:aerm_relative_deviation}) then controls the distance
of the empirical minimizer from zero.

\subsubsection{Construction of the regression function}

Take $0<r\leq r_0\leq1/4$, decreasing $r_0$ below if necessary.
Fix a smooth cutoff function $\chi$ on $\mathbb R$ supported in $(1/4,3/4)$
such that $0\leq\chi\leq1$ and $\chi=1$ on $[1/3,2/3]$.
With $h=r^{1/(\beta+1)}$, define
\[
 k_r(t)=a\chi(t)\sin(t/h),
 \qquad
 f_r^*(x)=k_r(x_1)-k_r(x_1-r),
\]
where $a>0$ is a sufficiently small constant to be specified
later.

Write $s=\lceil\beta\rceil-1$ and $\alpha=\beta-s$.
Since $f_r^*(x)=\int_0^r k_r'(x_1-u)\,du$,
$\|\partial_1^j f_r^*\|_\infty\lesssim ar h^{-j-1}=ah^{\beta-j}$
for $0\leq j\leq s+1$. In particular,
\[
 |\partial_1^sf_r^*(x)-\partial_1^sf_r^*(x')|
 \lesssim ah^\alpha\min\{1,|x_1-x_1'|/h\}
 \leq a\|x-x'\|_2^\alpha .
\]
Thus $f_r^*\in\mathcal H(\beta,L)$ for $a$ sufficiently small.
On a fixed interval strictly inside $(1/3,2/3)$, the two cutoffs
equal one for small $r$, and $f_r^*(x)$ equals
$2a\sin(r/(2h))\cos((x_1-r/2)/h)$. The average of the squared
cosine on this interval tends to $1/2$. Since $r/h=h^\beta$, we obtain
\begin{equation}\label{eq:aerm_signal_size}
 \|f_r^*\|_{2,X}^2\asymp (r/h)^2=r^{2\beta/(\beta+1)}.
\end{equation}

\subsubsection{The population minimizer}

Recall the midpoint $M_f$ and half-range $V_f$ from
Section~\ref{subsec:predictive_loss}. The two endpoints of the
range of $f$ give $\ell_f(X,Y)=(|Y-M_f(X)|+V_f(X))^2$.
Let $Z_f=\ell_f(X,Y)-Y^2$ and
$\kappa=\mathbb E|\xi|>0$.
By symmetry and convexity,
$\mathbb E|\xi-u|\geq\kappa$ for every $u\in\mathbb R$.
Under the uniform design, we therefore have
\begin{equation}\label{eq:aerm_bias_score_expansion}
 PZ_f\geq
 \int_{\mathcal X}(M_f^2+V_f^2)\,dx
 -2\int_{\mathcal X}f_r^*M_f\,dx
 +2\kappa\int_{\mathcal X}V_f\,dx.
\end{equation}

To control the second term, let $e_1$ denote the first
coordinate vector. Since $k_r$ is supported in $(1/4,3/4)$,
a change of variables gives
\[
 \int_{\mathcal X}f_r^*(x)f(x)\,dx
 =
 \int_{\{x\in\mathcal X:x_1\leq1-r\}}
 k_r(x_1)\{f(x)-f(x+re_1)\}\,dx .
\]
The two arguments of $f$ in the integrand
belong to $B_p(x,r)$. Using $|M_f-f|\leq V_f$ as well, we obtain
\[
 \left|\int_{\mathcal X}f_r^*M_f\,dx\right|
 \leq(2\|k_r\|_\infty+\|f_r^*\|_\infty)\int_{\mathcal X}V_f\,dx
 \leq 4a\int_{\mathcal X}V_f\,dx .
\]
We now choose $a$ small enough that $4a\leq\kappa/2$ and
$f_r^*\in\mathcal H(\beta,L)$. It follows from
(\ref{eq:aerm_bias_score_expansion}) that
\begin{equation}\label{eq:aerm_bias_margin}
 \begin{aligned}
 PZ_f
 &\geq
 \int_{\mathcal X}(M_f^2+V_f^2+\kappa V_f)\,dx\\
 &\geq\frac12\mathbb E_X
 \sup_{z\in B_p(X,r)}|f(z)|^2.
 \end{aligned}
\end{equation}
The last inequality follows from
$\sup_{z\in B_p(x,r)}|f(z)|=|M_f(x)|+V_f(x)$.
In particular, the zero function minimizes the population
adversarial loss over $\mathcal F_{m,d}(B)$.

\subsubsection{The empirical minimizer}

For $R_f(x)=|M_f(x)|+V_f(x)$, we have
$|Z_f|\leq R_f^2+2|Y|R_f$. Since $R_f\leq B$ and
$\mathbb E(Y^2\mid X)$ is bounded, (\ref{eq:aerm_bias_margin}) gives
$PZ_f^2\lesssim PR_f^2\lesssim PZ_f$.
Comparison with zero gives $P_n Z_{\hat f_{\mathrm A}}\leq0$.
Applying (\ref{eq:aerm_relative_deviation}) with $b(X,Y)=Y^2$
gives $3PZ_{\hat f_{\mathrm A}}/4\lesssim(m+1)\log^3(en)/n$ on
the stated event. Since $|f(X)|\leq R_f(X)$, (\ref{eq:aerm_bias_margin})
and boundedness on the exceptional event imply
$\mathbb E\|\hat f_{\mathrm A}\|_{2,X}^2\lesssim(m+1)\log^3(en)/n$.
By (\ref{eq:aerm_signal_size}),
\begin{equation}\label{eq:aerm_l2_bias_lower}
 \begin{aligned}
 \mathbb E_{f_r^*}
 \|\hat f_{\mathrm A}-f_r^*\|_{2,X}^2
 &\geq\frac12\|f_r^*\|_{2,X}^2
 -\mathbb E_{f_r^*}\|\hat f_{\mathrm A}\|_{2,X}^2\\
 &\geq c r^{\frac{2\beta}{\beta+1}}
 -\frac{C(m+1)\log^3(en)}{n}.
 \end{aligned}
\end{equation}
Finally, since $X\in B_p(X,r)$, both
$L_{p,r}^{\mathrm{adv}}(\hat f_{\mathrm A},f_r^*)$ and
$L_{p,r}^{\mathrm{loc}}(\hat f_{\mathrm A},f_r^*)$ are
bounded below by $\|\hat f_{\mathrm A}-f_r^*\|_{2,X}^2$.
This proves (\ref{eq:aerm_averaged_lower}).

\subsection{Proof of Theorem~\ref{thm:aerm_global_lower}}

Part (i) follows directly from
(\ref{eq:aerm_l2_bias_lower}) and
$L_\infty(\hat f,f^*)\geq\|\hat f-f^*\|_{2,X}^2$.

For part~(ii), we take
$g_r(x)=B(1-r^{-1}\sum_{j=1}^d x_j)_+$ and let $\mathcal E_r$
be the event that no observation lies in $B_p(0,2r)$.
This network has one unit, is supported in $B_p(0,r)$ and satisfies
$g_r(0)=B$. On $\mathcal E_r$ it vanishes on every training ball.
Thus $\hat f_{\mathrm A}=g_r\mathbf 1_{\mathcal E_r}$ has zero
empirical loss on both $\mathcal E_r$ and its complement and is a
measurable global minimizer.
For $0<r\leq1/4$, $\mathbb P_X(B_p(0,2r))\leq(2r)^d\leq1/2$.
Consequently,
\[
 \mathbb E L_\infty(\hat f_{\mathrm A},0)
 =B^2\mathbb P(\mathcal E_r)\geq B^2(1-(2r)^d)^n
 \geq B^2\exp(-2^{d+1}nr^d),
\]
which proves (\ref{eq:aerm_global_corner}).

\subsection{Proof of Proposition~\ref{prop:aerm_global_upper}}

We bound the error on an interval by replacing part of the fitted
curve by a constant. The main issue is to make this replacement
without exceeding the prescribed width.

Write $F=f^*$ and $f=\hat f_{\mathrm A}$. For an interval
$I\subseteq[0,1]$, define
\[
 Q_I(u)=\frac1n\sum_{i:X_i\in I}\ell_i(u),
 \qquad
 \ell_i(u)=\sup_{z\in B_p(X_i,r)}[Y_i-u(z)]^2,
 \qquad
 Q(u)=Q_{[0,1]}(u).
\]
In one dimension, $B_p(x,r)=[x-r,x+r]\cap[0,1]$ for both
$p=2$ and $p=\infty$. Each member of $\mathcal F_{m,1}(B)$ is
a continuous piecewise affine function bounded by $B$ with
at most $m$ interior knots. Conversely, every such function
belongs to $\mathcal F_{m,1}(B)$, since its slope changes give
a representation using at most $m$ ReLU units.
Here and below, a knot is an interior point at which the slope
changes. We denote interval length by $|I|$ and take the closure
when computing suprema on an interval.

Put $a=\log(en)/n$ and choose $h$ so that $1/h$ is an integer and
\[
 \frac{c_0}{2}
 \left\{r^{1/(\beta+1)}\wedge\frac{r^2}{a}\right\}
 \leq h\leq
 c_0\left\{r^{1/(\beta+1)}\wedge\frac{r^2}{a}\right\},
 \qquad \delta=\frac rh,
\]
where $c_0>0$ is a sufficiently small constant. Such an $h$
is obtained by rounding the reciprocal of the upper endpoint up
to an integer. By choosing $C_0,C_1$ sufficiently large and
$r_0$ sufficiently small, we have
\begin{equation}\label{eq:aerm_global_one_scales}
 h\geq8r,\qquad mh\geq16,\qquad h^\beta\leq\delta,
 \qquad \sqrt{ha}\leq\sqrt{c_0}\,r.
\end{equation}

\subsubsection{Uniform bounds on intervals}\label{app:intervals}

Let $N(J)=\sum_{i=1}^n\mathbf 1_{\{X_i\in J\}}$. With probability
at least $1-Cn^{-4}$, simultaneously over all intervals
$J\subseteq[0,1]$ of length $|J|\geq r/4$,
\begin{equation}\label{eq:aerm_global_one_counts}
 \frac{N(J)}n\asymp |J|,
 \qquad
 \frac1n\sum_{i:X_i\in J}\mathbf 1_{\{|\xi_i|\geq2B+1\}}
 \gtrsim |J|.
\end{equation}

Take the grid with mesh $r/32$, including both endpoints of
$[0,1]$. Rounding both ends of $J$ inward or outward gives
intervals of lengths comparable to $|J|$, each at least $r/8$.
Under Assumption~\ref{ass:design} and independence, the means
of the two counts are comparable to $n|J|$ because
$\mathbb P(|\xi|\geq2B+1)>0$. Binomial concentration and a union
bound over $O(r^{-2})$ grid intervals give failure probability
$O(r^{-2}e^{-cnr})=O(n^{-4})$ for $C_0$ sufficiently large.
The first count uses only the design assumption.

Conditionally on the inputs, the observations in any interval
form a consecutive block in the order of the inputs. A union
bound over these blocks gives, with probability at least
$1-Cn^{-4}$, simultaneously over all intervals $J$,
\begin{equation}\label{eq:aerm_global_one_noise}
 \left|\frac1n\sum_{i:X_i\in J}\xi_i\right|
 \lesssim \sqrt{\frac{N(J)}n\,a},
 \qquad
 \frac1n\sum_{i:X_i\in J}(1+|Y_i|)
 \lesssim \frac{N(J)}n+a.
\end{equation}
For the first inequality, use the Gaussian tail bound for the
sum on each block. For the second, use $|Y_i|\leq L+|\xi_i|$
and the exponential Markov inequality. In particular, the
second sum in (\ref{eq:aerm_global_one_noise}) is $O(r)$ for
every interval of length at most $4r$, by
(\ref{eq:aerm_global_one_counts}) and $r\geq C_0a$.
We work on the intersection of these events.

\subsubsection{Local comparison with a constant}

For any interval $I$ with $r\leq|I|\leq10h$, any continuous
function $u$ bounded by $B$, and any constant $b\in[-B,B]$,
we claim that
\begin{equation}\label{eq:aerm_global_one_interval}
 \begin{aligned}
 Q_I(u)-Q_I(b)
 &\geq c\int_I(u-F)^2\,dx+cr\operatorname{osc}_I(u)\\
 &\quad-C\left\{|I|\|F-b\|_{\infty,I}^2+a\right\},
 \end{aligned}
\end{equation}
where $\operatorname{osc}_I(u)=\sup_{x,z\in I}|u(x)-u(z)|$.

To prove this, we partition $I$ into consecutive intervals
$J_1,\ldots,J_K$ of equal length between $r/2$ and $r$.
Assign observations at shared endpoints to a single interval.
Write $v_j$ and $s_j$ for the midpoint and half the range
of the fitted values on the closure of $J_j$. For every
$X_i\in J_j$, the closure of $J_j$ lies in $B_p(X_i,r)$.
It follows that
\[
 \ell_i(u)\geq (Y_i-v_j)^2+s_j^2+2s_j|Y_i-v_j|.
\]
For observations with $|\xi_i|\geq2B+1$, we have
$|Y_i-v_j|\geq1$. Put $d_j=v_j-b$ and
$Z_j=n^{-1}\sum_{i:X_i\in J_j}\xi_i$. Expanding the squared
terms and using (\ref{eq:aerm_global_one_counts}), we obtain
\[
 \begin{aligned}
 Q_I(u)-Q_I(b)
 &\geq c\sum_{j=1}^K|J_j|(d_j^2+s_j^2)
      +cr\sum_{j=1}^K s_j\\
 &\quad-C|I|\|F-b\|_{\infty,I}^2-2\sum_{j=1}^K d_jZ_j.
 \end{aligned}
\]
Continuity at the shared endpoints gives
$|d_{j+1}-d_j|\leq s_j+s_{j+1}$. Also,
\[
 |d_K|
 \leq \left(\frac{\sum_j|J_j|d_j^2}{|I|}\right)^{1/2}
      +\sum_{j<K}|d_{j+1}-d_j|.
\]
With $S_j=\sum_{k=1}^j Z_k$, we have
$\max_j|S_j|\lesssim\sqrt{|I|a}$ by the noise bound and
$N(I)/n\lesssim|I|$. The identity
$\sum_jd_jZ_j=d_KS_K+\sum_{j<K}(d_j-d_{j+1})S_j$ yields
\[
 \left|\sum_{j=1}^K d_jZ_j\right|
 \lesssim
 \sqrt{a\sum_j|J_j|d_j^2}+\sqrt{|I|a}\sum_j s_j.
\]
Young's inequality absorbs the first term into the quadratic
term up to a remainder of order $a$. Since $|I|\leq10h$,
(\ref{eq:aerm_global_one_scales}) allows us to absorb the
second term into the range term by taking $c_0$ small enough.
Finally, $\operatorname{osc}_I(u)\leq2\sum_j s_j$, and
\[
 \int_I(u-F)^2\,dx
 \leq 3\sum_j |J_j|(d_j^2+s_j^2)
     +3|I|\|F-b\|_{\infty,I}^2.
\]
This proves (\ref{eq:aerm_global_one_interval}).

\subsubsection{Local replacement subject to the width constraint}

\paragraph{Construction of the competitor.}
Partition $[0,1]$ into consecutive intervals
$I_1,\ldots,I_{1/h}$ of length $h$ and put
\[
 M=\max_j\left\{\frac1h\int_{I_j}(f-F)^2\,dx\right\}^{1/2}.
\]
For a block $U=I_j\cup\cdots\cup I_k$ with $k-j\leq5$,
fix $x_U\in U$ and put $b=F(x_U)$. When $I_{j-2}$ exists,
the definition of $M$ and continuity give $s\in I_{j-2}$ with
$|f(s)-F(s)|\leq M$. Otherwise take $s=0$. Choose $t$ analogously
in $I_{k+2}$, or take $t=1$ if this interval is absent.

We construct $g$ by keeping $f$ outside $[s,t]$ and replacing it
by the constant $b$ inside, with linear ramps on $[s,s+r]$
and $[t-r,t]$ to join the original fit at $s$ and $t$.
Omit a ramp on any side extended to the domain boundary.
This replacement introduces at most four knots, makes $g$
constant on $U$, and preserves the output bound. Each ramp
has height at most $C(M+h^\beta)$ by H\"older continuity and
the choice of the join points.

Let $I=[s+r,t-r]$, extending the corresponding endpoint of
$I$ to the domain boundary on any side with no ramp.
Then $I$ contains $U$ and has length at most $10h$.
For $X_i\in I$, the function $g$ equals $b$ throughout the
perturbation set unless that set meets a ramp. In the latter
case the loss increases relative to $\ell_i(b)$ by at most
$C(1+|Y_i|)(M+h^\beta)$. For $X_i\notin I$ whose perturbation
set meets a modified region, that set contains the corresponding
join point $s$ or $t$. Every newly introduced value differs from
the old value at that join point by at most $C(M+h^\beta)$.
The increase relative to $\ell_i(f)$ is thus bounded by the
same quantity. All centers incurring either increase lie within
intervals of length at most $3r$ near the joins.
By (\ref{eq:aerm_global_one_noise}),
\[
 Q(g)-Q(f)\leq Q_I(b)-Q_I(f)+Cr(M+h^\beta).
\]
Since $\|F-b\|_{\infty,I}\lesssim h^\beta$, applying
(\ref{eq:aerm_global_one_interval}) gives
\begin{equation}\label{eq:aerm_global_one_replace}
 Q(g)-Q(f)
 \leq -c\int_U(f-F)^2\,dx-cr\operatorname{osc}_U(f)
      +C\{h^{2\beta+1}+a+r(M+h^\beta)\}.
\end{equation}

\paragraph{Accounting for the knots.}
To compare with $f$ on a given interval $I_j$, use the
replacement with $U=I_j$ if $f$ has at most $m-4$ knots.
Otherwise, assign each knot to one grid interval containing it.
The average number per interval is at least $(m-3)h\geq13$,
so some $I_k$ contains at least eight assigned knots. The constant
part of its replacement extends past both interior endpoints of
$I_k$ because $h\geq8r$, so even assigned endpoint knots disappear.
If $|j-k|\leq5$, replace on the block
containing both intervals. If $|j-k|\geq6$, make separate
replacements on $I_j$ and $I_k$. In the latter case the two
modified intervals are separated by at least $h$, so no
training perturbation set meets both and their objective
changes add. Both constructions delete at least eight knots
and introduce at most eight. Thus the resulting spline is
feasible. Applying (\ref{eq:aerm_global_one_replace}) to the
replacement or replacements and using the optimality of $f$
gives
\begin{equation}\label{eq:aerm_global_one_local}
 \int_{I_j}(f-F)^2\,dx+r\operatorname{osc}_{I_j}(f)
 \lesssim h^{2\beta+1}+a+r(M+h^\beta)
\end{equation}
for every $j$.

\noindent\underline{Control of the maximum error.}
Since $h^\beta\leq\delta=r/h$ and $ha\leq c_0r^2$, the right-hand
side of (\ref{eq:aerm_global_one_local}) is at most
$C(h\delta^2+rM)$. Maximizing over $j$ and dividing by $h$ gives
$M^2\lesssim\delta^2+\delta M$, hence $M\lesssim\delta$.
Substitution into (\ref{eq:aerm_global_one_local}) gives
$\max_j\operatorname{osc}_{I_j}(f)\lesssim\delta$.
For each $x\in I_j$, choose $z\in I_j$ such that
$|f(z)-F(z)|\leq M$. Then
\[
 |f(x)-F(x)|
 \leq M+\operatorname{osc}_{I_j}(f)+Lh^\beta
 \lesssim\delta.
\]
Thus $\|f-F\|_\infty\lesssim r/h$ on the preceding event.
By the choice of $h$,
\[
 \left(\frac rh\right)^2
 \lesssim r^{2\beta/(\beta+1)}+\left(\frac{a}{r}\right)^2.
\]
On the exceptional event, $\|f-F\|_\infty^2\leq(B+L)^2$,
so its contribution to the risk is $O(n^{-4})$ and is
absorbed by $(a/r)^2$. Taking expectations and then the
supremum over $F\in\mathcal H(\beta,L)$ proves
(\ref{eq:aerm_global_upper}).

\section{Proofs of the results in Section~\ref{subsec:trades}}\label{app:trades}

We retain the notation of Section~\ref{app:aerm}. For a continuous
function $u$, put
\[
 J(u)=\|u-f^*\|_n^2+\lambda P_nw_u^2,\qquad
 Q_n(u)=J(u)-2P_n[\xi(u-f^*)].
\]
The objective in (\ref{eq:trades}) divided by $n$ equals
$Q_n(u)+P_n\xi^2$, with
$P_n[\xi v]=n^{-1}\sum_{i=1}^n\xi_i v(X_i)$.
We write $\ell=\log(en)$ and $\delta_{n,m}=(m+1)\ell/n$.
In particular, $J(u)$ is the sum of the empirical squared
estimation error and the weighted penalty.

\subsection{Proof of Theorem~\ref{thm:trades_adv_upper}}

Fix $f^*\in\mathcal H(\beta,L)$ and write
$\hat f=\hat f_{\mathrm{T},\lambda}$. We first control the
squared error and penalty uniformly. The bound for the squared
error will also be used for (\ref{eq:rs_ls}).

\subsubsection{Uniform bounds for the squared error and the penalty}

For $V=e_f^2$ or $w_f^2$, we integrate (\ref{eq:relative_sets})
over $0\leq t\leq\|V\|_\infty$. Since $V$ is nonnegative and
uniformly bounded, Cauchy--Schwarz gives
$|(P_n-P)V|\lesssim\sqrt{\delta_{n,m}PV}+\delta_{n,m}$.
Hence, with probability at least $1-Cn^{-4}$, uniformly in $f$,
\begin{equation}\label{eq:trades_bounded_deviation}
 \big|(P_n-P)e_f^2\big|
 \leq \tfrac14 P(e_f^2)+C\delta_{n,m},
 \qquad
 \big|(P_n-P)w_f^2\big|
 \leq \tfrac14 P(w_f^2)+C\delta_{n,m}.
\end{equation}

For any fixed $\varepsilon>0$, with conditional probability at
least $1-Cn^{-4}$ given the inputs,
\begin{equation}\label{eq:tg_multiplier}
 2|P_n[\xi(u-v)]|
 \leq \varepsilon\|u-v\|_n^2+C_\varepsilon\delta_{n,m},
 \qquad u,v\in\F_{m+4,d}(B)\cup\{f^*\}.
\end{equation}
Condition on the design. Round each fitted value to the nearest
multiple of $n^{-4}$, breaking ties deterministically. There are
$O_B(n^4+1)$ thresholds per input. After fixing the activation
signs, the comparisons of the fitted values with all these
thresholds are polynomial tests of degree at most two in the
network parameters. The sign count used in
(\ref{eq:trades_growth}), applied first to the activations and
then to the comparisons, gives at most $\exp\{C(m+1)\ell\}$
rounded vectors. The fixed function $f^*$ adds at most one.
For a difference $v'$ of two such vectors, let
$\|v'\|_n^2=n^{-1}\sum_i(v'_i)^2$. The conditional variance
proxy of $n^{-1}\sum_i\xi_i v'_i$ is
$\sigma^2\|v'\|_n^2/n$. A union bound over pairs gives
\[
 \left|n^{-1}\sum_i\xi_i v'_i\right|
 \leq C\sqrt{\delta_{n,m}}\,\|v'\|_n
\]
simultaneously with conditional probability at least $1-Cn^{-4}$.
On $\{\max_i|\xi_i|\leq C\sqrt\ell\}$, which has the same
probability bound, undoing the rounding costs at most
$Cn^{-4}\sqrt\ell$ in the average and $n^{-4}$ in the norm.
Young's inequality proves (\ref{eq:tg_multiplier}).
Taking $u=f$, $v=f^*$ and $\varepsilon=1/4$ and applying
(\ref{eq:trades_bounded_deviation}), we obtain
\begin{equation}\label{eq:trades_clean_score}
 \tfrac12\|e_f\|_{2,X}^2-C\delta_{n,m}
 \leq P_n(e_f^2-2\xi e_f)
 \leq 2\|e_f\|_{2,X}^2+C\delta_{n,m}
\end{equation}
uniformly over the working class, with probability at least
$1-Cn^{-3}$.

\subsubsection{Comparison with an approximating network}

By $Q_n(\hat f)\leq Q_n(g)$ and (\ref{eq:trades_clean_score}),
for any $g\in\F_{m,d}(B)$,
\begin{align}
 \tfrac12\|e_{\hat f}\|_{2,X}^2+\lambda P_n(w_{\hat f}^2)
 &\leq 2\|e_g\|_{2,X}^2+\lambda P_n(w_g^2)+C\delta_{n,m}
 \notag\\
 &\leq 2\|e_g\|_{2,X}^2+\lambda\|w_g\|_\infty^2
       +C\delta_{n,m}.
 \label{eq:trades_comparator}
\end{align}
Bounding $P_n(w_g^2)$ pointwise avoids multiplying the
deviation term by $\lambda$. For the fitted penalty,
(\ref{eq:trades_bounded_deviation}) gives
$Pw_{\hat f}^2\leq2P_nw_{\hat f}^2+C\delta_{n,m}$.
Since the adversarial loss is bounded by
$2P e_{\hat f}^2+2P w_{\hat f}^2$, applying
(\ref{eq:trades_comparator}) to these two terms gives
\begin{equation}\label{eq:trades_adv_comparison}
 L_{p,r}^{\mathrm{adv}}(\hat f,f^*)
 \lesssim
 (1+\lambda^{-1})
 \left\{\|e_g\|_{2,X}^2+\delta_{n,m}
 +\lambda\|w_g\|_\infty^2\right\}.
\end{equation}

Let $\gamma=\beta\wedge1$ and take $h=m^{-1/d}$.
The approximation result (\ref{eq:aerm_smooth_comparator}) gives
a $g\in\F_{m,d}(B)$ with
$\|g-f^*\|_\infty\lesssim h^\beta$ and
$\operatorname{Lip}_p(g)\lesssim h^{\gamma-1}$.
In particular, $\|w_g\|_\infty\lesssim rh^{\gamma-1}$.
The uniform approximation bound and the H\"older condition also
give $\|w_g\|_\infty\lesssim h^\beta+r^\gamma$.
When $r\leq h$, the Lipschitz bound is at most of order $r^\gamma$.
When $r\geq h$, we have $h^\beta\leq r^\gamma$. Hence
\[
 \|e_g\|_{2,X}^2\lesssim m^{-2\beta/d},
 \qquad
 \|w_g\|_\infty^2
 \lesssim r^{2\gamma}\wedge r^2m^{2(1-\gamma)/d}.
\]

Substitution into (\ref{eq:trades_adv_comparison}) proves the
adversarial bound, since the loss is at most $(B+L)^2$ on the
exceptional event. For the localized loss we use
$L_{p,r}^{\mathrm{loc}}\leq2L_{p,r}^{\mathrm{adv}}+
2\omega_{p,r}^2(f^*)$ and $\omega_{p,r}^2(f^*)\lesssim r^{2\gamma}$.
This proves (\ref{eq:trades_adv_upper}). At $r=0$, the penalty
vanishes and (\ref{eq:trades_comparator}) applies directly to
both losses without the factor $1+\lambda^{-1}$.

\subsection{Proof of Theorem~\ref{thm:trades_loc_lower}}

Write $\hat f=\hat f_{\mathrm{T},\lambda}$ and
$\theta=\lambda/(1+\lambda)$. We choose a regression function
whose local variation is large relative to its squared $L_2$ norm.

\subsubsection{Construction of the regression function}

Let $K=\lceil r^{-1}\rceil$ and $h=K^{-1}$, so that
$r/2\leq h\leq r$. Partition $\mathcal X$ into $M=K^d$
cubes of side length $h$ and denote their centers by
$z_1,\ldots,z_M$. Let $\psi\in C_c^\infty(\mathbb R^d)$
be a nonnegative function supported in the unit Euclidean
ball with $\psi(0)=1$ and $\|\psi\|_\infty=1$. Define
\[
 f^*_{r,\lambda}(x)
 =
 a\sum_{j=1}^M
 \psi\left(\frac{x-z_j}{b}\right),
 \qquad
 b=c_0h\theta^{1/d},
 \qquad
 a=c_1b^\beta,
\]
where $0<c_0<1/8$ and $c_1>0$ are sufficiently small
constants to be specified below. For simplicity, write
$f^*=f^*_{r,\lambda}$ throughout the proof.

The supports are disjoint and separated by at least $h/2$.
As in the proof of Proposition~\ref{prop:local_minimax_rate}, scaling
bounds the H\"older norm by $Ca b^{-\beta}=Cc_1$, so the construction
works for every $\beta>0$.
By Assumption~\ref{ass:design} and the disjointness of the
bump supports,
\begin{equation}\label{eq:trades_loc_bump_norm}
 P(f^{*2})
 \lesssim Ma^2b^d
 =c_0^d\theta a^2.
\end{equation}
For $j=1,\ldots,M$, define
\[
 A_j=
 \left\{x\in\mathcal X:
 \frac{h}{8}\leq\|x-z_j\|_2\leq\frac{h}{4}\right\}.
\]
The sets $A_1,\ldots,A_M$ are disjoint and satisfy
$\mathbb P_X(A_j)\asymp h^d=M^{-1}$.
Moreover, for every $x\in A_j$, we have $f^*(x)=0$,
$f^*(z_j)=a$, and $z_j\in B_p(x,r)$ for both
$p=2$ and $p=\infty$. Consequently,
\begin{equation}\label{eq:trades_loc_bump_variation}
 \omega_{p,r}^2(f^*)
 \geq
 \sum_{j=1}^M a^2\mathbb P_X(A_j)
 \gtrsim a^2.
\end{equation}

\subsubsection{Lower bounds}

\paragraph{Conditionally sub-Gaussian errors.}
The triangle inequality gives
\[
 \omega_{p,r}^2(f^*)\leq 2L_{p,r}^{\mathrm{loc}}(\hat f,f^*)+
 2L_{p,r}^{\mathrm{adv}}(\hat f,f^*).
\]
The comparison (\ref{eq:trades_adv_comparison}) with $g=0$
uses only boundedness of $f^*$, since the restriction on $\beta$
entered when approximating $f^*$. Using the bound $(B+L)^2$
on the exceptional event and $1+\lambda^{-1}=\theta^{-1}$ gives
\[
 \mathbb E L_{p,r}^{\mathrm{adv}}(\hat f,f^*)
 \lesssim \theta^{-1}\{P(f^{*2})+\delta_{n,m}\}
 \lesssim c_0^d a^2+\theta^{-1}\delta_{n,m}.
\]
Taking $c_0$ sufficiently small in view of
(\ref{eq:trades_loc_bump_variation}) proves (\ref{eq:trades_loc_bias}),
since $a^2\asymp r^{2\beta}\theta^{2\beta/d}$ and
$L_\infty\geq L_{p,r}^{\mathrm{loc}}\geq0$.

\paragraph{Noiseless observations.}
Let $p_j=\mathbb P_X(A_j)$ and
$N_j=\sum_{i=1}^n\mathbf 1_{\{X_i\in A_j\}}$.
For $x\in A_j$, we have $f^*(x)=0$ and
$|\hat f(z_j)|\leq|\hat f(x)|+w_{\hat f}(x)$. Hence weighted
Cauchy--Schwarz gives
$\theta|\hat f(z_j)|^2\leq\hat f(x)^2+\lambda w_{\hat f}(x)^2$.
Summing over the disjoint annuli and comparing with zero,
using $Q_n=J$ in the noiseless case, we obtain
\[
 \theta\sum_j(N_j/n)|\hat f(z_j)|^2\leq
 J(\hat f)\leq P_n(f^{*2}).
\]
Let $\mathcal J=\{j:N_j\geq np_j/2\}$. Since $p_j\asymp r^d$,
the binomial tail bound gives
$\mathbb E\sum_{j\in\mathcal J}p_j
\geq\sum_jp_j(1-e^{-cnp_j})\gtrsim1$ when $nr^d\geq C_0$.
On $\mathcal J$, $p_j\leq2N_j/n$. Evaluating the localized loss
at $z_j$ for every $x\in A_j$ and using
$|a-b|^2\geq a^2/2-b^2$, we obtain
\[
 \mathbb E L_{p,r}^{\mathrm{loc}}(\hat f,f^*)
 \geq\mathbb E\sum_{j\in\mathcal J}p_j|a-\hat f(z_j)|^2
 \geq ca^2-2\theta^{-1}P(f^{*2}).
\]
The assertion follows from (\ref{eq:trades_loc_bump_norm}) upon
decreasing $c_0$ once more.

\subsection{Proof of Proposition~\ref{thm:trades_global_univariate}}\label{app:trades_global_univariate}

Write $f=\hat f_{\mathrm{T},\lambda}$,
$\nu=\beta\wedge1$, and $\ell=\log(en)$.
We compare $f$ with a spline that is constant near a given
point. To keep the width fixed, we first bound the cost of removing
the extra knots. The spline representation is the one used in
the proof of Proposition~\ref{prop:aerm_global_upper}.
It suffices to consider $H$ smaller than a fixed positive
constant, since otherwise the desired bound follows from
$\|f-f^*\|_\infty\leq B+L$.
We may therefore assume $H<1/8$. Then $r\leq H$ and
$\lambda r^2\asymp H^2$, with constants depending on $\lambda_0$.

\subsubsection{Two inequalities on intervals}

\paragraph{Oscillation.}
The design argument in Section~\ref{app:intervals} gives
$P_n\mathbf 1_I\asymp|I|$ for every interval of length at least
$r/4$ with probability at least $1-Cn^{-4}$, since $nr\geq C_0\ell$.
On this event, for every interval $I$ of length $l\geq r$
and every continuous function $u$,
\begin{equation}\label{eq:tg_interval}
 \operatorname{osc}_I(u)^2
 \lesssim
 \frac{l}{r^2}P_n[{\bf1}_Iw_u^2],
 \qquad
 \operatorname{osc}_I(u)=\sup_{x,z\in I}|u(x)-u(z)|.
\end{equation}
Indeed, we partition $I$ into $\lceil3l/r\rceil$ intervals
of equal length between $r/4$ and $r/3$.
Let $x_j$ be an input in the $j$th interval $J_j$ at which
$w_u^2$ does not exceed its empirical average there. The design
bound ensures that each $J_j$ contains an input and that
$w_u(x_j)^2\lesssim r^{-1}P_n[\mathbf1_{J_j}w_u^2]$.
Each point in $J_j$ lies within $r$ of $x_j$, and consecutive
selected inputs are also within $r$ of one another.
Telescoping and Cauchy--Schwarz give
$\operatorname{osc}_I(u)^2\lesssim(l/r)\sum_j w_u(x_j)^2$,
which proves (\ref{eq:tg_interval}).

Apply (\ref{eq:tg_interval}) to $B_p(X_i,2r)$ and average
over $i$. Each $X_j$ occurs in at most $Cnr$ such intervals
by the design bound on $B_p(X_j,2r)$. Interchanging the two
sums thus gives
\begin{equation}\label{eq:tg_interval_twice}
 \frac1n\sum_{i=1}^n
 \operatorname{osc}_{B_p(X_i,2r)}(u)^2
 \lesssim P_nw_u^2.
\end{equation}

\paragraph{The multiplier on an interval.}
On the preceding design event and for each fixed $\varepsilon>0$,
we claim that, with conditional probability at least $1-Cn^{-4}$
given the inputs,
\begin{equation}\label{eq:tg_interval_noise}
\begin{aligned}
 |P_n[{\bf1}_I\xi u]|
 &\leq
 \varepsilon P_n[{\bf1}_I(u^2+\lambda w_u^2)]\\
 &\quad+
 C_\varepsilon\left\{
 \left(1+\frac{|I|}{H}\right)\frac{\ell}{n}
 +\frac{P_n{\bf1}_I}{\lambda}
 \right\}
\end{aligned}
\end{equation}
simultaneously for all intervals $I$ and continuous
functions $u$.

Order the observations by their inputs. For any consecutive
block $\mathcal B$ of $N$ indices, the sum of the errors is
conditionally $\sigma\sqrt N$-sub-Gaussian. Also
$\mathbb E[\exp(c\xi_i^2/\sigma^2)\mid X_i]\leq C$ for a small
absolute $c>0$. An exponential Markov bound for the sum of squares
and a union bound over the at most $n(n+1)/2$ blocks give
\[
 \left|\sum_{i\in\mathcal B}\xi_i\right|\lesssim\sqrt{N\ell},
 \qquad
 \sum_{i\in\mathcal B}\xi_i^2\lesssim N+\ell,
\]
simultaneously, with conditional probability at least $1-Cn^{-4}$.

Suppose first that $|I|\leq H$ and $I$ contains $N\geq1$
observations. If $|I|\geq r$, partition $I$ as in the proof
of (\ref{eq:tg_interval}). Otherwise, take $I$ itself as
a single cell. Let $b_j$ denote the empirical average of
$u$ in the $j$th cell, $j=1,\ldots,K$.
Writing $I_j$ for these cells, we have
\[
 \sum_{j=1}^K\sum_{X_i\in I_j}
 |u(X_i)-b_j|^2
 \leq\sum_{X_i\in I}w_u(X_i)^2.
\]
Therefore, by the Cauchy--Schwarz and Young inequalities,
\begin{align*}
 \left|\sum_{j=1}^K\sum_{X_i\in I_j}
 \xi_i\{u(X_i)-b_j\}\right|
 &\leq
 \varepsilon\lambda\sum_{X_i\in I}w_u(X_i)^2
 +C_\varepsilon\frac{N+\ell}{\lambda}.
\end{align*}

For $K>1$, consecutive cells have combined diameter at most $r$.
Thus $|b_{j+1}-b_j|$ is at most the empirical mean of $w_u$
on $I_j$. Each cell has $\asymp N/K$ observations. Comparing
$b_K$ with the empirical mean of $u$ on $I$ and applying
Cauchy--Schwarz to the consecutive differences gives
\begin{align*}
 |b_K|+\sum_{j<K}|b_{j+1}-b_j|
 &\lesssim
 \left\{\frac1N\sum_{X_i\in I}u(X_i)^2\right\}^{1/2}\\
 &\quad+
 K\left\{\frac1N\sum_{X_i\in I}w_u(X_i)^2\right\}^{1/2}.
\end{align*}
Summation by parts gives
\[
 \left|\sum_{j=1}^K b_j
 \sum_{X_i\in I_j}\xi_i\right|
 \lesssim
 \sqrt{N\ell}
 \left\{|b_K|+\sum_{j<K}|b_{j+1}-b_j|\right\}.
\]
Since $K\lesssim H/r$ and $\lambda\geq\lambda_0$, we have
$K^2\lesssim\lambda$. Apply Young's inequality with a sufficiently
small fraction of $\varepsilon$ in each of the preceding bounds,
use $\ell/\lambda\lesssim\ell$, and divide by $n$.
This gives (\ref{eq:tg_interval_noise}) for $|I|\leq H$, including
the trivial case $N=0$. Partition a longer interval into at most
$1+|I|/H$ pieces of length at most $H$ and sum the bounds.
Below we work on the intersection of the design event and the
events in (\ref{eq:tg_multiplier}) and (\ref{eq:tg_interval_noise})
for the finitely many fixed choices of $\varepsilon$ used below.

\subsubsection{Cost of removing knots}

Let $u$ be a continuous piecewise affine function with
$\|u\|_\infty\leq B$ and $m<k\leq m+4$ interior knots.
Group the knots in increasing order into $\lfloor k/3\rfloor$
disjoint triples, ignoring any remainder.
For each triple, let $I_j$ be the interval between its
first and last knots. We replace $u$ on $I_j$ by the chord
joining its endpoint values and denote the resulting
function by $u_j$.
This modification removes at least one knot and preserves
the output bound. Write $v_j=u_j-u$.

We first bound the sum of the costs over the candidate deletions.
\begin{align}
 \sum_jP_n[(w_{u_j}^2-w_u^2)_+]
 &\lesssim P_nw_u^2,
 \label{eq:tg_delete_osc}\\
 \sum_{j:\,|I_j|\leq H}\|v_j\|_n^2
 &\lesssim\lambda P_nw_u^2,
 \label{eq:tg_delete_fit}\\
 \sum_jP_n[{\bf1}_{I_j}w_{v_j}^2]
 &\lesssim P_nw_u^2.
 \label{eq:tg_delete_diff}
\end{align}

For $l_j=|I_j|\geq r$, write
$O_j=\operatorname{osc}_{I_j}(u)$.
The absolute slope of the chord is at most $O_j/l_j$.
By inserting an endpoint of $I_j$ whenever a pair of
points crosses a join, we obtain
\[
 w_{u_j}(x)\leq2w_u(x)+\frac{r}{l_j}O_j
\]
on $I_j^{+}=\{x\in[0,1]:\operatorname{dist}(x,I_j)\leq r\}$.
Outside $I_j^{+}$ the oscillation is unchanged.
Among the intervals of length at least $r$, only a bounded
number of enlargements cover any given point, since the original
intervals are disjoint. Also $P_n(I_j^+)\lesssim l_j$.
By (\ref{eq:tg_interval}),
\[
 l_j\left(\frac r{l_j}O_j\right)^2
 \lesssim P_n[{\bf1}_{I_j}w_u^2].
\]
This proves the contribution of these intervals to
(\ref{eq:tg_delete_osc}).
When $r\leq l_j\leq H$, $|v_j|\leq O_j$ throughout $I_j$, so
\[
 \|v_j\|_n^2\lesssim l_jO_j^2
 \lesssim\frac{H^2}{r^2}P_n[{\bf1}_{I_j}w_u^2]
 \lesssim\lambda P_n[{\bf1}_{I_j}w_u^2].
\]

For $l_j<r$, every $x\in I_j$ satisfies
$|v_j(x)|\leq w_u(x)$ and $w_{u_j}(x)\leq2w_u(x)$.
For a center outside $I_j$ whose perturbation interval
contains the entire interval $I_j$, replacing $u$ by its
chord cannot increase the oscillation.
Every remaining center at which the oscillation can increase
has an endpoint of its perturbation interval in $I_j$.
This occurs for at most two disjoint intervals per center.
The new oscillation is bounded by
$\operatorname{osc}_{B_p(x,2r)}(u)$.
Summing over centers and using (\ref{eq:tg_interval_twice})
proves (\ref{eq:tg_delete_osc}). For the short intervals,
$\sum_{l_j<r}\|v_j\|_n^2\leq P_nw_u^2
\leq\lambda_0^{-1}\lambda P_nw_u^2$ by disjointness.
Together with the case $r\leq l_j\leq H$, this proves
(\ref{eq:tg_delete_fit}).
Finally, (\ref{eq:tg_delete_diff}) follows from
$w_{v_j}\leq w_{u_j}+w_u$, the disjointness of the intervals,
and (\ref{eq:tg_delete_osc}).

At most $1/H$ of the disjoint intervals have length greater
than $H$. Thus at least $\lfloor k/3\rfloor-1/H\geq cm$ remain
when $mH\geq C_1$ and $C_1$ is sufficiently large.
For each remaining interval, $v_j$ vanishes outside $I_j$, so
\begin{align*}
 Q_n(u_j)-Q_n(u)
 &\leq
 P_n[{\bf1}_{I_j}(u-f^*)^2]+2\|v_j\|_n^2\\
 &\quad+\lambda P_n[(w_{u_j}^2-w_u^2)_+]
 +2|P_n(\xi v_j)|.
\end{align*}
We apply (\ref{eq:tg_multiplier}), sum over the candidates and
divide by their number. This gives a deletion with cost at most
\[
 C\left\{\frac{J(u)}m+\frac{(m+1)\ell}{n}\right\}.
\]
Alternatively, apply (\ref{eq:tg_interval_noise}) on $I_j$
to $v_j$. Since $|I_j|\leq H$ and $\sum_jP_n(I_j)\leq1$,
summing the multiplier terms costs at most
$C\{J(u)+m\ell/n+1/\lambda\}$ by
(\ref{eq:tg_delete_fit}) and (\ref{eq:tg_delete_diff}).
Averaging gives a deletion with cost at most
\[
 C\left\{\frac{J(u)}m+\frac{\ell}{n}
                    +\frac1{m\lambda}\right\}.
\]
We use the smaller of these two bounds. Each candidate satisfies
$J(u_j)\lesssim J(u)$, since its squared error is bounded by
$2\|u-f^*\|_n^2+2\|v_j\|_n^2$ and its penalty increase is bounded
by (\ref{eq:tg_delete_osc}). Repeating at most four times gives
$\bar u\in\F_{m,1}(B)$ satisfying
\begin{equation}\label{eq:tg_delete_cost}
 Q_n(\bar u)-Q_n(u)
 \lesssim
 \frac{J(u)}m+
 \left\{\frac{(m+1)\ell}{n}
 \wedge\left(\frac{\ell}{n}+\frac1{m\lambda}\right)\right\}.
\end{equation}

\subsubsection{Local perturbation of the fitted network}

\paragraph{An initial bound.}
Let $u_0$ be the linear interpolant of $f^*$ on a regular
grid of mesh comparable to $H$.
Since $m\geq C_1/H$, we have $u_0\in\F_{m,1}(B)$.
Moreover,
\[
 \|u_0-f^*\|_\infty\lesssim H^\nu,
 \qquad
 \operatorname{Lip}(u_0)\lesssim H^{\nu-1}.
\]
Since $\lambda r^2\lesssim H^2$, we have $J(u_0)\lesssim H^{2\nu}$.
By optimality, $J(f)\leq J(u_0)+2P_n[\xi(f-u_0)]$.
Use (\ref{eq:tg_multiplier}) first, then
(\ref{eq:tg_interval_noise}) on $[0,1]$. In the latter bound,
$w_{f-u_0}\leq w_f+w_{u_0}$, so the quadratic terms in each
bound are at most $C\varepsilon\{J(f)+J(u_0)\}$.
Absorbing the term in $J(f)$ and taking the smaller remainder gives
\begin{equation}\label{eq:tg_one_energy}
 J(f)\lesssim H^{2\nu}+
 \left\{\frac{(m+1)\ell}{n}\wedge
 \left(\frac{\ell}{nH}+\frac1\lambda\right)\right\}.
\end{equation}

\paragraph{The local comparison.}
For simplicity, put
\[
 T=\frac{(m+1)\ell}{n}\wedge
       \left(\frac{\ell}{n}+\frac H\lambda\right).
\]
Fix any $x_0\in[0,1]$. For $k\geq1$, define
\[
 I_k=B_p(x_0,kH),\qquad
 E_k=P_n[{\bf1}_{I_k}\{(f-f^*)^2+\lambda w_f^2\}].
\]

We construct a local modification of $f$ on $I_{k+4}$.
On either side of $x_0$ for which the distance to the
boundary exceeds $(k+4)H$, choose a training input $a$
at distance between $(k+2)H$ and $(k+3)H$ from $x_0$
such that
\[
 |f(a)-f^*(a)|^2
 \lesssim\frac{E_{k+4}-E_k}{H}.
\]
Such an input exists by the lower bound on the empirical
mass of intervals of length $H$.

We keep $f$ unchanged beyond $a$ and join $f(a)$ to $f^*(x_0)$
by a linear segment of length $H$ directed toward $x_0$.
If the available distance to the boundary is at most
$(k+4)H$, use the constant $f^*(x_0)$ up to that boundary.
Fill the middle interval with the same constant.
Denote the resulting function by $g$.

By construction, $\|g\|_\infty\leq B$, $g$ has at most
$m+4$ interior knots, and $w_g$ vanishes on $I_k$.
Furthermore, all centers at which either the fitted value
or the penalty changes belong to $I_{k+4}$.

Put $l=(k+4)H$. By the H\"older condition,
\[
 |f(a)-f^*(x_0)|^2
 \lesssim
 \frac{E_{k+4}-E_k}{H}+l^{2\nu}.
\]
Each linear segment has empirical mass $O(H)$, hence contributes
at most $C(E_{k+4}-E_k)+Cl^{1+2\nu}$ to the squared error.
The constant part contributes at most $Cl^{1+2\nu}$, and
the unchanged part inside $I_{k+4}$ contributes at most
$E_{k+4}-E_k$. On the $r$-enlargement of a segment with join
point $a$, inserting the join value for any crossing pair gives
\[
 w_g(x)\leq 2w_f(x)+(r/H)|f(a)-f^*(x_0)|.
\]
These enlargements lie outside the interior of $I_k$ and have
empirical mass $O(H)$. At points of $I_k$ the new penalty is
zero, including at its endpoints. Elsewhere the penalty is
unchanged or zero. Since $\lambda r^2/H^2\lesssim1$, we obtain
\begin{equation}\label{eq:tg_one_repair}
 P_n[{\bf1}_{I_{k+4}}\{(g-f^*)^2+\lambda w_g^2\}]
 \lesssim E_{k+4}-E_k+l^{1+2\nu}.
\end{equation}

In particular, $J(g)\lesssim J(f)+l^{1+2\nu}$. By
(\ref{eq:tg_one_energy}) and $1/m\lesssim H$,
$J(f)/m\lesssim H^{1+2\nu}+T$. The minimum in
(\ref{eq:tg_delete_cost}) is also $O(T)$. Applying that bound to
$g$ (or taking $\bar g=g$ if it is already feasible) gives
a network $\bar g\in\F_{m,1}(B)$ satisfying
\[
 Q_n(\bar g)-Q_n(g)
 \lesssim l^{1+2\nu}+T.
\]
Since $Q_n(f)\leq Q_n(\bar g)$, it follows that
\[
 Q_n(f)-Q_n(g)\lesssim l^{1+2\nu}+T.
\]

The difference $f-g$ is supported on $I_{k+4}$, which has
empirical mass at most $C(k+4)H$. Use $w_{f-g}\leq w_f+w_g$
in (\ref{eq:tg_interval_noise}) and compare with
(\ref{eq:tg_multiplier}). Taking the smaller remainder gives
\begin{align*}
 2|P_n[\xi(f-g)]|
 &\leq
 \varepsilon E_{k+4}
 +C\varepsilon P_n[{\bf1}_{I_{k+4}}
 \{(g-f^*)^2+\lambda w_g^2\}]\\
 &\quad+C_\varepsilon(k+4)T.
\end{align*}

Set $E_{k+4}(g)=P_n[\mathbf1_{I_{k+4}}\{(g-f^*)^2+
\lambda w_g^2\}]$. The identity
$Q_n(f)-Q_n(g)=E_{k+4}-E_{k+4}(g)-2P_n[\xi(f-g)]$
holds because both fits and their penalties agree off $I_{k+4}$.
Combining the preceding inequalities with (\ref{eq:tg_one_repair})
and taking $\varepsilon$ sufficiently small gives
\[
 \frac12E_{k+4}
 \leq C(E_{k+4}-E_k)
 +C(k+4)^{1+2\nu}(H^{1+2\nu}+T).
\]
Equivalently, for some fixed $0<\rho<1$,
\[
 E_k\leq\rho E_{k+4}
 +C(k+4)^{1+2\nu}(H^{1+2\nu}+T).
\]
Iterate from $k=1$ in steps of four. After $j$ steps the
remainder is at most $\rho^j J(f)$, which tends to zero for
the fixed sample. Since
$\sum_{i\geq0}\rho^i(5+4i)^{1+2\nu}<\infty$, we obtain
\[
 E_1\lesssim H^{1+2\nu}+T.
\]

\noindent\underline{Control of the maximum error.}
Since $P_n{\bf1}_{I_1}\gtrsim H$, there exists a training
input $X_i\in I_1$ satisfying
$|f(X_i)-f^*(X_i)|^2\lesssim E_1/H$.
By (\ref{eq:tg_interval}),
\[
 \operatorname{osc}_{I_1}(f)^2
 \lesssim\frac{H}{\lambda r^2}E_1
 \lesssim\frac{E_1}{H}.
\]
Consequently,
\begin{align*}
 |f(x_0)-f^*(x_0)|^2
 &\lesssim
 \operatorname{osc}_{I_1}(f)^2
 +|f(X_i)-f^*(X_i)|^2+H^{2\nu}\\
 &\lesssim H^{2\nu}+\frac{T}{H}.
\end{align*}
The preceding inequalities hold simultaneously for every
$x_0\in[0,1]$ with probability at least $1-Cn^{-4}$.
We take the supremum over $x_0$ and then expectations, using
$\|f-f^*\|_\infty\leq B+L$ on the exceptional event. This proves
(\ref{eq:trades_global_univariate}).

\section{Proofs of the results in Section~\ref{subsec:randomized_smoothing}}\label{app:rs}

Throughout this section, write $F=f^*$, $f=\hat f_{\mathrm{LS}}$,
$\nu=\beta\wedge1$, $\ell=\log(en)$, $D=(m+1)\ell/n$, and
$A=m^{-2\beta/d}+D$. We use
$\|v\|_2^2=\int_{\mathcal X}|v(x)|^2\,dx$.
Assumption~\ref{ass:design} gives
$c_{\min}\|v\|_2^2\leq\|v\|_{2,X}^2\leq c_{\max}\|v\|_2^2$.

\subsection{Proof of Proposition~\ref{prop:rs_oracle}}\label{app:rs_prelim}

For $h>0$ and $t=h\wedge1$, uniformly in $z\in\mathcal X$,
\begin{equation}\label{eq:rs_vol}
 c_dt^d\leq |B_p(z,h)|\leq C_dt^d .
\end{equation}
For the lower bound, we take in each coordinate an interval of length
$t/(2\sqrt d)$ starting at $z_j$ and directed toward the more
distant endpoint of $[0,1]$. The product of these intervals lies in
both balls. The upper bound follows by enclosure in a cube.
For nonnegative integrable $w$, Fubini's theorem gives
\[
 \int_{\mathcal X} S_hw(z)\,dz=
 \int_{\mathcal X}w(u)
 \left\{\int_{B_p(u,h)}\frac{dz}{|B_p(z,h)|}\right\}du .
\]
The expression in braces lies between positive constants by
(\ref{eq:rs_vol}). Thus
\begin{equation}\label{eq:rs_preserve}
 c_d\int_{\mathcal X}w(u)\,du
 \leq\int_{\mathcal X}S_hw(z)\,dz
 \leq C_d\int_{\mathcal X}w(u)\,du.
\end{equation}
In particular, Jensen's inequality gives $\|S_hv\|_2\lesssim\|v\|_2$.

For $0<h\leq1$, $z\in B_p(x,r)$ implies
$B_p(z,h)\subseteq B_p(x,r+h)$. Consequently
\[
 \sup_{z\in B_p(x,r)}|S_hv(z)|^2
 \leq\sup_{z\in B_p(x,r)}S_h(v^2)(z)
 \leq C h^{-d}\int_{B_p(x,r+h)}v(u)^2\,du .
\]
For fixed $u$, the possible $x$ in this integral belong to
$B_p(u,r+h)$, whose probability is at most $C(r+h)^d$.
Fubini's theorem and the density lower bound therefore give
\begin{equation}\label{eq:rs_local_operator}
 \mathbb E_X\sup_{z\in B_p(X,r)}S_h(v^2)(z)
 \leq C(1+r/h)^d\|v\|_{2,X}^2 .
\end{equation}
The corresponding pointwise bound is
\begin{equation}\label{eq:rs_global_operator}
 \|S_hv\|_\infty^2\leq Ch^{-d}\|v\|_{2,X}^2.
\end{equation}
These inequalities hold conditionally on the training sample for a
random $v$ determined by that sample.

For $h=r>1$, the left-hand side of (\ref{eq:rs_local_operator})
is also bounded by $C\|v\|_{2,X}^2$ by (\ref{eq:rs_vol}).

\noindent\underline{Comparison with an arbitrary function.} The conclusion for $r=0$ follows from $S_0\hat f=\hat f$.
For $r>0$, fix the sample and a measurable $g$ with finite
adversarial loss. Put
\[
 d_g(x)=\sup_{z\in B_p(x,r)}|g(z)-F(x)|.
\]
For $z\in B_p(x,r)$ and $u\in B_p(z,r)$ we have
$z\in B_p(u,r)\cap B_p(x,r)$. Comparing both $F(u)$ and
$F(x)$ with the same value $g(z)$ gives
\[
 |\hat f(u)-F(x)|
 \leq |\hat f(u)-F(u)|+d_g(u)+d_g(x).
\]
Jensen's inequality gives
\[
 |S_r\hat f(z)-F(x)|^2
 \leq 3S_r\{(\hat f-F)^2\}(z)+3S_r(d_g^2)(z)+3d_g(x)^2.
\]
We take the supremum over $z\in B_p(x,r)$, integrate over $x$, and
apply (\ref{eq:rs_local_operator}) with $h=r$. This gives
(\ref{eq:rs_oracle}) upon taking the infimum over $g$.

Taking expectation, supremum over $F$, and then infimum over
base estimators proves the second inequality in (\ref{eq:rs_worst_case}).
The first follows by restricting the infimum to smoothed fits.
For (\ref{eq:rs_lower_bound}), use $X\in B_p(X,r)$ and the fact
that every realized fit has loss at least
$\inf_g L_{p,r}^{\mathrm{adv}}(g,F)$. The sum of the two lower
bounds is at most twice their maximum, proving the assertion
about a minimax base estimator.

\subsection{Proof of Theorem~\ref{thm:rs_adv}}\label{app:rs_adv}

When $m\leq n$, subtract $P_n\xi^2$ from both sides of the
least-squares comparison with $g\in\F_{m,d}(B)$. Applying
(\ref{eq:trades_clean_score}) to $f$ and $g$ gives
$\|f-F\|_{2,X}^2/2\leq2\|g-F\|_{2,X}^2+CD$
on the common event. The loss is at most $(B+L)^2$ on its
complement. Thus
\begin{equation}\label{eq:rs_clean}
 \mathbb E\|f-F\|_{2,X}^2
 \leq C\left\{\inf_{g\in\F_{m,d}(B)}\|g-F\|_{2,X}^2+D\right\}.
\end{equation}
For $m>n$ this follows from boundedness alone. Taking the
approximant in (\ref{eq:aerm_smooth_comparator}) at scale $m^{-1/d}$
gives $\mathbb E\|f-F\|_{2,X}^2\lesssim A$. For an affine $F$,
we take $g=F$ and obtain the sharper bound $CD$.

For $z\in B_p(x,r)$, decompose
\[
 S_hf(z)-F(x)=S_h(f-F)(z)+S_hF(z)-F(x).
\]
The second term is bounded in absolute value by $C(r+h)^\nu$,
since every $u\in B_p(z,h)$ is at distance at most $r+h$ from $x$
in the $p$-norm. The first term is controlled by
(\ref{eq:rs_local_operator}) with $v=f-F$, followed by
(\ref{eq:rs_clean}). This proves (\ref{eq:rs_adv}).
For $m\asymp(n/\ell)^{d/(2\beta+d)}$ and $h=r\vee n^{-1}$,
we have $r/h\leq1$ and $A\asymp(\ell/n)^{2\beta/(2\beta+d)}$,
which proves (\ref{eq:rs_adv_rate}) for $0\leq r\leq1$.

\noindent\underline{Conditional Gaussian smoothing.}
The same proof gives (\ref{eq:rs_adv}) for the law of $z+hZ$
conditional on $z+hZ\in\mathcal X$, with $Z\sim N(0,I_d)$.
For $h\leq1$ the conditioning event has probability at least
$\{\Pr(0\leq Z_1\leq1/2)\}^d$. Uniformly over $z\in B_p(x,r)$,
the density at $u$ is bounded by
$Ch^{-d}\exp\{-(\|u-x\|_2-\sqrt d\,r)_+^2/(2h^2)\}$.
Its integral in $x$ is at most $C(1+r/h)^d$, by integrating
first on $\{\|x-u\|_2\leq\sqrt d\,r\}$ and then in polar
coordinates outside that ball. This gives the analogue of
(\ref{eq:rs_local_operator}). The lower bound on the conditioning
probability bounds the conditional $\nu$th moment of $\|hZ\|_2$
by $Ch^\nu$. This proves the same bias bound. We return to
uniform averaging below.

\subsection{Proof of Theorem~\ref{thm:rs_loc}}\label{app:rs_bias}

\subsubsection{Upper bound}

We separate the error of the base estimator from the bias
introduced by averaging. For the localized and global losses,
\begin{equation}\label{eq:rs_split}
 S_hf(z)-F(z)=S_h(f-F)(z)+S_hF(z)-F(z).
\end{equation}
By (\ref{eq:rs_clean}), the first term contributes at most
$C(1+r/h)^d A$ to the localized risk by
(\ref{eq:rs_local_operator}), and at most $Ch^{-d}A$ to the
global risk by (\ref{eq:rs_global_operator}). The uniform bias
bound $\|S_hF-F\|_\infty\lesssim h^\nu$ suffices for
(\ref{eq:rs_loc_upper}) when $\beta\leq1$.

For $\beta>1$ and $z\in[h,1-h]^d$, the averaging set is centrally
symmetric about $z$. Its mean displacement is zero. The remainder
after the linear term in the Taylor expansion is bounded by
$C\|u-z\|_2^{\beta\wedge2}$, so
$|S_hF(z)-F(z)|\leq Ch^{\beta\wedge2}$.
For the remaining points use the bound $Ch$. If the perturbation
set meets this boundary region, some coordinate of $x$ is within
$r+h$ of an endpoint. This event has probability at most
$C(r+h)$ by the density upper bound, also when $h>1/2$ and the
interior is empty. The contribution of the second term in
(\ref{eq:rs_split}) is therefore at most
$C\{h^{(2\beta)\wedge4}+(r+h)h^2\}$, proving
(\ref{eq:rs_loc_upper}).

\subsubsection{Lower bound}

\paragraph{Interior bias.}
For small $h$ and $0<\beta\leq2$, we take
$F(x)=a h^\beta\cos(2\pi x_1/h)$, with $a>0$ sufficiently small.
The scaling of the derivatives and of the highest H\"older
seminorm puts $F$ in $\mathcal H(\beta,L)$ uniformly in $h$.
On $[h,1-h]^d$, $S_hF$ equals $F$ times
$\mathbb E\cos(2\pi U_1)<1$, with $U$ uniform on the full
unit $p$-ball centered at the origin. The sine term integrates to
zero. Integrating the squared cosine over complete periods in
$[1/4,3/4]$ gives $\|S_hF-F\|_2^2\geq c h^{2\beta}$.
For $\beta>2$ we use $F(x)=a x_1^2$ instead. Its interior
bias is $ah^2\mathbb E U_1^2$. Under uniform design the localized
and global losses both dominate $\|S_hf-F\|_2^2$. Applying
$(a_1+a_2)^2\geq a_1^2/2-a_2^2$ to (\ref{eq:rs_split}), with
$a_1=S_hF-F$, and using (\ref{eq:rs_preserve}) and
(\ref{eq:rs_clean}) yields
\begin{equation}\label{eq:rs_intbias}
 \sup_{F\in\mathcal H(\beta,L)}
  \mathbb E\|S_hf-F\|_2^2\geq c h^{(2\beta)\wedge4}-CA .
\end{equation}

\paragraph{Boundary bias.}
Let $F(x)=ax_1$ for a sufficiently small $a>0$. There exist
constants $c_1,c_2>0$ such that, for $0<h\leq1$,
\begin{equation}\label{eq:rs_facebias}
 S_hF(z)-F(z)\geq c_1 h\quad\text{if }0\leq z_1\leq c_2h .
\end{equation}
Indeed, the averaging set contains a box with $u_1\in[h/4,h/2]$
and inward intervals of length $h/(4\sqrt d)$ in the other
coordinates. For $c_2\leq1/4$ this box is contained in either
ball, and its volume is at least $c_d h^d$. Thus the mean of
$u_1$ is at least a fixed positive multiple of $h$. Taking $c_2$
smaller than half this multiple proves (\ref{eq:rs_facebias}).

For the localized loss, take $z(x)=((x_1-r)_+,x_2,\ldots,x_d)$
when $x_1\leq r+c_2h$. This point belongs to $B_p(x,r)$
and satisfies $z_1(x)\leq c_2h$. For fixed $u$, the condition
$u\in B_p(z(x),h)$ restricts each $x_j$, $j\geq2$, to an
interval of length at most $2h$. The first coordinate ranges
over an interval of length at most $r+c_2h$. By Jensen's
inequality, (\ref{eq:rs_vol}) and Fubini's theorem,
\[
 \int_{\{x_1\leq r+c_2h\}}
 |S_h(f-F)(z(x))|^2\,dx
 \leq C(1+r/h)\|f-F\|_2^2 .
\]
The strip has volume at least $c(r+h)$ because $r,h\leq1$.
Using the affine case of (\ref{eq:rs_clean}) proves a lower
bound of $c(r+h)h^2-C(1+r/h)D$. For the global loss, integrate
over the face itself. The transverse coordinates $y$ for which
$u\in B_p((0,y),h)$ have volume at most $Ch^{d-1}$, so
\begin{equation}\label{eq:rs_face_err}
 \int_{[0,1]^{d-1}}|S_h(f-F)(0,y)|^2\,dy
 \leq C h^{-1}\|f-F\|_2^2 .
\end{equation}
For $d=1$ the left side denotes the squared error at the left endpoint.
This yields the lower bound $ch^2-CD/h$.

For small $h$, the two test functions need not be the same.
The supremum of the localized risk is at least the maximum of
the two lower bounds and hence at least half their sum.
For $h$ bounded below, the boundary bound alone suffices after
adjusting the constants. This proves (\ref{eq:rs_loc_lower}).

\noindent\underline{Choice of bandwidth.}
For $m\asymp(n/\ell)^{d/(2\beta+d)}$ and $h\asymp r>0$,
the two bias contributions sum to a quantity of order
$r^{(2\beta)\wedge3}$. The stochastic and approximation terms in
both bounds are $O((\ell/n)^{2\beta/(2\beta+d)})$.
Under uniform design this proves (\ref{eq:rs_loc_fixed}) in
the stated regime.
For $\beta\leq1$, put $h_n=(\ell/n)^{1/(2\beta+d)}$.
If $r>h_n$ and $h\leq r$, balancing
$h^{2\beta}$ against $h_n^{2\beta}(r/h)^d$ gives
(\ref{eq:rs_loc_bandwidth}) and (\ref{eq:rs_loc_rate}).
For $r\leq h_n$, taking $h=h_n$ makes both terms of order at
most $h_n^{2\beta}$.

More generally, let $a=(\ell/n)^{2\beta/(2\beta+d)}$ and
$s=(2\beta)\wedge4$. For $r\leq a^{1/(s\wedge3)}$, taking
$h=a^{1/(s\wedge3)}$ gives order $a$. For larger $r$, restrict
to $h\leq r$, so $(r+h)h^2\asymp rh^2$. Balancing $a(r/h)^d$
separately against $h^s$ and $rh^2$ gives the two candidate
bandwidths. Take the smaller one,
$h=(ar^d)^{1/(s+d)}\wedge(ar^{d-1})^{1/(d+2)}$.
At least one candidate is at most $r$ because $a<r^{s\wedge3}$.
At this choice the larger bias term equals the variance bound
up to constants, and the resulting upper bound has order
$(ar^d)^{s/(s+d)}+r(ar^{d-1})^{2/(d+2)}$.

\subsection{Proof of Proposition~\ref{thm:rs_one_upper}}\label{app:rs_one_upper}

The general bound (\ref{eq:rs_global_operator}) incurs a factor
$h^{-1}$ in one dimension. To improve it, we control the average residual
on each smoothing interval by a local perturbation of the
least-squares fit.

Here $d=1$, $X$ is uniform on $[0,1]$, and $B>L$.
Write $e=f-F$, $\gamma=\beta\wedge2$, and $E=m^{-2\gamma}+D$.
For an interval $I$, let
$P_{n,I}v=n^{-1}\sum_{i:X_i\in I}v(X_i,Y_i)$ and, for a function
of the input, $P_Iv=\int_I v(x)\,dx$. Neither is normalized by
the mass of $I$. In this proof $Q_n(g)=P_n(Y-g)^2$ is the
least-squares criterion. We again use the spline representation
in the proof of Proposition~\ref{prop:aerm_global_upper}.

\subsubsection{Empirical bounds on intervals}

We work on events of probability at least $1-Cn^{-4}$. First,
simultaneously over intervals $J\subseteq[0,1]$,
\begin{equation}\label{eq:rs_interval}
 \bigl|P_n(J)-|J|\bigr|\leq C\{\sqrt{|J|\ell/n}+\ell/n\}.
\end{equation}
Indeed, intervals induce at most $(N+1)^2$ labelings on $N$
ordered points, so the proof of (\ref{eq:relative_sets}) applies
with $\delta=C\ell/n$. This includes open and closed endpoints.

On the same event, uniformly over $v$ bounded by a fixed constant
and affine on each of $k$ intervals partitioning $[0,1]$, with
jumps allowed, we have
\begin{align}
 |(P_n-P)v|
 &\lesssim\sqrt{k\ell/n}\,\|v\|_2+k\ell/n,\label{eq:rs_int_first}\\
 |(P_n-P)v^2|
 &\leq\tfrac12Pv^2+Ck\ell/n.\label{eq:rs_int_second}
\end{align}
Indeed, integration by parts bounds the discrepancy on a piece
$J$ by the largest subinterval discrepancy times the sum of the
supremum norm and the total variation on $J$. For an affine piece,
the latter sum is at most $3\sup_J|v|$ and
$|J|\sup_J|v|^2\leq C\int_Jv^2$. We now apply
(\ref{eq:rs_interval}) and sum by Cauchy--Schwarz. The same
argument for $v^2$, whose variation is at most $4\sup_J|v|^2$,
and Young's inequality prove (\ref{eq:rs_int_second}).
Singleton pieces contribute at most $Ck/n$ almost surely.

For a function $v$ in the span of $1,x,F(x)$ on each of $k$
intervals, with possibly different coefficients on each piece,
conditional sub-Gaussianity gives
\begin{equation}\label{eq:rs_int_mult}
 |P_n(\xi v)|\lesssim\sqrt{k\ell/n}\,\|v\|_n
\end{equation}
simultaneously for all such $v$, with conditional probability at
least $1-Cn^{-4}$. To see this, fix the inputs. There are at most
$(2n+2)^{Ck}$ partitions of the ordered inputs into consecutive
blocks. For each partition the evaluation vectors lie in a fixed
linear subspace of dimension at most $3k$. A $1/2$-net of its
Euclidean unit sphere can be chosen with at most $5^{3k}$ points.
For each net point $a$, $\sum_i a_i\xi_i$ is conditionally
$\sigma$-sub-Gaussian. A union bound over the nets, partitions
and $1\leq k\leq n$ bounds the absolute values by $C\sqrt{k\ell}$.
The supremum over each sphere is at most twice the maximum over
the net. Multiplying by $\sqrt n\|v\|_n/n$ gives
(\ref{eq:rs_int_mult}).
For $k>n$ the bound at $k=n$ suffices, since the ordered
inputs are almost surely distinct.

We interpolate $F$ on a regular grid with $m$ interior knots.
The interpolant $f_0$ has error at most $Cm^{-\gamma}$ by the
H\"older condition and exact reproduction of affine functions.
The least-squares comparison with $f_0$ gives
$P_ne^2\leq P_n(f_0-F)^2+2P_n[\xi(f-f_0)]$.
The difference $f-f_0$ has at most $2m+1$ affine pieces.
Apply (\ref{eq:rs_int_mult}) and Young's inequality, absorbing
$P_ne^2/2$ into the left-hand side, to obtain
\begin{equation}\label{eq:rs_emp_clean}
 P_ne^2\lesssim E.
\end{equation}

\subsubsection{A feasible local perturbation}

\paragraph{Removing knots.}
Let $u$ be a continuous piecewise affine function with at most
$m+4$ interior knots and $\|u\|_\infty\leq B$. We claim there
exists $\bar u\in\F_{m,1}(B)$ such that
\begin{equation}\label{eq:rs_delete}
 Q_n(\bar u)-Q_n(u)
 \leq C\left\{\frac{P_n(u-F)^2}{m}
          +m^{-(2\gamma+1)}+\frac\ell n\right\}.
\end{equation}
If $u$ has at most $m$ knots, take $\bar u=u$.
Otherwise group the interior knots into disjoint consecutive
groups of six and discard any incomplete group. There are at
least $\lfloor(m+1)/6\rfloor$ groups. The intervals $J$ joining
the first and last knots of each group are disjoint, so at most
$m/24$ of them have length greater than $24/m$. For $m\geq48$
at least $m/12$ candidates remain, in particular at least two.

On such a $J$ we retain the two endpoint values of $u$ and remove
the four interior knots. We insert two knots just inside the endpoints
of $J$, with heights given by the chord interpolating $F$ at the
endpoints of $J$. Join linearly to the retained values.
The transitions can be chosen so short that they contain no sample
points in their interiors or at the two new knots. Observations
at the old endpoints are unchanged. This saves at least two knots,
preserves the output constraint, and approximates $F$ at each
interior sample point to within $C|J|^\gamma$.

Write $u_J$ for the modification. Its difference from $u$ is
supported on $J$ and has a bounded number of affine pieces.
The exact change in the criterion is
\[
 Q_n(u_J)-Q_n(u)=P_{n,J}\{(u_J-F)^2-(u-F)^2\}
                      -2P_n[\xi(u_J-u)] .
\]
At the endpoints the change vanishes. On the interior use the
chord error and apply (\ref{eq:rs_int_mult}) and Young's inequality
to the multiplier. The change is bounded above by
\[
 C\left\{P_{n,J}(u-F)^2+|J|^{2\gamma}P_n(J)+\ell/n\right\}.
\]
The two smallest of these upper bounds sum to at most twice
their average. Since the candidate intervals are disjoint,
their two modifications can be made simultaneously, saving
at least four knots. Summing over the short intervals and dividing
by their number proves (\ref{eq:rs_delete}).

\paragraph{A perturbation on the averaging interval.}
Fix $x\in[0,1]$ and take $I=B_p(x,h)$ and $F_0=F(x)$.
Here $h\leq |I|\leq2h$. We may assume $h\geq\ell/n$, as otherwise
(\ref{eq:rs_one_upper}) follows from boundedness.
For $0<t\leq1$ and $s\in\{-1,1\}$, we change the fitted values to
$(1-t)f+tsB$ on $I$, retaining $f$ at all sample points outside
$I$. These values can be realized by a bounded continuous spline
$u$. On either side with an endpoint of $I$ in $(0,1)$,
choose an exterior gap containing neither a sample point nor
an old knot in its interior. Such gaps exist because both sets
are finite. Interpolate linearly from the modified endpoint
value to the old fit at the far end of the gap. This adds at
most two knots per side. At a domain endpoint no join is needed.

Equations (\ref{eq:rs_interval}) and (\ref{eq:rs_emp_clean})
give $P_n(u-F)^2\lesssim E+t^2 h$. Apply (\ref{eq:rs_delete})
to this $u$ and compare $f$ with the resulting admissible spline.
Since
\[
 Q_n(u)-Q_n(f)
 =-2t P_{n,I}\{(Y-f)(sB-f)\}+t^2P_{n,I}(sB-f)^2,
\]
and $0\leq Q_n(\bar u)-Q_n(f)$, the deletion bound and
$P_n(I)\lesssim h$ give, after division by $2t$,
\begin{equation}\label{eq:rs_detect}
 P_{n,I}\{(Y-f)(sB-f)\}
 \leq C\{E/(mt)+th\}.
\end{equation}
We choose $s$ to have the sign of $P_{n,I}(Y-f)$,
with either choice at zero. The left side of
(\ref{eq:rs_detect}) equals
\[
 (sB-F_0)P_{n,I}(Y-f)+P_{n,I}e^2
 +P_{n,I}\{e(F-F_0)\}-P_{n,I}\{\xi(f-F_0)\}.
\]
Its first term is at least $(B-L)|P_{n,I}(Y-f)|$.
On $I$, $|F-F_0|\leq Ch^\nu$, so Young's inequality bounds
the absolute value of the third term by
$P_{n,I}e^2/4+Ch^{2\nu+1}$. Apply (\ref{eq:rs_int_mult}) to
$\mathbf1_I(f-F_0)$, which has at most $m+3$ affine pieces.
Since $P_{n,I}(f-F_0)^2\leq2P_{n,I}e^2+Ch^{2\nu+1}$,
the absolute value of the last term is bounded by
$P_{n,I}e^2/4+C(D+h^{2\nu+1})$.
Consequently,
\begin{equation}\label{eq:rs_residual}
 |P_{n,I}(Y-f)|+P_{n,I}e^2
 \leq C\{E/(mt)+th+D+h^{2\nu+1}\}.
\end{equation}
Here the strict inequality $B>L$ ensures that the coefficient
of $|P_{n,I}(Y-f)|$ is bounded away from zero for either sign.

\subsubsection{From residuals to local averages}

For $v=\mathbf1_I(f-F_0)$, (\ref{eq:rs_int_second}) gives
$\|v\|_2^2\leq2\|v\|_n^2+CD\lesssim P_{n,I}e^2+h^{2\nu+1}+D$.
Substitution into (\ref{eq:rs_int_first}) and Young's inequality
give
\[
 |(P_{n,I}-P_I)(f-F_0)|
 \lesssim P_{n,I}e^2+D+h^{2\nu+1}.
\]
Also $|P_{n,I}\xi|\lesssim\sqrt{h\ell/n}$ by
(\ref{eq:rs_interval}) and (\ref{eq:rs_int_mult}).
Using
\[
 P_{n,I}(f-F_0)=P_{n,I}\xi-P_{n,I}(Y-f)+P_{n,I}(F-F_0)
\]
and dividing by $|I|$, we conclude from (\ref{eq:rs_residual})
that
\[
 |S_h f(x)-F(x)|
 \lesssim h^\nu+\frac{E}{mth}+t+\frac{D}{h}
              +\sqrt{\frac{\ell}{nh}} .
\]
When $E/(mh)\leq1$, take $t=\sqrt{E/(mh)}$. Otherwise
boundedness suffices, since
\[
 \frac{E}{mh}=\frac{m^{-(2\gamma+1)}}h+
 \frac{m+1}{m}\frac{\ell}{nh}.
\]
This identity also identifies the two terms produced by squaring
the optimized bound. The event is common to all $x$. Take the
supremum, square, and use boundedness on the exceptional event
to obtain (\ref{eq:rs_one_upper}). Under (\ref{eq:rs_one_tuning}),
$m\asymp h^{-1}$ and $\ell/n\asymp h^{\nu+2}$.
The four terms in (\ref{eq:rs_one_upper}) then have orders
$h^{2\nu}$, $h^{2\gamma}$, $h^{\nu+1}$ and $h^{2\nu}$,
respectively. This proves (\ref{eq:rs_one_rate}).

\noindent\underline{Lower bound at the prescribed tuning.}
For $0<\beta<1$, we first prove a bound for any bounded base
estimator, in any dimension. Let $U$ be uniform on the full
unit $p$-ball and choose $\kappa>0$ such that
$\mathbb E\cos(\kappa U_1)=0$.
For $p=\infty$ take $\kappa=\pi$. For $p=2$, if the Fourier
transform of the indicator of the Euclidean ball were nonnegative,
Plancherel's identity would give
\[
 \iint \psi(x)\psi(y)\mathbf1_{\{\|x-y\|_2\leq1\}}\,dx\,dy\geq0
\]
for every real smooth compactly supported $\psi$ on $\mathbb R^d$.
Take three small smooth masses with integrals $1,-1,1$ centered
at $0,3e_1/4,3e_1/2$, respectively, with $e_1$ the first
coordinate vector. For sufficiently small supports the integral
is $3-4=-1$, a contradiction. Radial symmetry, continuity and
positivity at the origin give the required zero.

For $\varphi(x)=\cos(\kappa x_1/h)$ and $\|g\|_\infty\leq B$,
Fubini's theorem gives
\[
 \int_{\mathcal X}\varphi(x) S_hg(x)\,dx
 =\int_{\mathcal X}g(u)
 \left\{\int_{B_p(u,h)}\frac{\varphi(x)}{|B_p(x,h)|}\,dx\right\}du .
\]
If $u$ is at least $2h$ from every face, the denominator is
constant over the integration set. The inner integral vanishes
by symmetry and the choice of $\kappa$. Elsewhere it is bounded
by (\ref{eq:rs_vol}) on a strip of volume $O(h)$. Thus the
absolute value of the display is at most $CBh$.
For $F=c_0h^\beta\varphi$ in the H\"older ball,
$\int\varphi F\geq c h^\beta$ for small $h$.
Since $h=o(h^\beta)$ and
$\|S_hg-F\|_\infty\geq|\int_{\mathcal X}\varphi(S_hg-F)|$,
we conclude that
\begin{equation}\label{eq:rs_cosine}
 \inf_{\|g\|_\infty\leq B}\|S_hg-F\|_\infty^2
 \geq c h^{2\beta}.
\end{equation}
This proves the reverse bound in (\ref{eq:rs_one_rate}) under
(\ref{eq:rs_one_tuning}) for $0<\beta<1$ in one dimension.

For $\beta\geq1$ return to $d=1$ and take $F(x)=ax$ with
$0<a<L/2$. In this case $\mathbf1_I e$ is piecewise affine.
Apply (\ref{eq:rs_int_first}) and
(\ref{eq:rs_int_second}) directly to $\mathbf1_I e$ and use
$P_{n,I}e=P_{n,I}\xi-P_{n,I}(Y-f)$ in (\ref{eq:rs_residual}).
This gives
\[
 \|S_h(f-F)\|_\infty
 \lesssim h^2+\sqrt{E/(mh)}+D/h+\sqrt{\ell/(nh)}.
\]
Here $\nu=1$, so the remainder $h^{2\nu+1}$ in
(\ref{eq:rs_residual}) contributes $h^2$ after division by $|I|$.
The bias $S_hF(0)-F(0)$ equals $ah/2$. Fix the comparison
constants in $m\asymp(n/\ell)^{1/3}$ and take
$h=C_0(\ell/n)^{1/3}$. Relative to $h$, the last three terms
are bounded by constants times $C_0^{-3/2}$, $C_0^{-2}$ and
$C_0^{-3/2}$, respectively. For large enough $C_0$ and $n$ the
right-hand bound is at most $ah/4$ on the preceding event.
Thus $|S_hf(0)-F(0)|\geq ah/4$ on that event. Taking expectations
of the squared error proves the reverse bound for this choice
of the bandwidth constant, including under fixed Gaussian errors.

\subsection{A global bound in arbitrary dimension}\label{app:rs_general}

We record the general bound used for comparison after
Proposition~\ref{thm:rs_one_upper}. Both inequalities follow from
the estimates in Section~\ref{app:rs_bias}.

\begin{proposition}[Global squared sup-norm loss]\label{thm:rs_global}
Suppose Assumptions~\ref{ass:design}--\ref{ass:holder} hold with
$0<\beta<(d+3)/2$ and $B\geq L$. For $0<h\leq1$,
\begin{equation}\label{eq:rs_global_upper}
\begin{aligned}
 &\sup_{f^*\in\mathcal H(\beta,L)}
  \mathbb E L_\infty(\hat f_{\mathrm{S},h},f^*)\\
 &\quad\leq C\left[
 h^{2(\beta\wedge1)}
 +\frac1{h^d}\left\{m^{-2\beta/d}
          +\frac{(m+1)\log(en)}n\right\}\right].
\end{aligned}
\end{equation}
Under uniform design, for any fixed error law satisfying
Assumption~\ref{ass:noise},
\begin{equation}\label{eq:rs_global_lower}
\begin{aligned}
 &\sup_{f^*\in\mathcal H(\beta,L)}
  \mathbb E L_\infty(\hat f_{\mathrm{S},h},f^*)\\
 &\quad\geq
 \begin{cases}
 c h^{2\beta}-C\left\{m^{-2\beta/d}
             +\dfrac{(m+1)\log(en)}n\right\},
             &0<\beta\leq1,\\[2mm]
 c h^2-C\dfrac{(m+1)\log(en)}{nh},&\beta>1 .
 \end{cases}
\end{aligned}
\end{equation}
\end{proposition}

\subsection{Proof of Proposition~\ref{thm:rs_global}}

For the upper bound, we apply (\ref{eq:rs_global_operator}) and
(\ref{eq:rs_clean}) to the first term in (\ref{eq:rs_split})
and use $\|S_hF-F\|_\infty\lesssim h^\nu$ for the second.
For (\ref{eq:rs_global_lower}), (\ref{eq:rs_intbias}) suffices when
$\beta\leq1$ and $h$ is small. In all other cases we use
(\ref{eq:rs_facebias}) and (\ref{eq:rs_face_err}) with an affine
regression function to obtain $ch^2-CD/h$. If $h$ is bounded below,
this also gives the stated conclusion for $\beta\leq1$.

For $m\asymp(n/\ell)^{d/(2\beta+d)}$, balancing $h^{2\nu}$ with
$A/h^d$ in (\ref{eq:rs_global_upper}) gives
\begin{equation}\label{eq:rs_global_bandwidth}
 h\asymp
 \left(\frac{\log(en)}n\right)^{
  2\beta/[(2\beta+d)\{2(\beta\wedge1)+d\}]}.
\end{equation}
Under uniform design, this choice gives
\begin{equation}\label{eq:rs_global_rate}
 \sup_{f^*\in\mathcal H(\beta,L)}
  \mathbb E L_\infty(\hat f_{\mathrm{S},h},f^*)
 \asymp
 \left(\frac{\log(en)}n\right)^{
  4\beta(\beta\wedge1)/[(2\beta+d)\{2(\beta\wedge1)+d\}]} .
\end{equation}
Indeed, $A\asymp h^{2\nu+d}$. Thus $A=o(h^{2\beta})$ when
$\beta\leq1$. For $\beta>1$, $D/h\lesssim h^{d+1}$, which is
$o(h^2)$ if $d\geq2$. When $d=1$ and $\beta>1$, fix the width
constants first. Increasing the bandwidth multiplier by a factor
$b$ decreases $D/h^3$ by $b^3$. We choose it large enough to
ensure $CD/h\leq ch^2/2$.

\section{Proofs of the results in Section~\ref{subsec:predictive_loss}}\label{app:pred}

\subsection{Proof of Theorem~\ref{thm:pred_minimax}}

\noindent\underline{The effect of local variation.}
Fix the fitted function $f$ conditionally on the training sample.
Write $\kappa=\mathbb E|\xi|=\sigma\sqrt{2/\pi}$ and
$\rho(u)=\mathbb E|\xi-u|$. For $u=M_f(X)-f^*(X)$ and $v=V_f(X)$,
the conditional estimation loss is $(|u|+v)^2$. The conditional
prediction loss minus $\sigma^2$ is $u^2+v^2+2v\rho(u)$.
The midpoint formula remains valid almost surely for a fit with
finite risks, since the range is then finite for almost every $X$.
Jensen's inequality gives $\rho(u)\geq |u|$, symmetry and convexity
give $\rho(u)\geq\kappa$, and the triangle inequality gives
$\rho(u)\leq|u|+\kappa$. Therefore
\begin{equation}\label{eq:pred_range}
\begin{split}
 \max\bigl\{L_{p,r}^{\mathrm{adv}}(f,f^*),\,
              2\kappa\mathbb E_X V_f(X)\bigr\}
 &\leq L_{p,r}^{\mathrm{pred}}(f)-\sigma^2\\
 &\leq L_{p,r}^{\mathrm{adv}}(f,f^*)
                +2\kappa\mathbb E_X V_f(X).
\end{split}
\end{equation}
For $\|f\|_\infty\leq B$, we have $|u|\leq B+L$.
By symmetry and $\mathbb E\xi=0$,
$\rho(u)-|u|=2\mathbb E[(\xi-|u|)_+]$.
Multiplying by $2v$ and taking expectation gives
\begin{equation}\label{eq:pred_third_range}
 4\mathbb E[(\xi-B-L)_+]\,\mathbb E_X V_f(X)
 \leq D_{p,r}(f,f^*)\leq2\kappa\mathbb E_X V_f(X).
\end{equation}
The first coefficient is positive because the Gaussian law
has unbounded support. Thus, if $D_{p,r}(f,f^*)=0$ and $r>0$,
then $V_f(x)=0$ for almost every $x$. For any two points at
$p$-distance less than $r$, the intersection of their radius-$r$
balls in the cube has positive design probability. It therefore
contains a center at which $V_f=0$, so the two values of $f$
agree. Subdividing any line segment in the cube proves constancy.

\noindent\underline{A lower bound on the variation required for estimation.}
In this proof write $A=R_{\mathrm{adv}}(\hat f)$ and
$q=(1-\alpha)/(2\alpha)$. The ordinary minimax lower bound
implies $A>0$. For sufficiently small $A$ and $r>0$, we claim
\begin{equation}\label{eq:pred_required_range}
 \sup_{f^*\in\mathcal H(\beta,L)}
 \mathbb E\mathbb E_X V_{\hat f}(X)\gtrsim rA^{-q}.
\end{equation}
For $0<s\leq1/2$, put $U_s=[0,1-s]\times[0,1]^{d-1}$
and $e_1=(1,0,\ldots,0)^\top$. Divide the segment from $x$ to
$x+se_1$ into $\lceil s/r\rceil$ equal parts. For any measurable
function $g$, each increment is bounded in absolute value by
twice the half-range at its left endpoint, for either $p$.
The translates of $U_s$ used for these endpoints all lie in
$\mathcal X$. Integrating the telescoping sum gives
\[
 \int_{U_s}|g(x+se_1)-g(x)|\,dx
 \leq 2\lceil s/r\rceil\int_{\mathcal X} V_g(x)\,dx .
\]
Apply this inequality to $g=\hat f$ and insert $\hat f$ at
both endpoints of the increment of $f^*$. The two approximation
terms are each at most $\int_{\mathcal X}|\hat f-f^*|\,dx$.
By Assumption~\ref{ass:design}, Cauchy--Schwarz and
$X\in B_p(X,r)$, their expectations are at most
$C\{\mathbb E\|\hat f-f^*\|_{2,X}^2\}^{1/2}\leq C\sqrt A$.
The density lower bound also controls
$\int_{\mathcal X}V_{\hat f}\,dx$ by
$c_{\min}^{-1}\mathbb E_X V_{\hat f}(X)$. Hence for any $f^*$,
\begin{equation}\label{eq:pred_shift}
 \int_{U_s}|f^*(x+se_1)-f^*(x)|\,dx
 \leq C\sqrt A+C\lceil s/r\rceil\mathbb E\mathbb E_X V_{\hat f}(X).
\end{equation}

For $0<\beta<1$, take $f^*(x)=a k^{-\beta}\cos(2\pi k x_1)$,
with $a>0$ sufficiently small and $k$ a positive integer. The bound
$|f^*(x)-f^*(y)|\leq Cak^{-\beta}(1\wedge k\|x-y\|_2)$ verifies
the H\"older condition. For $s=1/(2k)$, the shift changes the
sign of the cosine, and $[0,1-s]$ contains $2k-1$ complete
periods of its absolute value. Hence the left-hand side of
(\ref{eq:pred_shift}) is at least $ca k^{-\beta}$.
Choose $k=\lfloor b A^{-1/(2\beta)}\rfloor$ with a sufficiently
small fixed $b>0$. For small $A$, the integral is at least
$2C\sqrt A$. Also, $A\gtrsim r^{2\beta}$ by
(\ref{eq:minimax_adversarial}), so $r\lesssim s$. It follows that
$\mathbb E\mathbb E_X V_{\hat f}(X)\gtrsim r k^{1-\beta}
\asymp rA^{-q}$. For $\beta\geq1$, take $f^*(x)=a x_1$ with
$0<a<L$ and $s=1/2$ in (\ref{eq:pred_shift}). The integral equals
$a/4$, giving (\ref{eq:pred_required_range}) with $q=0$.

By (\ref{eq:pred_range}), $R_{\mathrm{pred}}(\hat f)$ dominates
both $A$ and $2\kappa\sup_{f^*}\mathbb E\mathbb E_X V_{\hat f}(X)$.
Their maximum is at least half their sum, even if the two suprema
are attained at different regression functions. This proves
(\ref{eq:pred_tradeoff}) for small $A$ by (\ref{eq:pred_required_range}).
For $A$ bounded away from zero, $rA^{-q}\lesssim A$ as $r\leq1$.
At $r=0$ the centered prediction and estimation risks coincide.

For $r>0$, either $A\geq r^{1/(1+q)}$ or
$rA^{-q}\geq r^{1/(1+q)}$, and $1/(1+q)=2\alpha/(1+\alpha)$.
The lower bound in (\ref{eq:pred_minimax}) now follows from
(\ref{eq:pred_tradeoff}) and the ordinary squared $L_2$ lower
bound in (\ref{eq:minimax_adversarial}) at radius zero.
For a bounded fit with $A\leq Kt$ and $Kt$
sufficiently small, (\ref{eq:pred_third_range}) and
(\ref{eq:pred_required_range}) give the lower bound in
(\ref{eq:pred_third}). At $r=0$ the third term vanishes identically.

\noindent\underline{Simultaneous upper bounds.}
By (\ref{eq:minimax_adversarial}) at $r=0$, we may take a preliminary
estimator $\tilde f$ with worst-case mean squared $L_2(\mathbb P_X)$
error at most $Cn^{-2\beta/(2\beta+d)}$. For $0<h\leq1$, let
$\hat f_h$ be its $L_2(dx)$ projection onto the convex set of
functions bounded by $L$ with Euclidean Lipschitz constant at most
$K_1 h^{\alpha-1}$. This set is compact in the uniform norm by
the Arzel\`a--Ascoli theorem, hence closed in $L_2(dx)$.
Projection is unique and nonexpansive. The continuous
representative is measurable as a random element of the uniform
space, since on this compact set $L_2$ and uniform convergence
induce the same topology.

Choose $K_1$ so that every $f^*\in\mathcal H(\beta,L)$ is
$\alpha$-H\"older with constant $K_1$. The function
\[
 g_h(x)=\inf_{z\in\mathcal X}
 \bigl\{ f^*(z)+K_1 h^{\alpha-1}\|x-z\|_2\bigr\}
\]
belongs to the projection set. Indeed it is the infimum of
functions with the same Lipschitz bound, and $-L\leq g_h\leq f^*\leq L$.
Points at distance at least $h$ cannot lower the value obtained
at $z=x$ since $t^\alpha\leq h^{\alpha-1}t$ for $t\geq h$.
The other points lower it by at most $K_1h^\alpha$. Thus
$0\leq f^*-g_h\leq K_1h^\alpha$ and $g_h=f^*$ if $\alpha=1$.
Nonexpansiveness gives
$\|\hat f_h-g_h\|_2\leq\|\tilde f-g_h\|_2$ in Lebesgue norm.
By the triangle inequality and Assumption~\ref{ass:design},
\[
 \sup_{f^*\in\mathcal H(\beta,L)}
 \mathbb E\|\hat f_h-f^*\|_{2,X}^2
 \lesssim n^{-2\beta/(2\beta+d)}+h^{2\alpha}.
\]
For $h\geq r$, the variation of $\hat f_h$ on $B_p(x,r)$ is
$O(rh^{\alpha-1})$, uniformly in $x$. Since
$r^2h^{2\alpha-2}\leq h^{2\alpha}$, we obtain
\begin{equation}\label{eq:pred_construct}
\begin{split}
 R_{\mathrm{adv}}(\hat f_h)&\lesssim n^{-2\beta/(2\beta+d)}+h^{2\alpha},\\
 \sup_{f^*\in\mathcal H(\beta,L)}
 \mathbb E D_{p,r}(\hat f_h,f^*)&\lesssim rh^{\alpha-1}.
\end{split}
\end{equation}
For $h=t^{1/(2\alpha)}$, the hypothesis on $t$ ensures
$r\leq h\leq1$, $n^{-2\beta/(2\beta+d)}\leq t$, and
$rh^{\alpha-1}=rt^{-q}$. Also $\|\hat f_h\|_\infty\leq L\leq B$.
Choose $K$ large enough in (\ref{eq:pred_construct}), then
$t_0\leq1$ small enough that the lower bound applies for $A\leq Kt_0$.
This proves (\ref{eq:pred_third}).

To prove the prediction upper bound, take
$h=n^{-\beta/\{\alpha(2\beta+d)\}}\vee r^{1/(1+\alpha)}$.
Then $r\leq h^{1+\alpha}$, so $rh^{\alpha-1}\leq h^{2\alpha}$.
The decomposition in Section~\ref{subsec:predictive_loss} and
(\ref{eq:pred_construct}) yield (\ref{eq:pred_minimax}).
For $\alpha=1$ the projection set is independent of $h$, and
$g_h=f^*$ removes the approximation error. Using the actual
variation bound $Cr$ gives
$R_{\mathrm{adv}}(\hat f_h)\lesssim n^{-2\beta/(2\beta+d)}+r^2$
and $R_{\mathrm{pred}}(\hat f_h)\lesssim n^{-2\beta/(2\beta+d)}+r$.
This proves simultaneous optimality for $\beta\geq1$.

\noindent\underline{Consequences for the two criteria.}
For $0<\beta<1$ and $r\lesssim n^{-(1+\beta)/(2\beta+d)}$,
the last choice of $h$ gives both optimal rates. Now suppose
$0<\beta<1$, $r\to0$ and $rn^{(1+\beta)/(2\beta+d)}\to\infty$.
For an estimator attaining the minimax prediction rate,
(\ref{eq:pred_tradeoff}) gives
\[
 rA^{-q}\lesssim R_{\mathrm{pred}}(\hat f)
 \lesssim r^{2\beta/(1+\beta)} .
\]
Since $q>0$, this implies $A\gtrsim r^{2\beta/(1+\beta)}$.
The reverse bound follows from $A\leq R_{\mathrm{pred}}(\hat f)$.

For adversarial ERM, the population score $PH_f$ in the proof of
Theorem~\ref{thm:aerm_upper} equals
$L_{p,r}^{\mathrm{pred}}(f)-\sigma^2$. The bound for
$PH_{\hat f_{\mathrm A}}$ preceding
(\ref{eq:aerm_comparator_score}) and the same approximating network
therefore prove (\ref{eq:pred_aerm}). On the exceptional event,
boundedness of the fitted function gives a constant bound on the
conditional prediction risk.

\noindent\underline{Rates in Table~\ref{tab:pred_ranking}.}
Let $0<\beta\leq1$ and take the widths and radii specified before
the table. Since $r\gtrsim\{\log(en)/n\}^{1/(2\beta+d)}$,
\[
 (\log^3(en)/n)^{2\beta/(2\beta+d)}
 =o(r^{2\beta/(1+\beta)}).
\]
Thus (\ref{eq:pred_minimax}) and (\ref{eq:pred_aerm}) give
$R_{\mathrm{pred}}(\hat f_{\mathrm A})\asymp r^{2\beta/(1+\beta)}$.
For $0<\beta<1$, the preceding argument also gives the estimation
rate in the first row.

At $\beta=1$ the exponent $q$ vanishes, so we establish the
estimation lower bound separately. For the design we need only
Assumption~\ref{ass:design}, and we retain the Gaussian errors. Put $h=\sqrt r$ and
$F(x)=ah\cos(2\pi x_1/h)$ with a small fixed $a>0$.
Then $\|F\|_\infty\leq ah$ and $\operatorname{Lip}_2(F)\leq2\pi a$,
so $F\in\mathcal H(1,L)$. Write $\mathbb E_F$ for expectation
over the training sample under $F$. Using the zero network as
comparator in the proof of Theorem~\ref{thm:aerm_upper} gives
\[
 \mathbb E_F\{L_{p,r}^{\mathrm{pred}}(\hat f_{\mathrm A})-\sigma^2\}
 \leq C\{\|F\|_{2,X}^2+(m+1)\log^3(en)/n\}
 \leq Ca^2r+o(r).
\]
By (\ref{eq:pred_range}),
$\mathbb E_F\mathbb E_X V_{\hat f_{\mathrm A}}(X)\leq Ca^2r+o(r)$.
Take $s=h/2$ in (\ref{eq:pred_shift}). The shift reverses the
sign of the cosine, giving a left-hand side at least $cah$ for
small $h$. With $A=R_{\mathrm{adv}}(\hat f_{\mathrm A})$ and
$\lceil s/r\rceil\lesssim h^{-1}$, this yields
\[
 cah\leq C\sqrt A+Ca^2h+o(h).
\]
The constants are uniform in $a$ for $2\pi a\leq L$. Fix $a$
small enough and then take $n$ large enough to absorb the last
two terms. Thus $A\gtrsim h^2=r$. The reverse bound follows
from $A\leq R_{\mathrm{pred}}(\hat f_{\mathrm A})$.

Finally, for TRADES and randomized smoothing,
(\ref{eq:trades_adv_rate}), (\ref{eq:rs_adv_rate}), and
(\ref{eq:minimax_adversarial}) give
$R_{\mathrm{adv}}(\hat f)\asymp r^{2\beta}$.
Thus $R_{\mathrm{pred}}(\hat f)\gtrsim r^{1-2\beta q}=r^\beta$
by (\ref{eq:pred_tradeoff}). For the reverse bound, use
$V_f(X)^2\leq\sup_{z\in B_p(X,r)}|f(z)-f^*(X)|^2$ in
(\ref{eq:pred_range}) and apply Cauchy--Schwarz to obtain
\[
 R_{\mathrm{pred}}(\hat f)
 \leq R_{\mathrm{adv}}(\hat f)+2\kappa\sqrt{R_{\mathrm{adv}}(\hat f)}
 \lesssim r^\beta .
\]
The last row follows directly from (\ref{eq:minimax_adversarial})
and (\ref{eq:pred_minimax}).

\newpage
\bibliographystyle{apalike}
\bibliography{mybibfile}

\end{sloppypar}
\end{document}